\documentclass[10pt,twocolumn,letterpaper]{article}

\usepackage[pagenumbers]{cvpr}
\usepackage{microtype}

\AtEndPreamble{
    \crefname{appendix}{Appendix}{Appendices}
    \Crefname{appendix}{Appendix}{Appendices}
    \crefname{subappendix}{Appendix}{Appendices}
    \Crefname{subappendix}{Appendix}{Appendices}
}

\makeatletter
\newcommand{\egochemMainSpacing}{%
    \raggedbottom
    \captionsetup{skip=6pt}%
    \renewcommand{\endabstract}{\vspace*{4pt}}%
    \setlength{\parskip}{0pt}%
    \setlength{\textfloatsep}{6pt plus 1pt minus 1pt}%
    \setlength{\dbltextfloatsep}{6pt plus 1pt minus 1pt}%
    \setlength{\floatsep}{6pt plus 1pt minus 1pt}%
    \setlength{\dblfloatsep}{6pt plus 1pt minus 1pt}%
    \setlength{\intextsep}{6pt plus 1pt minus 1pt}%
    \def\cvprsection{%
        \@startsection{section}{1}{\z@}{-8pt}{5pt}{\large\bf}}%
    \def\cvprsubsection{%
        \@startsection{subsection}{2}{\z@}{-6pt}{4pt}{\elvbf}}%
    \renewcommand{\paragraph}{%
        \@startsection{paragraph}{4}{\z@}{2pt}{-1em}%
        {\normalfont\normalsize\bfseries}}%
}
\makeatother

\definecolor{cvprblue}{rgb}{0.21,0.49,0.74}
\usepackage[pagebackref,breaklinks,colorlinks,allcolors=cvprblue]{hyperref}
\usepackage{float}
\usepackage{graphicx}
\usepackage{booktabs}
\usepackage{tabularx}
\newcommand{\egochemModelLogo}[1]{%
    \makebox[1.24em][l]{%
        \raisebox{-0.15em}[0pt][0pt]{%
            \includegraphics[height=0.98em]{model-logos/#1.png}}}}

\title{EgoChem: Egocentric Video Dataset and Benchmark\\
for Real-World Chemical Experiment Understanding}

\author{
Yujie Liu$^{1,2}$,
Jingyuan Li$^{3,2}$,
Rui Li$^{5,2}$,
Xiaoyu Yuan$^{4}$,
Wei Wang$^{3}$,
Zihan Peng$^{3}$,
Yijie Dai$^{3}$,\\
Yunsong Zhou$^{2}$,
Lei Bai$^{2}$,
Wanli Ouyang$^{2}$,
Peiyu Zhang$^{4}$,
Minting Pan$^{2}$\thanks{Corresponding authors.},
Dongzhan Zhou$^{2}$\footnotemark[1]\\[3pt]
{\normalsize
$^{1}$Fudan University,
$^{2}$Shanghai Artificial Intelligence Laboratory,}\\
{\normalsize
$^{3}$Shanghai Jiao Tong University,
$^{4}$Xtalpi Inc.,
$^{5}$Harbin Institute of Technology}
}

\hypersetup{
    pdftitle={EgoChem: Egocentric Video Dataset and Benchmark for Real-World Chemical Experiment Understanding},
    pdfauthor={Yujie Liu, Jingyuan Li, Rui Li, Xiaoyu Yuan, Wei Wang, Zihan Peng, Yijie Dai, Yunsong Zhou, Lei Bai, Wanli Ouyang, Peiyu Zhang, Minting Pan, Dongzhan Zhou}
}

\makeatletter

\newcommand*{\egochemTitleLink}[3]{%
  \href{#2}{%
    \raisebox{-0.15em}[0pt][0pt]{%
      \includegraphics[page=#1,height=0.90em]{egochem-link-icons.pdf}}%
    \hspace{0.30em}#3}}

\patchcmd{\@maketitle}
  {\vspace*{24pt}}
  {\vspace*{5pt}%
   {\normalfont\normalsize
    \egochemTitleLink{1}{https://github.com/ankitala/EgoChem}{GitHub}%
    \hspace{1.35em}%
    \egochemTitleLink{2}{https://huggingface.co/collections/ankilok/egochem}{Hugging Face}%
    \hspace{1.35em}%
    \egochemTitleLink{3}{https://ankitala.github.io/EgoChem/}{Project Page}\par}%
   \vspace*{7pt}}
  {}{}

\apptocmd{\@maketitle}{%
    \begingroup
    \centering
    \includegraphics[width=0.97\textwidth]{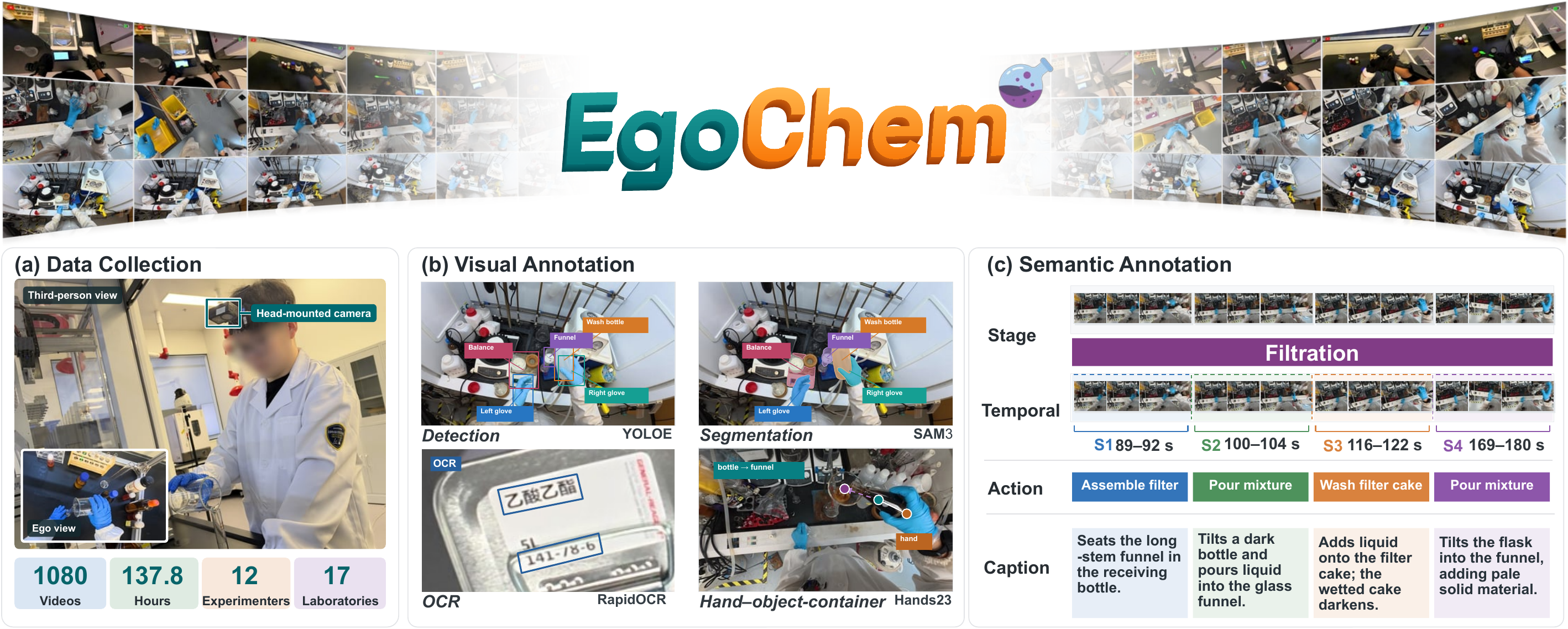}\par
    \captionsetup{hypcap=false}
    \captionof{figure}{\textbf{Overview of EgoChem.} It illustrates egocentric data collection, visual annotations, and semantic annotations.}
    \vspace{10pt}
    \label{fig:dataset_overview}
    \endgroup
}{}{}
\makeatother

\begin{document}
\maketitle

\begin{abstract}
Egocentric video offers a source of the real-world manipulation data to train laboratory-oriented embodied models, yet chemical experimentation remains largely absent from existing egocentric datasets.
We introduce EgoChem, a dataset of 1,080 egocentric videos spanning 137.8 hours of unscripted chemical work across 17 industrial and academic laboratories. 
EgoChem provides instance-level visual annotations and hierarchical semantic annotations generated by EgoChemAgent, an annotation framework built on an agent harness that grounds semantic labels in visual evidence, incorporates chemical knowledge as soft constraints, and enforces a mandatory quality-control loop.
Expert review of 103 randomly sampled videos yields a strict video-level pass rate of 89.3\%. 
Comparisons with direct prompting and general-purpose agent harnesses, together with component ablations, demonstrate the effectiveness of EgoChemAgent. 
We further construct EgoChemBench, comprising 2,017 open-ended questions across 14 task types, and evaluate 11 MLLMs on semantic, spatial, and temporal understanding. 
Our analyses reveal that current MLLMs can infer plausible experimental semantics from contextual cues, but struggle to ground these interpretations in the specific visual and temporal evidence of the recording.
Furthermore, we fine-tune Qwen3.5-9B on EgoChem, enabling it to outperform all baselines evaluated on a test set of held-out videos, including GPT-6.1 Sol, and yielding consistent gains on three out-of-domain benchmarks.
% Together, our results demonstrate EgoChem's value for both model evaluation and training.
\end{abstract}
% an agent-harness-based annotation method
\vspace{-10pt}
\section{Introduction}
\label{sec:introduction}

Training embodied models requires large amounts of real-world manipulation data, but collecting trajectories via robot teleoperation is costly and difficult to scale.
This bottleneck becomes even more acute in scientific experimentation for automated laboratories~\cite{gao2026labscriptai,li2026labcompiler}, where fragile glassware, hazardous reagents, and non-standardized instruments make deploying teleoperated robots across diverse sites impractical.
Human egocentric video has proven effective for scaling data collection in everyday activities~\cite{grauman2022ego4d,damen2022epic,grauman2024egoexo4d}, providing a complementary source to train embodied brains and manipulation policies~\cite{kareer2025egomimic}.
% 
% Human egocentric video has proven effective for scaling data collection in everyday~\cite{grauman2022ego4d,damen2022epic,grauman2024egoexo4d} and offers a viable solution~\cite{kareer2025egomimic}, providing first-person supervision to train embodied brains and policies.

However, existing egocentric videos in scientific settings, largely recorded under scripted protocols or demonstrations~\cite{xu2026expvid,deng2025scivideobench}, remain relatively standardized and uniform, leaving many complexities of real-world practice unaddressed.
In industrial and academic laboratories, crowded benches and frequent occlusions obscure ongoing manipulations, while repeated, inserted, or interrupted steps make procedures difficult to follow. Even when a hand motion is clearly visible, its meaning may remain ambiguous, as similar movements can correspond to filling, washing, or quenching at different experimental phases. This ambiguity becomes harder to resolve when the material being handled is not directly visible, making evidence from container labels, the surrounding scene, and preceding steps essential to interpreting the operation~\cite{li2026labopbench,yang2025moosechem2,liu2026researchbench}. Turning unscripted laboratory footage into useful training and evaluation data therefore requires annotations that connect visible interactions to their procedural context.

We introduce \textbf{EgoChem} (\cref{fig:dataset_overview}), a dataset of $1,080$ egocentric videos capturing $137.8$ hours of unscripted work by 12 experimenters across 17 industrial and academic laboratories.
% Five industry experimenters recorded in ten laboratories and seven university experimenters recorded in seven laboratories, all using head-mounted cameras. 
At the perceptual level, EgoChem provides instance-level visual annotations, including object bounding boxes, instance masks, text extracted by optical character recognition (OCR), and relationships among hands, objects, and containers.
% It further provides hierarchical semantic annotations annotations at four levels, $i.e.$, experimental phases, temporal segments, actions, and caption.
% It further annotates the recorded operations at four levels, namely experimental phases, time intervals, actions, and caption. 
With neither narration nor subtitles, we propose\textbf{EgoChemAgent}, an agent harness that grounded four-level semantic annotations (experimental phases, temporal segments, actions, and captions) solely in visual cues under soft chemical constraints, achieving an 89.3\% strict video-level pass rate in expert audits of 103 videos.
% Because the recordings contain neither narration nor subtitles, visual cues serve as the sole basis for semantic annotation.
% Building on these visual annotations, we propose \textbf{EgoChemAgent}, an Agent Harness that incorporates knowledge of chemical procedures as soft constraints to generate hierarchical semantic annotations at four levels: experimental phases, temporal segments, actions, and captions.
% Two PhDs in chemistry reviewed the annotations for $103$ randomly sampled videos, of which $89.3\%$ passed the strict video-level evaluation.

% The recordings contain no narration or subtitles, so procedural labels cannot be transcribed from speech and must instead be grounded in visible evidence. 
% We therefore generate the procedural annotations with a hierarchical agent harness based annotation method that uses the visual annotations as evidence and chemical procedure knowledge as soft constraints.
% Two chemistry PhDs reviewed 103 randomly sampled videos, of which 89.3\% passed the strict video-level evaluation.

Based on these annotations, we further construct \textbf{EgoChemBench} to evaluate how well MLLMs understand laboratory scenes and reason about experimental procedures. The benchmark contains $2,017$ visual question answering (VQA) items spanning $14$ task types. 
Among the $11$ models evaluated, GPT‑6 Astra achieves the highest overall score of $64.84$. 
Additional analyses reveal that current MLLMs can infer plausible experimental semantics from contextual cues, but struggle to ground these interpretations in the specific visual and temporal evidence of the recording.

Finally, we fine-tune Qwen3.5-4B and Qwen3.5-9B~\cite{qwen2026qwen35small} on EgoChem, enabling it to outperform all baselines evaluated on the held-out split, including GPT-6.1 Sol. Beyond EgoChem, both models improve consistently on three independent external benchmarks.
These gains demonstrate that EgoChem is an effective training resource for laboratory-oriented MLLMs.

% In embodied systems, MLLMs increasingly serve as the ''brain'' that perceives the scene, interprets the task, and plans the next step, with low-level control delegated to separate policies~\cite{driess2023palme,dang2026rynnbrain}. 
% To assess how well current MLLMs meet this requirement, we construct \textbf{EgoChemBench} from the videos and annotations of EgoChem. 
% The benchmark contains 2,017 visual question answering (VQA) items spanning 14 task types. The strongest model, Claude Opus 5.5, reaches 62.12 overall, while fine-grained spatial grounding and full-video temporal coverage remain the weakest dimensions across all 11 models.

% We further fine-tune Qwen3.5-4B and Qwen3.5-9B~\cite{qwen2026qwen35small} on EgoChem to develop laboratory-oriented embodied models. On held-out questions, Qwen3.5-9B improves from 28.94 to 75.43, surpassing GPT-6.1 Sol, while Qwen3.5-4B improves from 24.51 to 58.64.

Our contributions are threefold:
\begin{itemize}
    \item \textbf{EgoChem dataset.} We collect $137.8$ hours of first-person video across $17$ chemical laboratories in industry and academia. The dataset combines instance-level visual annotations with hierarchical semantic annotations to support research on embodied perception and reasoning.
    \item \textbf{Annotation pipeline.} We propose EgoChemAgent, an agent-harness-based annotation method that grounds hierarchical semantic annotations in visual evidence while incorporating chemical knowledge as soft constraints. Against direct prompting and two general-purpose agent harnesses built on the same base model,  our method achieves outperforming the strongest baseline by $47.76\%$.
    \item \textbf{EgoChemBench and diagnostic analysis.} We evaluate $11$ MLLMs on unscripted, real-world chemical work. Accuracy is governed by coverage of the decisive moments rather than by frame count, and models assert unsupported outcomes when the supporting evidence is missing. Fine-tuned on EgoChem, a 9B model surpasses all baselines on the held-out split, including GPT-6.1 Sol, and also improves on three external benchmarks.
\end{itemize}
\section{Related Work}
\label{sec:related_work}

\begin{table}[t]
    \centering
    \caption{Comparison of laboratory video corpora and video understanding benchmarks. EgoChem provides the recordings and annotations for EgoChemBench.}    
    \label{tab:related_comparison}
    \vspace{-4pt}
    \footnotesize
    \newcommand{\statusyes}{\textcolor{ForestGreen}{\ensuremath{\checkmark}}}
    \newcommand{\statusmixed}{\textcolor{Goldenrod!75!black}{\ensuremath{\bigcirc}}}
    \newcommand{\statusno}{\textcolor{BrickRed}{\ensuremath{\boldsymbol{\times}}}}
    \newcommand{\answercell}[1]{\parbox[t]{.22\columnwidth}{\raggedright #1}}
    \setlength{\tabcolsep}{2pt}
    \begin{tabular*}{\columnwidth}{@{\extracolsep{\fill}}lclrr@{}}
        \multicolumn{5}{@{}l}{\textbf{(a) Laboratory video corpora}} \\[2pt]
        \toprule
        Dataset & \shortstack{Unscripted} & Capture & Hours & $>2$ min \\
        \midrule
        IBM Lab Actions / Motion~\cite{ibm2024labclips} & \statusno & Gaze & 7.3 & 0 \\
        EgoExoLearn (lab ego)~\cite{huang2024egoexolearn} & \statusno & Gaze & 23.4 & 112 \\
        FineBio~\cite{yagi2025finebio} & \statusno & 6 cams & 14.5 & 223 \\
        BioVL2~\cite{nishimura2022biovl2} & \statusno & 1 cam & 2.5 & 32\textsuperscript{*} \\
        BioVL-QR~\cite{nishimoto2025biovlqr} & \statusno & Cam + QR & 2.1 & 23\textsuperscript{*} \\
        LabSuperVision (XMglass)~\cite{labos2025lsv} & \statusmixed & Glasses & 7.9 & 55 \\
        \midrule
        \textbf{EgoChem} & \statusyes & 1 cam & \textbf{137.8} & \textbf{894} \\
        \bottomrule
    \end{tabular*}
    \par\smallskip
    \setlength{\tabcolsep}{1.5pt}
    \begin{tabular*}{\columnwidth}{@{\extracolsep{\fill}}lrccccl@{}}
        \multicolumn{7}{@{}l}{\textbf{(b) Video understanding benchmarks}} \\[2pt]
        \toprule
        Benchmark & Items & Img. & Ego & \shortstack{Unscripted} & Time & Answer format \\
        \midrule
        ExpVid~\cite{xu2026expvid} & 7,800 & \statusno & \statusno & \statusno & \statusno & \answercell{MCQ, order, cloze} \\
        BEAKER~\cite{lin2026beaker} & 1,000 & \statusyes & \statusmixed & \statusno & \statusno & \answercell{MCQ, cloze, coords.} \\
        ProactEgoMem~\cite{liao2026proactegomem} & 500 & \statusno & \statusyes & \statusmixed & \statusyes & \answercell{MCQ, tool calls} \\
        EgoProceVQA~\cite{li2026egoprocevqa} & 3,600 & \statusno & \statusyes & \statusno & \statusyes & \answercell{MCQ, interval} \\
        VidEgoThink~\cite{cheng2024videgothink} & 4,993 & \statusno & \statusyes & \statusno & \statusyes & \answercell{Open, binary, structured} \\
        \midrule
        \textbf{EgoChemBench} & \textbf{2,017} & \statusyes & \statusyes & \statusyes & \statusyes & \textbf{Open} \\
        \bottomrule
    \end{tabular*}
    \par\smallskip
    \begin{minipage}{\columnwidth}
        \footnotesize
        \statusyes~Yes \quad \statusmixed~Mixed \quad \statusno~No \quad \textsuperscript{*}Total videos (clip durations unreported)
    \end{minipage}
    \vspace{-14pt}
\end{table}

\paragraph{Egocentric laboratory datasets.}
As summarized in Table~\ref{tab:related_comparison}(a), existing laboratory datasets span diverse recording settings but provide limited coverage of routine chemical work. 
IBM Lab Actions/Motion~\cite{gabrieli2025labactions,ibm2024labclips} capture short manipulation clips and FineBio~\cite{yagi2025finebio} records mock biology experiments from six views; however, neither provides long-form egocentric videos. 
EgoExoLearn and BioVL2~\cite{huang2024egoexolearn,nishimura2022biovl2} offer egocentric footage, but rely on demonstration-guided activities or written protocols. 
BioVL-QR~\cite{nishimoto2025biovlqr} uses QR codes for equipment identification, while XMglass~\cite{cong2025labos,labos2025lsv} records wet-lab biology protocols via smart glasses. 
Despite these efforts, routine chemical workflows remain largely absent from first-person laboratory recordings.
In contrast, EgoChem captures unscripted, real-world chemical experiments across 17 laboratories, comprising 1,080 videos totaling 137.8 hours.
These long-form recordings preserve rich contextual information throughout full experimental procedures, while a lightweight single head-mounted camera setup enables scalable data collection.

\vspace{-12pt}
\paragraph{Egocentric laboratory benchmarks.}
As summarized in \cref{tab:related_comparison}(a), existing laboratory datasets provide limited coverage of routine chemical work. 
Scientific video benchmarks evaluate experimental content using curated media and constrained answer formats~\cite{xu2026expvid,lin2026beaker}, while egocentric video benchmarks address procedural understanding, proactive memory, or general video reasoning~\cite{liao2026proactegomem,li2026egoprocevqa,cheng2024videgothink}. 
However, neither group jointly evaluates spatial localization, chemistry-specific operation understanding, and temporal reasoning on unscripted footage. EgoChemBench fills this gap with 2,017 open-ended questions across 14 tasks.

\vspace{-12pt}
\paragraph{Annotation of experimental videos.}
Existing scientific video annotation methods often incorporate speech transcripts, written protocols, or published papers to recover experimental procedures~\cite{xu2026expvid,skowronek2026proteomics,yu2025graphflow,nishimura2022biovl2}, relying on external text that is unavailable in unscripted, real-world recordings.
Meanwhile, general-purpose egocentric methods generate dense action descriptions for everyday and occupational activities~\cite{shen2026egoactionbench}, but do not model how the same hand movement can signify different chemical operations depending on the experimental phase.
EgoChemAgent addresses both limitations using visual input alone, grounding four-level procedural annotations (phases, segments, actions, and captions) in instance-level evidence under soft chemical constraints.

\section{Method}
\label{sec:method}

\subsection{The EgoChem Dataset}
\label{sec:dataset}

\paragraph{Collection.}
EgoChem records unscripted, real-world chemical experimentation performed by 12 experimenters in 17 working laboratories.
Five industry experimenters recorded in 10 industrial laboratories, and seven university experimenters recorded in seven academic laboratories.
After institutional screening and quality review, 1,080 videos totaling 137.8 hours constitute the released dataset.
Each participant wore a head-mounted camera~\cite{dji2026action5pro}.
The recordings preserve the first-person perspective of the operator, including hand occlusions, cluttered benches, repeated attempts, and interruptions during the experiment.
The released videos contain no narration, subtitles, or audio track, so every annotation must be grounded in what is visible. 
% Reaction classes, per-site/operator/stage distributions, and licensing are summarized in \cref{sec:si_dataset_composition}.
All recordings were collected with informed consent, screened by each participating institution, and reviewed frame by frame to mask personally identifiable or confidential text and strip audio tracks.
Reaction classes, per-site/operator/stage distributions, licensing, participant backgrounds, compensation, and the review protocol are detailed in \cref{app:dataset_collection}.

\vspace{-11pt}
\paragraph{Visual annotations.}
We provide four types of instance-level visual annotation.
\textit{Bounding boxes}, produced with YOLOE~\cite{yoloe}, identify and localize the visible experimental objects, and \textit{instance masks}, produced with SAM 3~\cite{sam3}, delineate the image region occupied by each annotated object.
\textit{OCR annotations}, produced with RapidOCR~\cite{rapidocr}, record text on reagent labels, vessel scales, and displays.
\textit{Hand-object-container relations}, produced with Hands23~\cite{hand23}, link each visible hand to manipulated objects and containers. The checkpoints used for the visual annotation models are specified in \cref{sec:model_ckpt}.

\begin{figure*}[t]
    \centering
    \includegraphics[width=\textwidth]{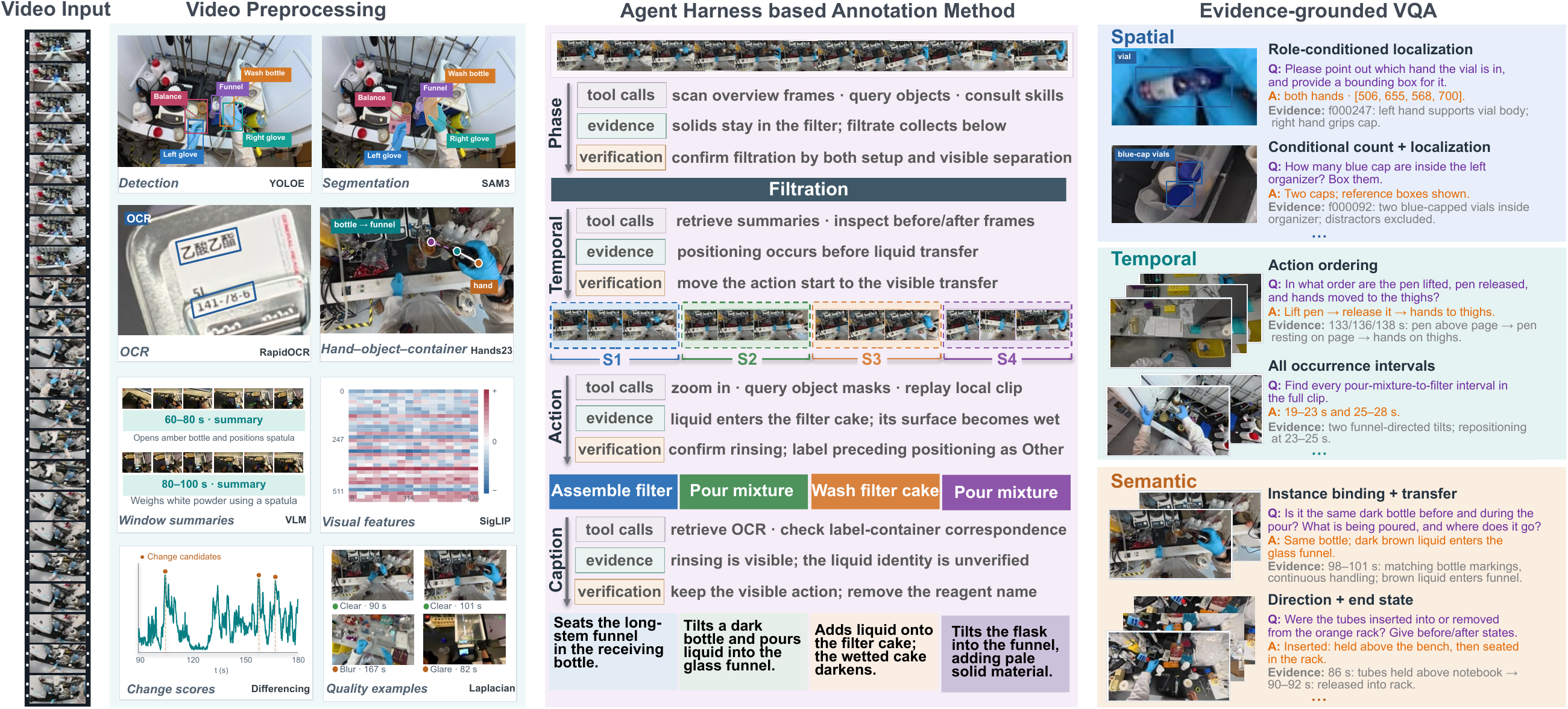}
    \vspace{-4pt}
    \caption{\textbf{EgoChem annotation pipeline.} An adaptive agent queries indexed visual evidence and uses chemical skills as soft constraints to generate hierarchical annotations and VQA pairs with traceable visual support.}
    \label{fig:annotation_pipeline}
    \vspace{-16pt}
\end{figure*}

\vspace{-10pt}
\paragraph{Semantic annotations.}
We further annotate each recording at four levels: \emph{phase}, \emph{temporal segment}, \emph{action}, and \emph{caption}.
A phase identifies the experimental context of a sequence of operations; a temporal segment gives the start and end times of one atomic action within a phase; an action assigns an operation label to that interval; and a caption describes the operation, the objects involved, and the visible changes in their state.
Every action belongs to one parent phase, and its interval must lie within the temporal extent of that phase.
Chemistry PhDs defined eight phase categories: filtration and vacuum filtration, reaction setup and initiation, analytical sample preparation, extraction, weighing, column chromatography preparation, thin-layer chromatography analysis, and rotary evaporation.
Each phase has a dedicated action vocabulary from which the action labels of its intervals are drawn and interpreted.
Out-of-vocabulary operations are labeled \emph{Other} and described in free text.
\Cref{sec:phase_action_list} defines the eight phases and their associated actions and provides visual examples.
\Cref{sec:annotation_pipeline} describes the method that produces these annotations.

\subsection{EgoChemAgent}
\label{sec:annotation_pipeline}

We develop EgoChemAgent, an annotation method built on an agent harness (powered by GPT-6.1 Sol~\cite{openai2026sol}) that combines an indexed visual information bank with adaptive reasoning to generate the procedural annotations in \cref{sec:dataset} (\cref{fig:annotation_pipeline}).

\vspace{-10pt}
\paragraph{Visual evidence bank.}
To make visual evidence reusable across annotation levels, we preprocess each video into an indexed visual information bank.
%
% Experimental videos include large amounts of visual information about apparatus, reagents, and changes in material and instrument states, requiring annotators to revisit different moments of a recording.
% To avoid recomputation and give the agent queryable evidence, we preprocess each video into an indexed visual information bank.
The bank stores the four visual annotations introduced in \cref{sec:dataset}, namely bounding boxes, instance masks, OCR text, and hand-object-container relations, together with additional resources.
First, we extract SigLIP embeddings~\cite{siglip} to represent sampled frames. Second, we compute a frame-change score using pixel differences, histogram changes, and edge changes, with peaks indicating candidate action transitions. We also use a frame-quality estimator to flag blur, abnormal exposure, and occlusion. Finally, we summarize the main activities and state changes within each $20$-second window to provide the agent with global video context. 
The bank supports repeated queries and targeted inspection. For example, to locate an object, the agent retrieves its stored detection box; if stored observations are insufficient, it can invoke YOLOE, SAM 3, or other tools on those frames.

\vspace{-12pt}
\paragraph{Chemical knowledge as domain skills.}
Chemistry PhDs organize procedural knowledge into domain-specific skills, each describing typical operation sequences, key objects and their visual characteristics, and expected state changes.
A filtration skill, for example, lists folding the filter paper, placing the funnel, pouring the mixture, and rinsing the residue, noting that the funnel sits above a receiving vessel.
These skills help interpret visually ambiguous manipulations, but actual experiments may depart from these procedures. We therefore use skills as soft constraints and include a suggested step only when supported by high-confidence visual evidence, as required by the verification process below.

\vspace{-15pt}
\paragraph{Coarse to fine annotation.}
As shown in \cref{fig:annotation_pipeline}, we propose a hierarchical method to generate four levels of semantic annotations. 
It first identifies experimental phases and locates atomic action intervals within each phase.
It then assigns labels from the corresponding phase-specific action vocabulary and writes captions describing the operations, objects, and visible state changes.
At each level, the agent uses the preceding context to guide evidence retrieval, retrieve relevant observations from the bank, and invokes further tool calls on selected frames or regions when the stored information is insufficient.
Earlier decisions remain open to revision as additional evidence becomes available.
For example, in the filtration sequence shown in \cref{fig:annotation_pipeline}, liquid is first added to the source container. Later steps show that this liquid washes out the remaining material and is then poured into the funnel. Based on these steps and the object masks, we change the initial action label to \emph{rinse container}.

% the harness proceeds from coarse to fine through the four annotation levels of \cref{sec:dataset}. 
% It first recognizes the phases present in the recording, segments each phase into atomic actions, assigns labels from the phase-specific action vocabulary, and captions each action, its objects, and visible state changes. 
% Each stage inherits the preceding context and gathers only the evidence needed for its decisions. 
% The required evidence varies across videos, so the agent adaptively queries the information bank, runs additional tools on relevant frames or regions, and revisits earlier decisions when necessary. 
% The harness permits such queries and revisions at every stage.

\vspace{-10pt}
\paragraph{Verification.}
Quality control is enforced inside the annotation loop.
When the agent submits its annotations for a level, it must attach the high-confidence evidence behind each decision, such as the frames it relies on and the segment boundaries it proposes.
Then, a separate quality-control agent reviews the submission without access to the context in which the annotation was produced, since an agent that sees the original reasoning tends to confirm it.
It checks the evidence references, the segment boundaries, and the assignment of each action to its parent phase, and returns the submission to the annotating agent for revision when a check fails.
Two chemistry PhDs audited 103 randomly sampled videos across all eight annotation components (four visual and four semantic).
For the visual components, auditors inspected the evidence frames attached to each action, focusing on manipulated apparatus, reagent labels, instrument readings, and hand--object interactions rather than uninvolved items on the bench.
Pass rates are reported at the video level, where a video fails a given criterion if any of the eight components contains an error meeting that criterion.
We define major errors as flaws that compromise annotation validity, such as hallucinations, factual inaccuracies, or grossly incorrect detections and segmentations; under this criterion, 94.2\% of the sampled videos pass.
Counting minor errors as well (e.g., slight timestamp drift or localized mask imperfections on transparent glassware rims that still identify the correct instance, beyond standard pixel-level tolerance), the strict pass rate is 89.3\%. Implementation details and audit criteria are provided in \cref{app:annotation_implementation}.

\subsection{VQA Benchmark}
\label{sec:vqa_construction}
Using the visual and semantic annotations of each recording, EgoChemAgent constructs EgoChemBench, a benchmark of $2,017$ open-ended questions spanning $14$ task types.
The tasks assess \emph{semantic}, \emph{spatial}, and \emph{temporal} understanding, from interpreting experimental operations to localizing objects and recovering action sequences.
%
% Once the visual and semantic annotations of a recording are complete, EgoChemAgent builds EgoChemBench from them without further manual input.
% The benchmark contains 2,017 open-ended questions in 14 task types, which we group into \emph{semantic}, \emph{spatial}, and \emph{temporal} understanding; 
%
\Cref{fig:annotation_pipeline} shows representative questions from each task group and their supporting visual evidence.

\textbf{Semantic understanding} comprises \emph{Experiment Identification} (\textbf{EI}), identifying the experimental phase or goal; \emph{Direction Discrimination} (\textbf{DD}), distinguishing manipulation or transfer directions and state transitions; \emph{Instance Binding} (\textbf{IB}), verifying object identity across moments during transfers; \emph{Cross-segment Traceability} (\textbf{CT}), tracing reagent or vessel lineage across distant segments; and \emph{Evidence Sufficiency} (\textbf{ES}), judging whether visible cues suffice to verify a claim.
\textbf{Spatial understanding} comprises \emph{Instance Discovery, Classification and Localization} (\textbf{DCL}), exhaustively detecting and categorizing visible apparatus; \emph{Conditional Localization and Counting} (\textbf{CLC}), counting and boxing objects under attribute or spatial constraints; \emph{Handheld Object Role Localization} (\textbf{HOL}), localizing objects by hand-interaction roles; \emph{Device-Display-Reading Binding} (\textbf{DDR}), linking instruments, displays, and visible readings; and \emph{Cross-frame Object-State Binding} (\textbf{COS}), localizing the same instance across frames as its state evolves.
\textbf{Temporal understanding} comprises \emph{Event Temporal Localization} (\textbf{ETL}), grounding the boundaries of a target action; \emph{Actual Sequence and Step Insertion} (\textbf{ASI}), ordering observed operations or placing a candidate step into the sequence; \emph{Video Segmentation and Classification} (\textbf{VSC}), partitioning clips into labeled atomic actions; and \emph{All-occurrence Localization} (\textbf{AOL}), finding every interval of a repeated action.
Definitions and worked examples for all 14 task types are provided in \cref{app:benchmark_types}.

\vspace{-14pt}
\paragraph{Question generation.}
The chemistry PhDs developed a question template for each task type, and the agent generates questions from these templates using only the annotations of each video as its source of factual information. 
For each video, the generator controls the number of questions and their distribution across task types to cover diverse abilities rather than overrepresenting those easiest to generate. 
Within each type, we prioritize long-horizon, counterfactual, and multi-step questions whenever the recorded context supports a verifiable answer.
Each question is stored with a reference answer and supporting evidence, including the relevant interval in the source video, frames containing decisive visual cues, and detected objects referenced in the answer. 
These links make each question traceable to its source during review and provide supervision for models to associate answers with the visual observations supporting them.

\vspace{-12pt}
\paragraph{Verification.}
Mirroring \cref{sec:annotation_pipeline}, a separate verification agent receives each question, its reference answer, and the bound evidence, but not the annotations or reasoning used during generation, so that it does not inherit the generator's assumptions.
It evaluates each question along two dimensions.
First, it checks consistency with the evidence: questions whose reference answers contradict the supporting frames (e.g., object-identification questions naming entities absent from the detections) are returned to the generator for revision and resubmission until they pass.
Second, it assesses difficulty: questions answerable without viewing the video, or that merely restate a single annotation, are discarded rather than revised.
Finally, since verifying counterfactual, multi-step logical, and long-horizon questions against raw recordings is highly time-intensive even for domain experts, making exhaustive manual review impractical, we invited two PhDs in chemistry to verify a random sample of $527$ questions ($26.1\%$).
Under a strict protocol in which any flaw, including an incorrect answer, insufficient supporting evidence, or ambiguous wording, invalidates a question, 95.1\% of the sample passed.
\section{Experiments}
\label{sec:experiments}

\label{sec:benchmark_evaluation}

\begin{table*}[t]
    \centering
    \caption{\textbf{MLLM results on EgoChemBench} across 14 task types. Semantic averages two judge models; Overall macro-averages the three groups. Bold marks column maxima. Dimension abbreviations follow \cref{sec:vqa_construction}.}
    \label{tab:benchmark_results}
    \vspace{-4pt}
    \footnotesize
    \setlength{\tabcolsep}{2pt}
    \begin{tabular*}{\textwidth}{@{\extracolsep{\fill}}l*{15}{r}@{}}
        \toprule
        Model & \multicolumn{5}{c}{Semantic} & \multicolumn{5}{c}{Spatial} & \multicolumn{4}{c}{Temporal} & Overall \\
        \cmidrule(lr){2-6}\cmidrule(lr){7-11}\cmidrule(lr){12-15}
        & EI & DD & IB & CT & ES & DCL & CLC & HOL & DDR & COS & ETL & ASI & VSC & AOL & \\
        \midrule
        \egochemModelLogo{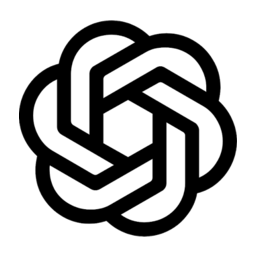}GPT-6 Astra~\cite{openai2026astra} & 71.22 & 83.98 & 67.91 & \textbf{91.48} & \textbf{92.14} & 43.09 & 47.11 & \textbf{56.00} & \textbf{85.75} & \textbf{82.56} & 52.22 & 85.84 & \textbf{49.87} & 35.24 & \textbf{64.84} \\
        \egochemModelLogo{gpt}GPT-6.1 Sol~\cite{openai2026sol} & 74.74 & 79.04 & 68.99 & 84.83 & 83.76 & 47.99 & 46.70 & 55.48 & 69.27 & 74.28 & 55.35 & 79.86 & 46.50 & 41.06 & 63.18 \\
        \egochemModelLogo{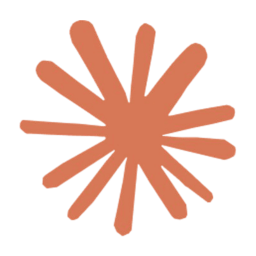}Claude Opus 5.5~\cite{anthropic2026opus55} & 73.96 & 79.51 & \textbf{74.97} & 81.46 & 69.82 & \textbf{55.63} & \textbf{55.41} & 51.06 & 41.69 & 80.70 & \textbf{60.65} & 70.49 & 36.22 & \textbf{47.65} & 62.37 \\
        \egochemModelLogo{gpt}GPT-6.1 Terra~\cite{openai2026terra} & \textbf{77.00} & 82.38 & 64.40 & 82.61 & 79.85 & 54.11 & 51.16 & 52.26 & 58.53 & 79.18 & 49.13 & 85.71 & 48.58 & 35.13 & 62.12 \\
        \egochemModelLogo{claude}Claude Sonnet 5.5~\cite{anthropic2026sonnet55} & 69.72 & 67.91 & 64.94 & 84.87 & 68.88 & 54.84 & 51.89 & 41.09 & 72.54 & 71.14 & 54.16 & 68.45 & 38.79 & 38.81 & 59.22 \\
        \egochemModelLogo{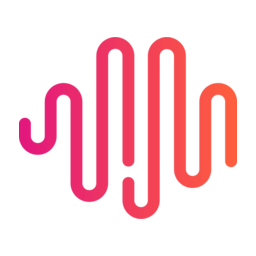}MiniMax-M3~\cite{minimax2026m3} & 61.00 & \textbf{86.52} & 54.98 & 80.55 & 78.51 & 39.94 & 37.98 & 41.72 & 62.19 & 64.41 & 41.26 & 74.79 & 35.84 & 33.94 & 54.32 \\
        \egochemModelLogo{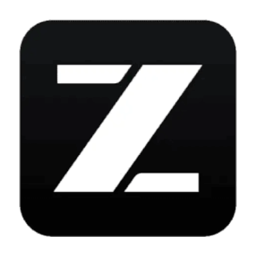}GLM-5.3-Flash~\cite{zai2026glm53flash} & 62.63 & 83.83 & 52.70 & 72.16 & 68.85 & 22.34 & 18.64 & 23.44 & 41.50 & 62.55 & 54.37 & 78.61 & 44.48 & 37.03 & 50.14 \\
        \egochemModelLogo{gpt}GPT-6 Luna~\cite{openai2026luna} & 63.50 & 64.62 & 61.14 & 72.21 & 77.57 & 31.93 & 29.15 & 32.26 & 43.16 & 77.51 & 39.27 & 59.91 & 17.72 & 28.39 & 48.49 \\
        \egochemModelLogo{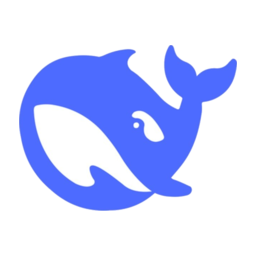}DeepSeek-V4.1-Flash~\cite{deepseek2026flash1017} & 58.96 & 82.21 & 48.97 & 70.90 & 70.95 & 13.90 & 7.99 & 18.49 & 63.59 & 41.63 & 50.64 & \textbf{86.32} & 28.05 & 30.64 & 46.15 \\
        \egochemModelLogo{claude}Claude Haiku 5.5~\cite{anthropic2026haiku55} & 60.10 & 64.34 & 41.30 & 53.43 & 55.40 & 52.76 & 39.81 & 43.26 & 43.71 & 52.05 & 27.98 & 70.75 & 10.93 & 18.99 & 43.48 \\
        \egochemModelLogo{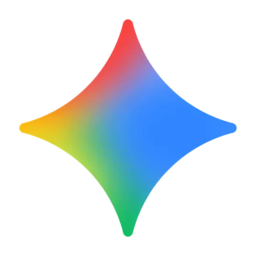}Gemini 3.8 Flash~\cite{google2026gemini38flash} & 65.89 & 57.29 & 45.57 & 60.69 & 49.02 & 24.83 & 16.22 & 35.91 & 56.15 & 42.93 & 32.89 & 59.86 & 10.95 & 12.94 & 38.13 \\
        \bottomrule
    \end{tabular*}
    \par\smallskip
    \vspace{-16pt}
\end{table*}

\subsection{Main Results on EgoChemBench}
\label{sec:main_results}

\paragraph{Evaluated models.}
We evaluate $11$ MLLMs on EgoChemBench: Claude Opus 5.5~\cite{anthropic2026opus55}, Claude Sonnet 5.5~\cite{anthropic2026sonnet55}, and Claude Haiku 5.5~\cite{anthropic2026haiku55}; GPT-6 Astra~\cite{openai2026astra}, GPT-6.1 Sol~\cite{openai2026sol}, GPT-6.1 Terra~\cite{openai2026terra}, and GPT-6 Luna~\cite{openai2026luna}; and MiniMax-M3~\cite{minimax2026m3}, GLM-5.3-Flash~\cite{zai2026glm53flash}, DeepSeek-V4.1-Flash~\cite{deepseek2026flash1017}, and Gemini 3.8 Flash~\cite{google2026gemini38flash}.

\vspace{-10pt}
\paragraph{Evaluation protocol.}
We evaluate 14 task types grouped into semantic, spatial, and temporal understanding.
For semantic questions, Qwen3.8-Max and Gemini 3.1 Pro independently score each response against question-specific criteria, and we average the two scores.
Across all semantic questions, the two models show strong inter-judge agreement ($r = 0.973$); on a random sample of 117 items blind-scored by a chemistry expert, two judging LLMs each independently achieve $r > 0.95$ with the human expert. The validation protocol and per-judge results are provided in \cref{sec:judge_validation}.
Spatial questions are scored by micro-averaged F1 over IoU thresholds $\mathcal{T}=\{0.50,0.55,\ldots,0.95\}$, pooling $\mathrm{TP}_{\tau}$, $\mathrm{FP}_{\tau}$, and $\mathrm{FN}_{\tau}$ across all spatial questions at each $\tau$.
For DDR and COS, true positives additionally require the LLM judges to verify readings and cross-frame identity, respectively.
Temporal questions are scored by averaging per-question scores $s_i$ over the $N_{\mathrm{time}}$ valid questions, each on a 0--100 scale and using the metric appropriate to its task: temporal IoU for ETL, joint temporal--action F1@0.5 for VSC, event F1@0.5 for AOL, and the mean of the two judges' scores for ASI.
Accordingly, $S_{\mathrm{spat}} = \frac{100}{|\mathcal{T}|}\sum_{\tau\in\mathcal{T}} \frac{2\mathrm{TP}_{\tau}}{2\mathrm{TP}_{\tau}+\mathrm{FP}_{\tau}+\mathrm{FN}_{\tau}}$ and $S_{\mathrm{time}} = \frac{1}{N_{\mathrm{time}}}\sum_{i=1}^{N_{\mathrm{time}}} s_i$, with the \textbf{Overall} score defined as $(S_{\mathrm{sem}} + S_{\mathrm{spat}} + S_{\mathrm{time}}) / 3$.

\vspace{-12pt}
\paragraph{Overall performance.}
As \cref{tab:benchmark_results} shows, GPT-6 Astra (64.84) leads overall, ahead of GPT-6.1 Sol (63.18) and Claude Opus 5.5 (62.37), with complementary subtask strengths. 
All 11 models score highest on the semantic group.
Among the top five models, moreover, semantic scores vary far more than spatial or temporal scores: frontier models differ little in what they see and mainly in how they reason over it, suggesting recent training has improved reasoning rather than perception.
Spatial and temporal scores correlate with model scale.
Smaller open-source and flash-tier models fall far behind large frontier models on both dimensions.
Within the weaker tier, the two dimensions behave independently:GLM-5.3-Flash reaches a frontier-level temporal score, but its spatial score remains very low, whereas Claude Haiku 5.5 shows the reverse profile.
At the task level, difficulty follows the form of the required output.
Scores are uniformly low on VSC, AOL, DCL, CLC, and HOL, which are exactly the tasks that require an exhaustive, structured answer over the whole video or frame in the form of timestamps, boxes, or counts.
In contrast, DD, and ASI can be answered largely from procedural priors about chemical practice and depend less on the video itself; on these tasks, weaker models match or even exceed the frontier models. For example, MiniMax-M3 leads DD (86.52) and DeepSeek-V4.1-Flash leads ASI (86.32) outright.
Moreover, the models leading the most tasks come from different families: five of the six tasks led by GPT-6 Astra (CT, ES, HOL, DDR, and COS) involve fine-grained binding, state tracking, or reading of specific targets, whereas four of the five tasks led by Claude Opus 5.5 (DCL, CLC, ETL, and AOL) are exhaustive localization tasks, which points to different training emphases at the frontier. The performance--cost Pareto frontier is shown in \cref{app:performance_cost}.

\begin{figure}[t]
    \centering
    \includegraphics[width=0.95\columnwidth]{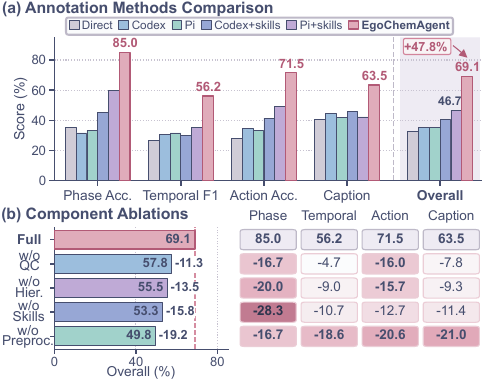}
    \caption{\textbf{Comparison and ablation of EgoChemAgent.} 
    \textbf{(a)} Comparison with direct prompting and agent baselines across four metrics (\emph{Acc.}: accuracy) and their mean (\emph{Overall}). 
    \textbf{(b)} Component ablations (\emph{w/o}: without; \emph{QC}: quality control; \emph{Hier.}: hierarchical annotation; \emph{Skills}: domain skills; \emph{Preproc.}: video preprocessing), showing overall scores and per-metric drops relative to the \emph{Full}.}
    \label{fig:c_a_results}
    \vspace{-10pt}
\end{figure}

\subsection{Comparison and Ablation of EgoChemAgent}
\label{sec:annotation_comparison}

\paragraph{Expert references and metrics.}
We compare EgoChemAgent with alternative pipelines and ablate its components on 60 full videos expert-selected for high scene complexity. Two chemistry PhDs annotated all four semantic levels, with disagreements adjudicated by a senior chemistry professor. We report phase accuracy, temporal F1@0.5, action accuracy@0.5, and rubric-based caption score.

\vspace{-10pt}
\paragraph{Comparison with baselines.}
We compare EgoChemAgent with direct prompting and two general-purpose agent harnesses, all built on GPT-6.1 Sol; rubrics, baseline configurations, and implementation details are given in \cref{app:comparison_settings}.
For direct prompting, we sample one frame per second, tile each consecutive 10-second block into a timestamped montage, and feed the montages covering the full recording to the model.
The agent baselines, Codex~\cite{openai2026codexharness} and Pi~\cite{pi2026harness}, receive the original video and annotate all four semantic levels, using the same preprocessed inputs, tools, basic skills, and maximum step limit as EgoChemAgent.
To isolate the effect of chemistry knowledge from that of the agent, we also test Codex and Pi with the same chemistry skills stripped of EgoChemAgent-specific instructions).
EgoChemAgent outperforms the strongest baseline on all four metrics (\cref{fig:c_a_results}(a)).
A general-purpose agent harness on its own brings almost no benefit: Codex and Pi reach overall scores within three points of direct prompting, so harness-level capabilities such as tool calling and multi-turn iteration do not materially improve annotation quality unless they are guided by domain knowledge.
Adding the chemistry skills raises phase and action accuracy for both harnesses, but leaves temporal F1 and caption score essentially unchanged.
This split is expected, since the chemistry skills convey domain vocabulary and decision rules and can therefore correct label-level errors about which phase or which action is taking place, whereas temporal boundaries and caption quality depend on fine-grained visual evidence gathered from the video, which static domain skills cannot supply.
Even with the chemistry skills, the gap to EgoChemAgent remains large and roughly even across the four metrics, which indicates that our architectural components beyond the skills, namely hierarchical annotation and quality control, contribute to every annotation level rather than patching a single weakness.

\vspace{-10pt}
\paragraph{Ablation study.}
To examine these components individually, we remove offline preprocessing, the domain skills and tools, hierarchical annotation, or quality control from the full pipeline (\cref{fig:c_a_results}(b)).
All four components are necessary, and their effects are also clearly divided.
Removing preprocessing hurts temporal F1 and caption score the most, and the caption score falls back to the level of the baselines, which shows that both temporal localization and description quality rely on the visual information bank.
Removing the skills and tools hurts phase accuracy the most, which agrees with the comparison above, where the skills are what lift phase accuracy for the generic harnesses.
Removing quality control mainly lowers action and phase accuracy while leaving temporal F1 largely intact, which suggests that letting the MLLM check its own output is most effective at catching label errors at the semantic level.

\section{Analysis}
\label{sec:analysis}

\begin{figure*}[t]
\centering
\includegraphics[width=0.97\textwidth]{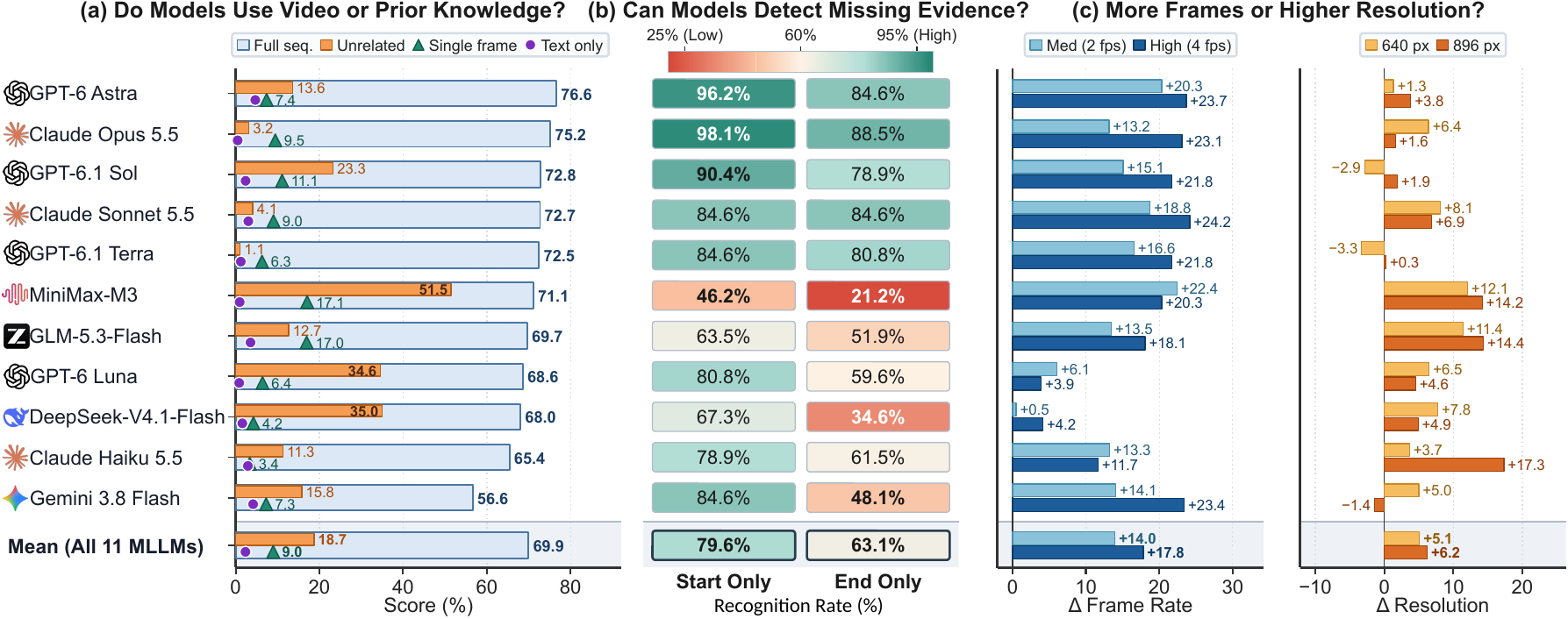}
\caption{\textbf{Visual evidence analysis across 11 MLLMs.}
\textbf{(a)} Scores under four visual-input conditions; unrelated videos share the same experimental phase.
\textbf{(b)} Recognition rates of insufficient evidence on expert-selected questions; \emph{Start Only} removes the ending and \emph{End Only} removes the beginning.
\textbf{(c)} Score changes ($\Delta$) with increased frame rate (relative to 1~fps) or resolution (relative to 320~px).}
\label{fig:visual_evidence}
\end{figure*}

\subsection{Diagnostic Analysis of Visual Evidence}
\label{sec:visual_evidence}

\paragraph{Do Models Use Video or Prior Knowledge?}

High scores on chemical experiment understanding may reflect either understanding of the target video or reliance on chemical knowledge and experimental-phase priors. 
To examine whether our benchmark distinguishes these sources of performance, we randomly sample 69 questions and evaluate 11 MLLMs under four input conditions: the full video, an unrelated video from the same experimental phase, a single frame from the target video, and text alone. As shown in \cref{fig:visual_evidence}(a), every model performs best with the full video. 
Unrelated same-phase videos yield higher scores than single frames on average, suggesting that phase-level visual context can support some predictions even without the target sequence. 
Under the text-only condition, all models score near zero, confirming that our questions cannot be solved through question wording or text-only shortcuts without visual input.

Notably, lightweight models such as MiniMax-M3 and DeepSeek-V4.1-Flash retain substantial scores on unrelated videos, consistent with their matching or even exceeding flagship models on EI/DD/ASI, which rely more on internal knowledge.
This suggests that their competitive performance partly reflects a stronger tendency to answer from prior knowledge rather than more accurate perception of the target video.
Conversely, Claude Opus 5.5 and GPT-6 Astra drop sharply under substitution, confirming stronger grounding in target-video evidence.

\vspace{-10pt}
\paragraph{Can Models Detect Missing Evidence?}
We next test whether models recognize when essential evidence is missing, rather than reconstructing the procedure from the remaining footage.
Chemistry PhDs selected 52 questions requiring both the opening and closing video portions; we truncate either portion (\emph{Start Only} / \emph{End Only}) and measure whether models correctly report insufficient evidence. As shown in \cref{fig:visual_evidence}(b), rcognition rates are markedly lower under \emph{End Only} than \emph{Start Only}: models are less sensitive to missing earlier steps than to missing later ones, because when only the beginning is shown, later operations and final states have visibly not yet appeared, making the gap obvious.

\vspace{-10pt}
\paragraph{More Frames or Higher Resolution?}
To examine how visual input quality affects performance, we randomly sampled 58 questions spanning semantic, spatial, and temporal categories. We evaluated models at three manually specified levels (low, medium, and high) of frame sampling rate (1, 2, and 4 frames per second) and resolution (320, 640, and 896 pixels). As \cref{fig:visual_evidence}(c) shows, increasing the frame sampling rate yielded larger performance gains than increasing resolution, suggesting that temporal coverage is more likely to constrain performance than the spatial detail of individual frames. 
Extra frames may reveal otherwise missed operations, state changes, and critical evidence, whereas higher resolution primarily improves the visibility of details within already sampled frames. 
For both factors, gains are concentrated between low and medium settings with diminishing returns thereafter, echoing the importance of accessible visual evidence observed in our preprocessing ablation (\cref{sec:annotation_comparison}).

\begin{table*}[t]
    \centering
    \caption{\textbf{Performance comparison of EgoChem-VL against baselines.} \textbf{(a)} performance on the held-out test split ($n=303$ items). \textbf{(b)} performance on external benchmarks. Bold marks column maxima. \textcolor{ForestGreen!60!black}{Green}: gains over the Qwen3.5 base.}
    \label{tab:training_value}
    \vspace{-2mm}
    \scriptsize
    \setlength{\tabcolsep}{3pt}
    \renewcommand{\arraystretch}{0.92}
    \newcommand{\gain}[1]{\textcolor{ForestGreen!60!black}{\scriptsize(+#1)}\hspace{1pt}}
    \begin{tabularx}{\textwidth}{@{\extracolsep{\fill}}lrrrr|rrr@{}}
        \toprule
        & \multicolumn{4}{c|}{\textbf{(a) In-domain EgoChem Performance}} & \multicolumn{3}{c}{\textbf{(b) External Zero-shot Transfer}} \\
        \cmidrule(lr){2-5}\cmidrule(lr){6-8}
        Model & Semantic & Spatial & Temporal & Overall & BEAKER & ChemEq25 & E.T.\ Bench \\
        \midrule
        GPT-6.1 Sol          & 79.63 & 64.75 & 52.47 & 65.62 & \textbf{62.21} & \textbf{16.29} & 25.57 \\
        DeepSeek-V4.1-Flash  & 68.25 & 36.78 & 41.62 & 48.88 & 56.25 & 15.75 & 23.09 \\
        MiMo-Embodied-7B     & 32.25 & 23.53 & 13.33 & 23.04 & 45.53 &  4.55 & 22.53 \\
        Embodied-R1.5-8B-SFT & 26.88 & 16.79 & 12.93 & 18.87 & 40.31 &  9.77 & 20.31 \\
        \midrule
        Qwen3.5-4B           & 35.38 &  8.20 & 29.95 & 24.51 & 39.91 &  6.75 & 26.26 \\
        EgoChem-VL-4B        & \gain{23.25}58.63 & \gain{55.95}64.15 & \gain{23.20}53.15 & \gain{34.13}58.64 & \gain{8.70}48.61 & \gain{4.42}11.17 & \gain{8.23}34.49 \\
        Qwen3.5-9B           & 45.00 & 12.43 & 29.40 & 28.94 & 45.47 &  8.18 & 31.16 \\
        EgoChem-VL-9B        & \gain{38.13}\textbf{83.13} & \gain{59.50}\textbf{71.93} & \gain{41.82}\textbf{71.22} & \gain{46.49}\textbf{75.43} & \gain{7.48}52.95 & \gain{3.20}11.38 & \gain{4.79}\textbf{35.95} \\
        \bottomrule
    \end{tabularx}
    \vspace{-4mm}
\end{table*}

\subsection{Training Value of EgoChem}
\label{sec:training_value}

% \vspace{-10pt}
\paragraph{Performance on EgoChem.}
% We partition the 1,080 videos into 873 training and 207 test recordings (1,714 and 303 VQA items, respectively). 
We partition the 1,080 videos into 873 training and 207 test recordings (1,714 and 303 VQA items, respectively). All recordings from the same experimental run are assigned to the same split, with no duplicated or temporally overlapping footage shared between training and test sets.
Using this data, we fine-tune Qwen3.5-4B and Qwen3.5-9B to produce \textbf{EgoChem-VL-4B} and \textbf{EgoChem-VL-9B}. 
On the held-out test split (\cref{tab:training_value}a), these models demonstrate substantial performance gains over their base versions: EgoChem-VL-4B improves the Overall score from 24.51 to 58.64, while EgoChem-VL-9B advances from 28.94 to 75.43. 
Notably, both models show strong scaling in spatial understanding, and EgoChem-VL-9B outperforms the frontier-grade GPT-6.1 Sol (75.43 vs.\ 65.62).

\vspace{-12pt}
\paragraph{Performance on External Benchmarks.}
To evaluate our datasets' broader utility, we test EgoChem-VL models on three external tasks (\cref{tab:training_value}b), namely BEAKER~\cite{lin2026beaker} for lab reasoning, ChemEq25~\cite{hossain2025chemeq25} for apparatus localization, and E.T.\ Bench~\cite{liu2024etbench} for procedural captioning.
EgoChem supervision consistently improves performance across all benchmarks.
EgoChem-VL-9B shows pronounced transfer, gaining 15.37\% to 39.11\% relative to the base model and surpassing the GPT-6.1 Sol baseline on E.T.\ Bench.
These results confirm that EgoChem may provide a generalizable foundation for laboratory-oriented MLLMs.
\Cref{app:external_transfer} provides full evaluation details and sub-metric breakdowns.

\vspace{-10pt}

\section{Conclusion}
\label{sec:conclusion}

This paper presents EgoChem, a first-person video dataset of real-world, unscripted chemical work across 17 laboratories, together with visual and semantic annotations.
We further develop EgoChemAgent, an agent-harness-based annotation method, and construct EgoChemBench with 2,017 open-ended questions across 14 task types.
Our evaluations of 11 MLLMs reveal persistent limitations in spatiotemporal grounding and evidence-aware reasoning, highlighting the gap in understanding chemical experiments.
Fine-tuning on EgoChem not only substantially improves performance on its held-out split but also yields consistent gains on three out-of-domain benchmarks, demonstrating its value as both an evaluation benchmark and a transferable training resource for embodied understanding of chemical experiments. 

% However, EgoChem has several limitations.
% First, the eight expert-defined phases cover most routine synthesis and purification operations, not all chemical practice.
% Second, although a single head-mounted camera makes data collection easier to scale, it lacks multi-view coverage, leaving self-occluded operations unrecoverable.
% Third, because verifying chemical annotations demands substantial expert time, making exhaustive manual review impractical, only $26.1\%$ of the benchmark questions were manually audited.
% Finally, although these gains hold on three external benchmarks, they may not generalize to broader laboratory settings.

% This paper presents EgoChem, a first-person video dataset of real-world, unscripted chemical work across 17 laboratories, together with instance-level visual and hierarchical procedural annotations. 
% We further develop EgoChemAgent, an agent-harness-based annotation method, and construct EgoChemBench with 2,017 open-ended questions across 14 task types. 
% Our evaluations of 11 MLLMs reveal persistent limitations in spatiotemporal grounding and evidence-aware reasoning, highlighting the gap in understanding chemical experiments.
% Fine-tuning on EgoChem substantially improves model performance, demonstrating its value as both an evaluation benchmark and a training resource for embodied understanding of chemical experiments.

{
    \small
    \bibliographystyle{ieeenat_fullname}
    \bibliography{main}

\begin{thebibliography}{48}
\providecommand{\natexlab}[1]{#1}
\providecommand{\url}[1]{\texttt{#1}}
\expandafter\ifx\csname urlstyle\endcsname\relax
  \providecommand{\doi}[1]{doi: #1}\else
  \providecommand{\doi}{doi: \begingroup \urlstyle{rm}\Url}\fi

\bibitem[Addendum to GPT-6 Astra System Card: GPT-6.1 Sol()]{openai2026sol}
Addendum to GPT-6 Astra System Card: GPT-6.1 Sol.
\newblock {OpenAI. 2026}.
\newblock URL: \url{https://deploymentsafety.openai.com/gpt-6-1-sol}.

\bibitem[Addendum to GPT-6 Astra System Card: GPT-6.1 Terra()]{openai2026terra}
Addendum to GPT-6 Astra System Card: GPT-6.1 Terra.
\newblock {OpenAI. 2026}.
\newblock URL: \url{https://deploymentsafety.openai.com/gpt-6-1-terra}.

\bibitem[Carion et~al.(2026)Carion, Gustafson, Hu, Debnath, Hu, Suris, Ryali,
  Alwala, Khedr, Huang, Lei, Ma, Guo, Kalla, Marks, Greer, Wang, Sun,
  R{\"a}dle, Afouras, Mavroudi, Xu, Wu, Zhou, Momeni, Hazra, Ding, Vaze,
  Porcher, Li, Li, Kamath, Cheng, Doll{\'a}r, Ravi, Saenko, Zhang, and
  Feichtenhofer]{sam3}
Nicolas Carion, Laura Gustafson, Yuan-Ting Hu, Shoubhik Debnath, Ronghang Hu,
  Didac Suris, Chaitanya Ryali, Kalyan~Vasudev Alwala, Haitham Khedr, Andrew
  Huang, Jie Lei, Tengyu Ma, Baishan Guo, Arpit Kalla, Markus Marks, Joseph
  Greer, Meng Wang, Peize Sun, Roman R{\"a}dle, Triantafyllos Afouras,
  Effrosyni Mavroudi, Katherine Xu, Tsung-Han Wu, Yu Zhou, Liliane Momeni,
  Rishi Hazra, Shuangrui Ding, Sagar Vaze, Francois Porcher, Feng Li, Siyuan
  Li, Aishwarya Kamath, Ho~Kei Cheng, Piotr Doll{\'a}r, Nikhila Ravi, Kate
  Saenko, Pengchuan Zhang, and Christoph Feichtenhofer.
\newblock {SAM 3}: Segment anything with concepts.
\newblock In \emph{International Conference on Learning Representations}, 2026.

\bibitem[Cheng et~al.(2024)Cheng, Fang, Yu, Zhou, Li, Tian, Li, Han, and
  Liu]{cheng2024videgothink}
Sijie Cheng, Kechen Fang, Yangyang Yu, Sicheng Zhou, Bohao Li, Ye Tian,
  Tingguang Li, Lei Han, and Yang Liu.
\newblock {VidEgoThink}: Assessing egocentric video understanding capabilities
  for embodied {AI}.
\newblock arXiv preprint 2410.11623, 2024.

\bibitem[Cheng et~al.(2023)Cheng, Shan, Hassen, Higgins, and Fouhey]{hand23}
Tianyi Cheng, Dandan Shan, Ayda Hassen, Richard Higgins, and David Fouhey.
\newblock Towards a richer {2D} understanding of hands at scale.
\newblock In \emph{Advances in Neural Information Processing Systems}, pages
  30453--30465, 2023.

\bibitem[Claude Haiku 5.5 System Card()]{anthropic2026haiku55}
Claude Haiku 5.5 System Card.
\newblock {Anthropic. 2026}.
\newblock URL: \url{https://www.anthropic.com/claude-haiku-5-5-system-card}.

\bibitem[Claude Opus 5.5 System Card()]{anthropic2026opus55}
Claude Opus 5.5 System Card.
\newblock {Anthropic. 2026}.
\newblock URL: \url{https://www.anthropic.com/claude-opus-5-5-system-card}.

\bibitem[Claude Sonnet 5.5 System Card()]{anthropic2026sonnet55}
Claude Sonnet 5.5 System Card.
\newblock {Anthropic. 2026}.
\newblock URL: \url{https://www.anthropic.com/claude-sonnet-5-5-system-card}.

\bibitem[Codex()]{openai2026codexharness}
Codex.
\newblock {OpenAI. 2026}.
\newblock URL: \url{https://github.com/openai/codex}.

\bibitem[Cong et~al.(2025)Cong, Smerkous, Wang, Yin, Zhang, Jin, Wang,
  Gerasimiuk, Dinesh, Smerkous, et~al.]{cong2025labos}
Le Cong, David Smerkous, Xiaotong Wang, Di Yin, Zaixi Zhang, Ruofan Jin, Yinkai
  Wang, Michal Gerasimiuk, Ravi~K. Dinesh, Alex Smerkous, et~al.
\newblock {LabOS}: The {AI-XR} co-scientist that sees and works with humans.
\newblock arXiv preprint 2510.14861, 2025.

\bibitem[Damen et~al.(2022)Damen, Doughty, Farinella, Furnari, Kazakos, Ma,
  Moltisanti, Munro, Perrett, Price, et~al.]{damen2022epic}
Dima Damen, Hazel Doughty, Giovanni~Maria Farinella, Antonino Furnari,
  Evangelos Kazakos, Jian Ma, Davide Moltisanti, Jonathan Munro, Toby Perrett,
  Will Price, et~al.
\newblock Rescaling egocentric vision: Collection, pipeline and challenges for
  {EPIC-KITCHENS-100}.
\newblock \emph{IJCV}, 130:\penalty0 33--55, 2022.

\bibitem[{DeepSeek-AI} et~al.(2026){DeepSeek-AI}, Xu, Li, Lin, Xue, Xian, Xu,
  Wu, Zhang, Deng, Yu, et~al.]{deepseek2026flash1017}
{DeepSeek-AI}, Anyi Xu, B. Li, Bangcai Lin, Bing Xue, BingCheng Xian, Bingzheng
  Xu, Bochao Wu, Bowei Zhang, Boyi Deng, C.~C. Yu, et~al.
\newblock {DeepSeek-V4.1-Flash}: Pushing the limits of {KV} cache compression.
\newblock CoRR, abs/2609.19969, 2026.
\newblock URL: \url{https://arxiv.org/abs/2609.19969}. 1017 release:
  \url{https://api-docs.deepseek.com/news/news261017/}.

\bibitem[Deng et~al.(2026)Deng, Yang, Yu, Spencer, Bansal, Chen, Yeung-Levy,
  and Wang]{deng2025scivideobench}
Andong Deng, Taojiannan Yang, Shoubin Yu, Lincoln Spencer, Mohit Bansal, Chen
  Chen, Serena Yeung-Levy, and Xiaohan Wang.
\newblock {SciVideoBench}: Benchmarking scientific video reasoning in large
  multimodal models.
\newblock In \emph{ICML}, 2026.

\bibitem[{DJI}(2026)]{dji2026action5pro}
{DJI}.
\newblock {Osmo Action 5 Pro} specifications.
\newblock Product specifications, 2026.

\bibitem[Gabrieli et~al.(2025)Gabrieli, Morales, Christofidellis, Graziani,
  Giovannini, Zipoli, Thakkar, Foncubierta, Manica, and
  Ruch]{gabrieli2025labactions}
Gianmarco Gabrieli, Irina~Espejo Morales, Dimitrios Christofidellis, Mara
  Graziani, Andrea Giovannini, Federico Zipoli, Amol Thakkar, Antonio
  Foncubierta, Matteo Manica, and Patrick~W. Ruch.
\newblock Activity recognition in scientific experimentation using multimodal
  visual encoding.
\newblock \emph{Digital Discovery}, 4:\penalty0 393--402, 2025.

\bibitem[Gao et~al.(2026)Gao, Fu, Liu, Luo, Zhang, Li, Lan, Wang, Li, Jiang,
  et~al.]{gao2026labscriptai}
Yuan Gao, Lihao Fu, Yujie Liu, Yizhou Luo, Jianzhi Zhang, Wenzhuo Li, Yunquan
  Lan, Yanjing Wang, Yingyi Li, Han Jiang, et~al.
\newblock Execution-aware agent harness for accessible and responsible
  synthetic biology automation.
\newblock bioRxiv preprint 2025.09.30.679666, version 3, 2026.

\bibitem[Gemini 3.8 Flash()]{google2026gemini38flash}
Gemini 3.8 Flash.
\newblock {Google DeepMind. 2026}.
\newblock URL:
  \url{https://deepmind.google/models/model-cards/gemini-3-8-flash/}.

\bibitem[{GLM-5 Team} et~al.(2026){GLM-5 Team}, Zeng, Lv, Hou, Du, Zheng, Chen,
  Yin, Ge, Xie, Wang, et~al.]{zai2026glm53flash}
{GLM-5 Team}, Aohan Zeng, Xin Lv, Zhenyu Hou, Zhengxiao Du, Qinkai Zheng, Bin
  Chen, Da Yin, Chendi Ge, Chengxing Xie, Cunxiang Wang, et~al.
\newblock {GLM-5}: from vibe coding to agentic engineering.
\newblock CoRR, abs/2602.15763, 2026.
\newblock URL: \url{https://arxiv.org/abs/2602.15763}. GLM-5.3-Flash model
  card: \url{https://huggingface.co/zai-org/GLM-5.3-Flash}.

\bibitem[GPT-6 Astra System Card()]{openai2026astra}
GPT-6 Astra System Card.
\newblock {OpenAI. 2026}.
\newblock URL: \url{https://deploymentsafety.openai.com/gpt-6-astra}.

\bibitem[GPT-6 Luna, GPT-6 Astra System Card Appendix()]{openai2026luna}
GPT-6 Luna, GPT-6 Astra System Card Appendix.
\newblock {OpenAI. 2026}.
\newblock URL:
  \url{https://deploymentsafety.openai.com/gpt-6-astra/sec:appendix-sol-luna}.

\bibitem[Grauman et~al.(2022)Grauman, Westbury, Byrne, Chavis, Furnari,
  Girdhar, Hamburger, Jiang, Liu, Liu, et~al.]{grauman2022ego4d}
Kristen Grauman, Andrew Westbury, Eugene Byrne, Zachary Chavis, Antonino
  Furnari, Rohit Girdhar, Jackson Hamburger, Hao Jiang, Miao Liu, Xingyu Liu,
  et~al.
\newblock {Ego4D}: Around the world in 3,000 hours of egocentric video.
\newblock In \emph{CVPR}, 2022.

\bibitem[Grauman et~al.(2024)Grauman, Westbury, Torresani, Kitani, Malik,
  Afouras, Ashutosh, Baiyya, Bansal, Boote, et~al.]{grauman2024egoexo4d}
Kristen Grauman, Andrew Westbury, Lorenzo Torresani, Kris Kitani, Jitendra
  Malik, Triantafyllos Afouras, Kumar Ashutosh, Vijay Baiyya, Siddhant Bansal,
  Bikram Boote, et~al.
\newblock {Ego-Exo4D}: Understanding skilled human activity from first- and
  third-person perspectives.
\newblock In \emph{CVPR}, 2024.

\bibitem[Hossain et~al.(2025)Hossain, Haque, Rahman, Mousum, Razzaque, Robin,
  Rahman, and Noor]{hossain2025chemeq25}
Md~Sakhawat Hossain, Md~Sadman Haque, Md~Mostafizur Rahman,
  Md~Mosaddik~Mashrafi Mousum, Zobaer~Ibn Razzaque, Robiul~Awoul Robin, Raiyan
  Rahman, and Jannatun Noor.
\newblock Real-world chemistry lab image dataset for equipment recognition
  across 25 apparatus categories.
\newblock \emph{Scientific Data}, 12\penalty0 (1):\penalty0 1747, 2025.

\bibitem[Huang et~al.(2024)Huang, Chen, Xu, Zhang, Yang, Pei, Zhang, Dong,
  Wang, Wang, et~al.]{huang2024egoexolearn}
Yifei Huang, Guo Chen, Jilan Xu, Mingfang Zhang, Lijin Yang, Baoqi Pei, Hongjie
  Zhang, Lu Dong, Yali Wang, Limin Wang, et~al.
\newblock {EgoExoLearn}: A dataset for bridging asynchronous ego- and
  exo-centric view of procedural activities in real world.
\newblock In \emph{CVPR}, 2024.

\bibitem[{IBM Research -- Zurich}(2024)]{ibm2024labclips}
{IBM Research -- Zurich}.
\newblock Egocentric video clips of laboratory actions.
\newblock Zenodo, version 1.0.0, 2024.

\bibitem[Kareer et~al.(2025)Kareer, Patel, Punamiya, Mathur, Cheng, Wang,
  Hoffman, and Xu]{kareer2025egomimic}
Simar Kareer, Dhruv Patel, Ryan Punamiya, Pranay Mathur, Shuo Cheng, Chen Wang,
  Judy Hoffman, and Danfei Xu.
\newblock {EgoMimic}: Scaling imitation learning via egocentric video.
\newblock In \emph{ICRA}, 2025.

\bibitem[{LabOS Team}(2025)]{labos2025lsv}
{LabOS Team}.
\newblock {LabSuperVision} dataset, {XMglass} release.
\newblock Hugging Face, 2025.

\bibitem[Lai et~al.(2026)Lai, Xu, Yang, Chen, Xu, Zeng, Li, Sun, Zhu, Zhang,
  et~al.]{minimax2026m3}
Xunhao Lai, Weiqi Xu, Yufeng Yang, Qiaorui Chen, Yang Xu, Lunbin Zeng, Xiaolong
  Li, Haohai Sun, Haichao Zhu, Vito Zhang, et~al.
\newblock {MiniMax} sparse attention.
\newblock CoRR, abs/2606.13392, 2026.
\newblock URL: \url{https://arxiv.org/abs/2606.13392}.

\bibitem[Li et~al.(2026{\natexlab{a}})Li, Li, Yang, Zou, Chau, and
  Wang]{li2026egoprocevqa}
Junlong Li, Junxi Li, Yuxiang Yang, Wenbin Zou, Lap-Pui Chau, and Yi Wang.
\newblock {EgoProceVQA}: A novel egocentric procedural understanding task with
  self-skill-exploration agent.
\newblock arXiv preprint 2607.13792, 2026{\natexlab{a}}.

\bibitem[Li et~al.(2026{\natexlab{b}})Li, Liu, Dai, Yuan, Ran, Niu, Zhu, Zhao,
  Li, Lu, et~al.]{li2026labopbench}
Jingyuan Li, Yujie Liu, Yijie Dai, Xiaoyu Yuan, Nian Ran, Huajie Niu, Ming Zhu,
  Shuwen Zhao, Chenxi Li, Fenghao Lu, et~al.
\newblock {LabOPBench}: A multimodal benchmark for evidence-grounded laboratory
  decision making.
\newblock arXiv preprint 2610.19780, 2026{\natexlab{b}}.

\bibitem[Li et~al.(2026{\natexlab{c}})Li, Zhou, Pan, Liu, Gao, Jiang, Gu, Liu,
  Li, Zhang, et~al.]{li2026labcompiler}
Jingyuan Li, Dongzhan Zhou, Minting Pan, Yujie Liu, Yuan Gao, Yankai Jiang,
  Xinyu Gu, Zhe Liu, Yang Li, Bo Zhang, et~al.
\newblock {LabCompiler}: A framework for verifiable human-machine laboratory
  execution from imperfect protocols.
\newblock arXiv preprint 2610.19550, 2026{\natexlab{c}}.

\bibitem[Liao et~al.(2026)Liao, Kokowski, Sun, Xian, S{\'a}nchez, Su, Tombari,
  Yeung-Levy, and Tresp]{liao2026proactegomem}
Ruotong Liao, Meikel Kokowski, Xiaoxiao Sun, Yongqin Xian, Laura~Bravo
  S{\'a}nchez, Shiye Su, Federico Tombari, Serena Yeung-Levy, and Volker Tresp.
\newblock {ProactEgoMem}: Benchmarking proactive memory in streaming egocentric
  video.
\newblock arXiv preprint 2610.30089, 2026.

\bibitem[Lin et~al.(2026)Lin, Zhang, Gong, Yu, Zhang, Zhou, Yang, Dai, Li,
  Jiang, et~al.]{lin2026beaker}
Fei Lin, Tengchao Zhang, Ziyang Gong, Xiaotong Yu, Bohan Zhang, Yifan Zhou,
  Qihao Yang, Ji Dai, Dong Li, Yining Jiang, et~al.
\newblock {BEAKER}: An expert-curated benchmark for embodied brains in
  self-driving chemical laboratories.
\newblock In \emph{NeurIPS}, 2026.

\bibitem[Liu et~al.(2024)Liu, Ma, Qi, Wu, Shan, and Chen]{liu2024etbench}
Ye Liu, Zongyang Ma, Zhongang Qi, Yang Wu, Ying Shan, and Chang~Wen Chen.
\newblock {E.T. Bench}: Towards open-ended event-level video-language
  understanding.
\newblock In \emph{Advances in Neural Information Processing Systems}, pages
  32076--32110, 2024.

\bibitem[Liu et~al.(2026)Liu, Yang, Xie, Ni, Gao, Li, Tang, Ouyang, Cambria,
  and Zhou]{liu2026researchbench}
Yujie Liu, Zonglin Yang, Tong Xie, Jinjie Ni, Ben Gao, Yuqiang Li, Shixiang
  Tang, Wanli Ouyang, Erik Cambria, and Dongzhan Zhou.
\newblock {ResearchBench}: Benchmarking {LLMs} in scientific discovery via
  inspiration-based task decomposition.
\newblock In \emph{Findings of {ACL}}, 2026.

\bibitem[Nishimoto et~al.(2025)Nishimoto, Nishimura, Yamamoto, Shirai, Kameko,
  Haneji, Yoshida, Kajimura, Cui, Nishiwaki, et~al.]{nishimoto2025biovlqr}
Tomohiro Nishimoto, Taichi Nishimura, Koki Yamamoto, Keisuke Shirai, Hirotaka
  Kameko, Yuto Haneji, Tomoya Yoshida, Keiya Kajimura, Taiyu Cui, Chihiro
  Nishiwaki, et~al.
\newblock {BioVL-QR}: Egocentric biochemical vision-and-language dataset using
  micro {QR} codes.
\newblock In \emph{ICIP}, 2025.

\bibitem[Nishimura et~al.(2022)Nishimura, Sakoda, Ushiku, Hashimoto, Okuda,
  Ono, Kameko, and Mori]{nishimura2022biovl2}
Taichi Nishimura, Kojiro Sakoda, Atsushi Ushiku, Atsushi Hashimoto, Natsuko
  Okuda, Fumihito Ono, Hirotaka Kameko, and Shinsuke Mori.
\newblock {BioVL2}: An egocentric biochemical video-and-language dataset.
\newblock \emph{Journal of Natural Language Processing}, 29\penalty0
  (4):\penalty0 1106--1137, 2022.

\bibitem[Pi()]{pi2026harness}
Pi.
\newblock {Pi Contributors. 2026}.
\newblock URL: \url{https://github.com/earendil-works/pi}.

\bibitem[Qwen3.5-4B and Qwen3.5-9B()]{qwen2026qwen35small}
Qwen3.5-4B and Qwen3.5-9B.
\newblock {Qwen Team. 2026}.
\newblock URL: \url{https://huggingface.co/Qwen/Qwen3.5-4B},
  \url{https://huggingface.co/Qwen/Qwen3.5-9B}.

\bibitem[{RapidAI Team}(2021)]{rapidocr}
{RapidAI Team}.
\newblock {Rapid OCR}: {OCR} toolbox.
\newblock \url{https://github.com/RapidAI/RapidOCR}, 2021.

\bibitem[Shen et~al.(2026)Shen, Song, Li, Yang, and
  Liu]{shen2026egoactionbench}
Yujiao Shen, Jiahe Song, Haitian Li, Jingkang Yang, and Ziwei Liu.
\newblock {EgoActionBench}: Benchmarking dense action captioning for egocentric
  human videos.
\newblock arXiv preprint 2611.03646, 2026.

\bibitem[Skowronek et~al.(2026)Skowronek, Nawalgaria, and
  Mann]{skowronek2026proteomics}
Patricia Skowronek, Anant Nawalgaria, and Matthias Mann.
\newblock Multimodal {AI} agents for capturing and sharing proteomics
  laboratory practice.
\newblock \emph{Molecular Systems Biology}, 22:\penalty0 333--336, 2026.

\bibitem[Wang et~al.(2025)Wang, Liu, Chen, Lin, Han, and Ding]{yoloe}
Ao Wang, Lihao Liu, Hui Chen, Zijia Lin, Jungong Han, and Guiguang Ding.
\newblock {YOLOE}: Real-time seeing anything.
\newblock In \emph{Proceedings of the IEEE/CVF International Conference on
  Computer Vision}, pages 24591--24602, 2025.

\bibitem[Xu et~al.(2026)Xu, Wu, Yu, Yan, Jiang, He, Zhao, Chen, Qiao, Wang,
  et~al.]{xu2026expvid}
Yicheng Xu, Yue Wu, Jiashuo Yu, Ziang Yan, Tianxiang Jiang, Yinan He, Qingsong
  Zhao, Kai Chen, Yu Qiao, Limin Wang, et~al.
\newblock {ExpVid}: A benchmark for experiment video understanding \&
  reasoning.
\newblock In \emph{ICLR}, 2026.

\bibitem[Yagi et~al.(2025)Yagi, Ohashi, Huang, Furuta, Adachi, Mitsuyama, and
  Sato]{yagi2025finebio}
Takuma Yagi, Misaki Ohashi, Yifei Huang, Ryosuke Furuta, Shungo Adachi, Toutai
  Mitsuyama, and Yoichi Sato.
\newblock {FineBio}: A fine-grained video dataset of biological experiments
  with hierarchical annotation.
\newblock \emph{IJCV}, 133:\penalty0 7352--7367, 2025.

\bibitem[Yang et~al.(2025)Yang, Liu, Gao, Liu, Li, Xie, Bing, Ouyang, Cambria,
  and Zhou]{yang2025moosechem2}
Zonglin Yang, Wanhao Liu, Ben Gao, Yujie Liu, Wei Li, Tong Xie, Lidong Bing,
  Wanli Ouyang, Erik Cambria, and Dongzhan Zhou.
\newblock {MOOSE-Chem2}: Exploring {LLM} limits in fine-grained scientific
  hypothesis discovery via hierarchical search.
\newblock In \emph{NeurIPS}, 2025.

\bibitem[Yu et~al.(2025)Yu, Liu, Gu, Torr, and Zhou]{yu2025graphflow}
Junchi Yu, Yujie Liu, Jindong Gu, Philip H.~S. Torr, and Dongzhan Zhou.
\newblock Can knowledge-graph-based retrieval augmented generation really
  retrieve what you need?
\newblock In \emph{NeurIPS}, 2025.

\bibitem[Zhai et~al.(2023)Zhai, Mustafa, Kolesnikov, and Beyer]{siglip}
Xiaohua Zhai, Basil Mustafa, Alexander Kolesnikov, and Lucas Beyer.
\newblock Sigmoid loss for language image pre-training.
\newblock In \emph{Proceedings of the IEEE/CVF International Conference on
  Computer Vision (ICCV)}, pages 11975--11986, 2023.

\end{thebibliography}
}

% Start the supplement on a new, single-column page.
\onecolumn
\raggedbottom
\setcounter{page}{1}
\renewcommand{\thepage}{S\arabic{page}}

% The CVPR supplementary title activates two columns, so set the title here.
\begingroup
    \ifdefined\nolinenumbers\nolinenumbers\fi
    \centering
    \Large
    \textbf{\thetitle}\par
    \vspace{0.5em}
    Supplementary Material\par
\endgroup
\vspace{1.0em}

\appendix
\crefalias{section}{appendix}

% Read and write an appendix-only table of contents.
\begingroup
\makeatletter
\begingroup
    \ifdefined\nolinenumbers\nolinenumbers\fi
    \c@tocdepth=2\relax
    \hypersetup{linktoc=all}
    \setlength{\parskip}{0pt}
    \renewcommand*{\@dotsep}{3.2}
    \renewcommand*{\@pnumwidth}{2.4em}
    \renewcommand*{\@tocrmarg}{3.2em}

    % CVPR adds a negative skip and a period to headings in the .sitoc file.
    % Keep that punctuation in the body and use aligned number columns here.
    \let\egochemSIContentsLine\contentsline
    \renewcommand*{\contentsline}[4]{%
        \def\egochemSIEntryTitle{#2}%
        \patchcmd{\egochemSIEntryTitle}{\hskip -1em.~}{}{}{}%
        \egochemSIContentsLine{#1}{\egochemSIEntryTitle}{#3}{#4}%
    }

    \renewcommand*{\l@section}[2]{%
        \addpenalty{\@secpenalty}%
        \addvspace{0.45\baselineskip}%
        \@dottedtocline{1}{0em}{2.0em}{\bfseries #1}{#2}%
    }
    \renewcommand*{\l@subsection}[2]{%
        \addvspace{0.08\baselineskip}%
        \@dottedtocline{2}{1.2em}{2.8em}{#1}{#2}%
    }

    \section*{Appendix Contents}
    \@starttoc{sitoc}
\endgroup
\clearpage

% Mirror section entries to the SI contents file.
\let\egochemSIAddContentsLine\addcontentsline
\renewcommand{\addcontentsline}[3]{%
    \egochemSIAddContentsLine{#1}{#2}{#3}%
    \ifstrequal{#1}{toc}{\egochemSIAddContentsLine{sitoc}{#2}{#3}}{}%
}
\makeatother

\section{Dataset Collection, Composition, and Release}
\label{app:dataset_collection}

We involved 12 participants with backgrounds in chemical laboratory work in the first-person video collection. The cohort comprised seven university PhD students and five professional experimenters from industry. The university participants had 3--6 years of laboratory experience, while the industry participants had 7--10 years. The mean experience was 4.9 years for university participants and 8.2 years for industry participants, with an overall mean of 6.3 years across all participants.

The individual years of laboratory experience for all participants are reported in \cref{tab:participant_experience}.

\begin{table}[H]
    \centering
    \caption{Laboratory experience of the participants involved in EgoChem data collection.}
    \label{tab:participant_experience}
    \small
    \begin{tabular}{@{}lccc@{}}
        \toprule
        Participant Group & Number & Experience (years) & Mean (years) \\
        \midrule
        University PhD students & 7 & 3, 4, 4, 5, 6, 6, 6 & 4.9 \\
        Industry experimenters & 5 & 7, 7, 8, 9, 10 & 8.2 \\
        \midrule
        Total & 12 & 3--10 & 6.3 \\
        \bottomrule
    \end{tabular}
\end{table}

The following tables report the distribution of the 1,080 videos by laboratory and operator.

\paragraph{Chemical scope and laboratory distribution.}
All 17 participating laboratories are active synthetic organic chemistry facilities equipped for end-to-end wet-lab workflows.
Together, the recorded procedures span approximately 95\% of routine reaction classes encountered in organic synthesis, including transition-metal-catalyzed cross-coupling reactions (e.g., Suzuki, Heck, Sonogashira, and Buchwald--Hartwig couplings), oxidation--reduction reactions, nucleophilic and electrophilic substitutions, radical reactions, and photochemical reactions.
In addition, every laboratory is equipped for downstream compound isolation, purification, and analytical characterization, covering liquid--liquid extraction, filtration, rotary evaporation, column chromatography, and recrystallization, as well as standard spectroscopic and chromatographic techniques including LC-MS, NMR, and FTIR.
The number of videos per laboratory ranged from 22 to 105, with a mean of 63.5 (\cref{tab:si_lab_dist}).

\begin{table}[!htbp]
    \centering
    \captionsetup{width=0.62\linewidth,justification=centering,skip=6pt}
    \caption{\textbf{Distribution of videos across the 17 laboratories.}}
    \label{tab:si_lab_dist}
    \small
    \setlength{\tabcolsep}{8pt}
    \begin{tabular}{@{}lr@{}}
        \toprule
        Laboratory & Videos \\
        \midrule
        Lab 01 & 53  \\
        Lab 02 & 64  \\
        Lab 03 & 85  \\
        Lab 04 & 32  \\
        Lab 05 & 43  \\
        Lab 06 & 96  \\
        Lab 07 & 91  \\
        Lab 08 & 79  \\
        Lab 09 & 31  \\
        Lab 10 & 56  \\
        Lab 11 & 93  \\
        Lab 12 & 105 \\
        Lab 13 & 61  \\
        Lab 14 & 38  \\
        Lab 15 & 49  \\
        Lab 16 & 22  \\
        Lab 17 & 82  \\
        \midrule
        \textbf{Total} & \textbf{1,080} \\
        \bottomrule
    \end{tabular}
\end{table}

\paragraph{Operator distribution.}
The 12 trained chemistry practitioners contributed between 36 and 144 videos each, with a mean of 90.0 videos per operator (\cref{tab:si_operator_dist}).
Collectively, their recordings cover the eight experimental phases defined in \cref{tab:phase_definitions}.

\begin{table}[!htbp]
    \centering
    \captionsetup{width=0.62\linewidth,justification=centering,skip=6pt}
    \caption{\textbf{Distribution of videos across the 12 operators.}}
    \label{tab:si_operator_dist}
    \small
    \setlength{\tabcolsep}{8pt}
    \begin{tabular}{@{}lr@{}}
        \toprule
        Operator & Videos \\
        \midrule
        Operator 01 & 59  \\
        Operator 02 & 108 \\
        Operator 03 & 116 \\
        Operator 04 & 75  \\
        Operator 05 & 136 \\
        Operator 06 & 63  \\
        Operator 07 & 36  \\
        Operator 08 & 144 \\
        Operator 09 & 114 \\
        Operator 10 & 87  \\
        Operator 11 & 100 \\
        Operator 12 & 42  \\
        \midrule
        \textbf{Total} & \textbf{1,080} \\
        \bottomrule
    \end{tabular}
\end{table}

\paragraph{Release scope, access, and licensing.}
Upon acceptance, we will publicly release the complete EgoChem resource suite in an open-access repository, including: (i) all 1,080 de-identified egocentric videos, (ii) the four types of instance-level visual annotations and four-level procedural annotations, (iii) the full EgoChemBench evaluation suite (2,017 questions with ground-truth answers, evidence links, and grading scripts), and (iv) the EgoChemAgent codebase and portable chemistry skills.
For each question ID, the EgoChemBench release will provide the exact question text, all input images or video frames in presentation order, and any accompanying timestamps or time windows.
For the evaluation reported in \Cref{tab:benchmark_results}, all 11 models received the same visual inputs in the same order and with the same timing information for each question.
As detailed in Sec.~3.1, all released videos passed both institutional screening and our frame-by-frame de-identification review, with sensitive text masked and audio tracks removed.
The video corpus, annotations, and benchmark will be distributed under the \textbf{CC BY-NC 4.0} license, and the accompanying codebase and agent skills will be released under the \textbf{Apache-2.0} license.

\section{Models and Checkpoints for Evaluation and Annotation}
\label{sec:model_ckpt}

\subsection{Benchmark models and judges}
\Cref{tab:benchmark_model_inventory} lists the 11 MLLMs evaluated on EgoChemBench, four additional baselines for held-out and transfer evaluation, and two models used for scoring and verification. GPT-6.1 Sol also serves as the shared backbone for EgoChemAgent and the annotation baselines. The judges' identifiers are public API IDs.

\begin{table}[H]
    \centering
    \captionsetup{width=0.96\linewidth,skip=6pt}
    \caption{\textbf{Models used in benchmark evaluation.}}
    \label{tab:benchmark_model_inventory}
    \footnotesize
    \setlength{\tabcolsep}{4pt}
    \renewcommand{\arraystretch}{1.16}
    \begin{tabularx}{0.96\linewidth}{@{}llll>{\raggedright\arraybackslash}X@{}}
        \toprule
        Organization & Model & Public release & Version / checkpoint & Role in EgoChem \\
        \midrule
        OpenAI & GPT-6 Astra & 2026-09 & \nolinkurl{gpt-6-astra} & EgoChemBench \\
        OpenAI & GPT-6.1 Sol & 2026-09 & \nolinkurl{gpt-6.1-sol} & EgoChemBench, baseline \\
        OpenAI & GPT-6.1 Terra & 2026-10 & \nolinkurl{gpt-6.1-terra} & EgoChemBench \\
        OpenAI & GPT-6 Luna & 2026-09 & \nolinkurl{gpt-6-luna} & EgoChemBench \\
        Anthropic & Claude Opus 5.5 & 2026-09 & \nolinkurl{claude-opus-5-5} & EgoChemBench \\
        Anthropic & Claude Sonnet 5.5 & 2026-09 & \nolinkurl{claude-sonnet-5-5} & EgoChemBench \\
        Anthropic & Claude Haiku 5.5 & 2026-10 & \nolinkurl{claude-haiku-5-5} & EgoChemBench \\
        Google DeepMind & Gemini 3.8 Flash & 2026-09 & \nolinkurl{gemini-3.8-flash} & EgoChemBench \\
        MiniMax & MiniMax-M3 & 2026-06 & \nolinkurl{MiniMax-M3} & EgoChemBench \\
        Z.ai & GLM-5.3-Flash & 2026-08 & \nolinkurl{glm-5.3-flash} & EgoChemBench \\
        DeepSeek & DeepSeek-V4.1-Flash & 2026-10 & \nolinkurl{deepseek-v4.1-flash-1017} & EgoChemBench, baseline \\
        Alibaba Qwen Team & Qwen3.5-4B & 2026-03 & \nolinkurl{Qwen/Qwen3.5-4B} & baseline, base model for EgoChem-VL-4B \\
        Alibaba Qwen Team & Qwen3.5-9B & 2026-03 & \nolinkurl{Qwen/Qwen3.5-9B} & baseline, base model for EgoChem-VL-9B \\
        Embodied-R1.5 team & Embodied-R1.5-8B-SFT & 2026-06 & \nolinkurl{IffYuan/Embodied-R1.5-8B-SFT} & baseline \\
        Xiaomi Robotics & MiMo-Embodied-7B & 2025-11 & \nolinkurl{XiaomiMiMo/MiMo-Embodied-7B} & baseline \\
        Alibaba Qwen Team & Qwen3.8-Max & 2026-08 & \nolinkurl{qwen3.8-max} & judge model \\
        Google DeepMind & Gemini 3.1 Pro & 2026-02 & \nolinkurl{gemini-3.1-pro-preview} & judge model \\
        \bottomrule
    \end{tabularx}
\end{table}

\subsection{Visual models in the annotation pipeline}
The visual evidence bank combines object detections, instance masks, OCR text, hand--object--container relations, and frame embeddings. \Cref{tab:visual_model_inventory} identifies the components that produce these signals.
\begin{table}[H]
    \centering
    \captionsetup{width=0.90\linewidth,skip=6pt}
    \caption{\textbf{Visual models used for annotation and preprocessing.}}
    \label{tab:visual_model_inventory}
    \footnotesize
    \setlength{\tabcolsep}{4pt}
    \renewcommand{\arraystretch}{1.15}
    \begin{tabularx}{0.90\linewidth}{@{}l l c l >{\raggedright\arraybackslash}X@{}}
        \toprule
        Model & Organization & Year & Variant & Role in EgoChem \\
        \midrule
        YOLOE    & Tsinghua Univ.  & 2025 & 11-L-seg, prompt-free & Object detection \\
        SAM~3      & Meta AI         & 2025 & facebook/sam3               & Instance segmentation \\
        RapidOCR & RapidAI       & 2021 & PP-OCRv4 (ONNX)       & Text on reagent labels, vessel scales, and displays \\
        Hands23 & Univ.\ of Michigan & 2023 & model\_hands23            & Hand--object--container relations \\
        SigLIP   & Google          & 2023 & ViT-B/16, 224\,px     & Frame embeddings for the visual evidence bank \\
        \bottomrule
    \end{tabularx}
\end{table}
 \section{Phase and Action Taxonomy}
\label{sec:phase_action_list}

Large language models often lack the procedural chemistry knowledge needed to interpret laboratory operations in their experimental context.
To supply this knowledge, we engaged a chemistry PhD to construct a two-level taxonomy of experimental phases and atomic actions for unscripted organic synthesis.
The expert first identified the \textbf{eight experimental phases} most commonly encountered in the laboratory: \emph{Weighing}, \emph{Reaction Setup and Initiation}, \emph{Filtration and Vacuum Filtration}, \emph{Extraction}, \emph{Thin-Layer Chromatography Analysis}, \emph{Rotary Evaporation}, \emph{Analytical Sample Preparation}, and \emph{Column Chromatography Preparation}.
Together, these phases cover the vast majority of routine organic synthesis workflows.
\Cref{tab:phase_definitions} defines the scope of each phase.
The expert then specified the common atomic actions within each phase, along with their operational definitions and typical apparatus.
This process yielded \textbf{56 phase-specific atomic actions}, listed in \Crefrange{tab:si_taxonomy_weighing}{tab:si_taxonomy_column_chromatography}.
During annotation, annotators label operations outside the active phase's vocabulary as \emph{Other} and describe them in free text.

To ensure the accuracy and consistency of the taxonomy, a second chemistry PhD independently reviewed the phase definitions, action definitions, and apparatus lists.
A senior chemistry professor resolved any disagreements between the two experts.

\Cref{tab:phase_definitions} defines the scope of the eight experimental phases.

\begin{table}[H]
    \centering
    \captionsetup{width=0.89\linewidth}
    \caption{\textbf{Definitions of the eight experimental phases.}}
    \label{tab:phase_definitions}
    \small
    \begin{tabularx}{0.89\linewidth}{@{}>{\raggedright\arraybackslash}p{0.25\linewidth}
                                    >{\raggedright\arraybackslash}X@{}}
        \toprule
        Experimental phase & Definition \\
        \midrule
        Weighing &
        Weighing solids or samples using a balance, weighing paper or boats, and a spatula. \\
        \addlinespace[2pt]
        Reaction Setup and Initiation &
        Setting up the reaction system by positioning the reaction vessel, adding materials and a stir bar, setting stirring, heating, or cooling conditions, and adding reagents dropwise. \\
        \addlinespace[2pt]
        Filtration and Vacuum Filtration &
        Filtering mixtures, washing collected solids, and drawing residual liquid through the filter using equipment such as filter paper, funnels, B\"uchner funnels, and vacuum flasks. \\
        \addlinespace[2pt]
        Extraction &
        Transferring mixtures to a separatory funnel, adding extraction or wash solvents, shaking and venting, allowing the layers to separate, and draining or collecting the liquid phases. \\
        \addlinespace[2pt]
        Thin-Layer Chromatography Analysis &
        Spotting, developing, and visualizing TLC plates using capillaries, a developing chamber, and UV illumination as applicable. \\
        \addlinespace[2pt]
        Rotary Evaporation &
        Removing solvent or concentrating samples using a rotary evaporator. Operations include mounting the evaporation flask, setting rotation speed, temperature, and vacuum, evaporating solvent, releasing the vacuum, and removing the flask. \\
        \addlinespace[2pt]
        Analytical Sample Preparation &
        Preparing samples for NMR, LC, or MS by diluting, dissolving, filtering, or transferring samples and by capping and labeling containers. \\
        \addlinespace[2pt]
        Column Chromatography Preparation &
        Preparing a chromatography column by installing, conditioning, and equilibrating it, loading the sample, adding a sand layer as needed, and starting mobile-phase flow. \\
        \bottomrule
    \end{tabularx}
\end{table}

\begingroup
\captionsetup{width=0.90\linewidth}
\setlength{\tabcolsep}{4pt}
\renewcommand{\arraystretch}{1.02}
\setlength{\aboverulesep}{2pt}
\setlength{\belowrulesep}{2pt}

\begin{table}[H]
\centering
\caption{\textbf{Weighing.} Phase 1 with 4 atomic actions.}
\label{tab:si_taxonomy_weighing}
\footnotesize
\begin{tabularx}{0.90\linewidth}{@{}>{\raggedright\arraybackslash}p{0.21\linewidth}>{\raggedright\arraybackslash}X>{\raggedright\arraybackslash}p{0.24\linewidth}@{}}
\toprule
\textbf{Action Name} & \textbf{Operational Definition} & \textbf{Typical Apparatus / Instruments} \\
\midrule
prepare balance for weighing & Place weighing paper, a weighing boat, or a vessel onto the pan and tare/zero the balance. & Analytical/microbalance, weighing paper, weighing boat, vial, centrifuge tube \\[1pt]
weigh solid sample & Add, adjust, or remove solid in the weighing vessel until the target mass range is reached. & Spatula, scoopula, weighing paper, weighing boat, vial, balance \\[1pt]
transfer solid & Transfer weighed solid from the weighing vessel into a sample tube, reaction flask, or target container. & Weighing paper, weighing boat, spatula, vial, sample tube, reaction vessel \\[1pt]
mark weighed sample & Label or mark the container holding the weighed sample for identification. & Marker, vial, centrifuge tube, label tape, sample rack \\
\bottomrule
\end{tabularx}
\end{table}

\begin{table}[H]
\centering
\caption{\textbf{Reaction Setup and Initiation.} Phase 2 with 10 atomic actions.}
\label{tab:si_taxonomy_reaction_setup}
\footnotesize
\begin{tabularx}{0.90\linewidth}{@{}>{\raggedright\arraybackslash}p{0.21\linewidth}>{\raggedright\arraybackslash}X>{\raggedright\arraybackslash}p{0.24\linewidth}@{}}
\toprule
\textbf{Action Name} & \textbf{Operational Definition} & \textbf{Typical Apparatus / Instruments} \\
\midrule
prepare reaction vessel & Position the reaction vessel, add a stir bar as needed, clamp it, or place it at the stirring/heating station. & Reaction vessel, round-bottom flask, centrifuge tube, stir bar, rack, ring stand, stirrer \\[1pt]
transfer and add small-volume liquid & Aspirate a small liquid volume with a micropipette or dropper and dispense it into the reaction system. & Micropipette, Pasteur dropper, reagent bottle, reaction vessel \\[1pt]
measure liquid for addition & Measure and adjust a target liquid volume using a graduated cylinder or syringe until ready for addition. & Graduated cylinder, syringe, reagent bottle \\[1pt]
add liquid to reaction & Add pre-measured or bulk liquid to the reaction (pouring, injecting, or running down the wall; excludes micropipettes/droppers). Changing reagent, mode, or condition ends the segment. & Reagent bottle, graduated cylinder, syringe, reaction vessel \\[1pt]
add solid to reaction & Charge solid reagent, powder, or a pre-weighed sample into the reaction vessel. & Spatula, weighing paper, weighing boat, vial, reaction vessel \\[1pt]
swirl or mix container & Mix vessel contents by shaking, swirling, or gentle tapping. & Reaction vessel, centrifuge tube, sample vial, NMR tube, EP tube \\[1pt]
reaction condition setup & Start or adjust reaction parameters such as stirring speed and heating temperature. & Magnetic stirrer, stirring hotplate, temperature controller, reaction vessel \\[1pt]
control temperature with bath & Place the reaction vessel into or remove it from an ice-water, water, or oil bath. & Ice-water bath, water bath, oil bath, beaker, reaction vessel, clamp \\[1pt]
dropwise add under reaction & Add liquid portionwise or dropwise under active cooling, heating, or other controlled conditions. & Dropper, micropipette, syringe, pressure-equalizing addition funnel, reaction vessel, ice-water bath \\[1pt]
seal and start reaction & Cap, stopper, or seal the reaction vessel and initiate reaction under stirring, heating, or ambient standing. & Cap, stopper, rubber septum, reaction vessel, centrifuge tube, magnetic stirrer \\
\bottomrule
\end{tabularx}
\end{table}

\begin{table}[H]
\centering
\caption{\textbf{Filtration and Vacuum Filtration.} Phase 3 with 6 atomic actions.}
\label{tab:si_taxonomy_filtration}
\footnotesize
\begin{tabularx}{0.90\linewidth}{@{}>{\raggedright\arraybackslash}p{0.21\linewidth}>{\raggedright\arraybackslash}X>{\raggedright\arraybackslash}p{0.24\linewidth}@{}}
\toprule
\textbf{Action Name} & \textbf{Operational Definition} & \textbf{Typical Apparatus / Instruments} \\
\midrule
prepare filter apparatus & Assemble the gravity or vacuum filtration setup, seat and pre-wet filter paper, and ready the unit. & B\"uchner funnel, glass funnel, filter flask, filter paper, vacuum tubing, ring stand, clamp \\[1pt]
pour mixture to filter & Pour the solid--liquid mixture or suspension into the glass or B\"uchner funnel. & Reaction vessel, beaker, B\"uchner funnel, glass funnel, filter flask \\[1pt]
rinse container & Add a small portion of solvent to rinse residue from the source vessel and transfer into the filter. & Wash bottle, reagent bottle, reaction vessel, beaker, funnel \\[1pt]
wash filter cake & Apply wash liquid onto the filter cake/solid, optionally spreading, stirring, or repeating washes. & B\"uchner funnel, filter cake, wash bottle, reagent bottle, spatula, scoopula \\[1pt]
vacuum dry filter cake & Connect, regulate, or disconnect vacuum to draw surface liquid from the filter cake until damp-dry. & B\"uchner funnel, filter cake, filter flask, vacuum pump, tubing, vacuum adapter \\[1pt]
collect solid or filtrate & Recover the retained filter cake/solid or collect the filtrate from the filtration assembly. & Filter paper, B\"uchner funnel, filter flask, beaker, sample vial \\
\bottomrule
\end{tabularx}
\end{table}

\begin{table}[H]
\centering
\caption{\textbf{Extraction.} Phase 4 with 7 atomic actions.}
\label{tab:si_taxonomy_extraction}
\footnotesize
\begin{tabularx}{0.90\linewidth}{@{}>{\raggedright\arraybackslash}p{0.21\linewidth}>{\raggedright\arraybackslash}X>{\raggedright\arraybackslash}p{0.24\linewidth}@{}}
\toprule
\textbf{Action Name} & \textbf{Operational Definition} & \textbf{Typical Apparatus / Instruments} \\
\midrule
transfer liquid to separatory funnel & Transfer the reaction mixture into a separatory funnel. & Separatory funnel, reaction vessel, beaker, funnel, glass rod \\[1pt]
rinse container & Rinse residual liquid from the source vessel with solvent and transfer into the separatory funnel. & Separatory funnel, reaction vessel, wash bottle, reagent bottle, funnel \\[1pt]
add extraction or wash solvent & Add organic extraction solvent or aqueous wash liquid into the separatory funnel or vessel. & Separatory funnel, reagent bottle, graduated cylinder, beaker \\[1pt]
mix and vent separatory funnel & Stopper, invert, and shake the separatory funnel to mix phases while periodically venting pressure. & Separatory funnel, stopper, stopcock, iron ring \\[1pt]
allow phase separation & Rest the separatory funnel upright until a sharp liquid--liquid phase boundary forms. & Separatory funnel, iron ring, ring stand, beaker \\[1pt]
drain lower phase & Open the stopcock to drain the lower liquid layer into a receiving vessel. & Separatory funnel, stopcock, Erlenmeyer flask, beaker, receiving flask \\[1pt]
collect upper phase & Collect or decant the upper liquid phase from the separatory funnel into a target vessel. & Separatory funnel, Erlenmeyer flask, beaker, sample vial \\
\bottomrule
\end{tabularx}
\end{table}

\begin{table}[H]
\centering
\caption{\textbf{Thin-Layer Chromatography Analysis.} Phase 5 with 7 atomic actions.}
\label{tab:si_taxonomy_tlc}
\footnotesize
\begin{tabularx}{0.90\linewidth}{@{}>{\raggedright\arraybackslash}p{0.22\linewidth}>{\raggedright\arraybackslash}X>{\raggedright\arraybackslash}p{0.24\linewidth}@{}}
\toprule
\textbf{Action Name} & \textbf{Operational Definition} & \textbf{Typical Apparatus / Instruments} \\
\midrule
prepare TLC plate & Take a TLC plate and mark the baseline, spotting origins, or sample identifiers in pencil. & TLC plate, pencil, ruler \\[1.2pt]
spot TLC plate & Dip a capillary spotter into the sample and apply spots at marked positions on the TLC plate. & TLC plate, capillary spotter, sample vial \\[1.2pt]
dry TLC plate & Air-, blow-, or heat-dry the TLC plate (post-spotting to remove sample solvent, or post-development to evaporate eluent prior to visualization/staining). & TLC plate, tweezers, heat gun / hair dryer, fume hood \\[1.2pt]
prepare TLC developing solvent & Measure and mix organic solvents in specified ratios to prepare the TLC mobile phase (eluent). & Reagent bottles, micropipette, graduated cylinder, beaker, developing chamber, eluent \\[1.2pt]
place TLC plate in developing solvent & Place the spotted TLC plate into the developing chamber/eluent to develop the chromatogram. & TLC plate, developing chamber, beaker, tweezers, eluent, watch glass \\[1.2pt]
mark TLC solvent front & Upon removing the developed plate, immediately mark the solvent front in pencil for $R_f$ evaluation. & TLC plate, pencil, tweezers, ruler \\[1.2pt]
observe TLC under UV & Inspect the TLC plate under UV light to visualize fluorescent or UV-quenching dark spots. & TLC plate, UV lamp \\
\bottomrule
\end{tabularx}
\end{table}

\begin{table}[H]
\centering
\caption{\textbf{Rotary Evaporation.} Phase 6 with 10 atomic actions.}
\label{tab:si_taxonomy_rotary_evaporation}
\footnotesize
\begin{tabularx}{0.90\linewidth}{@{}>{\raggedright\arraybackslash}p{0.22\linewidth}>{\raggedright\arraybackslash}X>{\raggedright\arraybackslash}p{0.24\linewidth}@{}}
\toprule
\textbf{Action Name} & \textbf{Operational Definition} & \textbf{Typical Apparatus / Instruments} \\
\midrule
collect solution for rotary evaporation & Pool target column fractions, reaction mixtures, or other solutions prior to concentration. & Fraction/test tubes, sample vials, Erlenmeyer or round-bottom flask, beaker, funnel, dropper \\[1.2pt]
rinse and transfer solution to evaporation flask & Transfer solution into the evaporation flask, rinsing source vessels with small solvent portions as needed to minimize residual loss. & Reaction vessel, sample vials, evaporation flask, funnel, wash/reagent bottle, pipette, dropper \\[1.2pt]
prepare rotary evaporator & Configure the condenser, receiving flask, vacuum, chiller, and water bath (setting bath temperature, rotation, or vacuum parameters as needed). & Rotary evaporator, condenser, receiving flask, vacuum pump/tubing, chiller, water bath, control panel, clips \\[1.2pt]
attach evaporation flask to rotary evaporator & Mount and secure the loaded evaporation flask and bump trap onto the rotary evaporator drive. & Rotary evaporator, evaporation flask, bump trap, ground-glass adapter, Keck clip \\[1.2pt]
lower evaporation flask into water bath & Lower the mounted evaporation flask via the lift so the bulb contacts or enters the water bath. & Rotary evaporator, lift mechanism, water bath, evaporation flask \\[1.2pt]
preset rotary evaporation parameters & Start rotation and progressively apply vacuum to initiate reduced-pressure solvent evaporation. & Rotary evaporator, evaporation flask, vacuum pump, vacuum controller, water bath \\[1.2pt]
adjust rotary evaporation process & Regulate vacuum, rotation speed, bath height/immersion depth, or flask angle to control evaporation rate and suppress bumping. & Rotary evaporator, lift mechanism, vacuum controller, control panel, water bath, evaporation flask \\[1.2pt]
stop rotary evaporation & Halt rotation/heating upon completion or interruption and raise the flask clear of the water bath. & Rotary evaporator, lift mechanism, water bath, control panel, evaporation flask \\[1.2pt]
vent rotary evaporator & Open the vent valve or release vacuum via the controller to restore atmospheric pressure safely. & Rotary evaporator, vent valve, vacuum controller \\[1.2pt]
remove evaporation flask from rotary evaporator & Detach the evaporation flask and bump trap at atmospheric pressure and transfer to the workspace. & Evaporation flask, bump trap, rotary evaporator \\
\bottomrule
\end{tabularx}
\end{table}

\begin{table}[H]
\centering
\caption{\textbf{Analytical Sample Preparation.} Phase 7 with 7 atomic actions.}
\label{tab:si_taxonomy_sample_preparation}
\footnotesize
\begin{tabularx}{0.90\linewidth}{@{}>{\raggedright\arraybackslash}p{0.22\linewidth}>{\raggedright\arraybackslash}X>{\raggedright\arraybackslash}p{0.24\linewidth}@{}}
\toprule
\textbf{Action Name} & \textbf{Operational Definition} & \textbf{Typical Apparatus / Instruments} \\
\midrule
add solvent to sample container & Dispense solvent into a sample vial, microcentrifuge (EP) tube, centrifuge tube, or NMR container. & Micropipette, pipette tip, dropper, sample vial, EP tube, centrifuge tube, NMR tube \\[1.2pt]
pipette sample solution & Aspirate and transfer sample solution using a micropipette, dropper, or pipette. & Micropipette, pipette tip, dropper, sample vial, reaction vessel, EP tube \\[1.2pt]
dissolve sample by shaking & Shake, vortex, or mix the container to dissolve or disperse the sample. & Sample vial, EP tube, centrifuge tube, NMR tube, vortex mixer \\[1.2pt]
filter sample solution & Pass sample solution through a syringe filter, membrane, or micro-filter to remove particulates. & Syringe, syringe filter, membrane filter, LC sample vial \\[1.2pt]
transfer to sample vial & Transfer liquid sample into an LC autosampler vial or analytical sample vial. & LC sample vial, autosampler vial, micropipette, syringe, syringe filter \\[1.2pt]
transfer to NMR tube & Transfer prepared sample solution into an NMR tube. & NMR tube, capillary/Pasteur pipette, micropipette, sample vial \\[1.2pt]
finish sample container & Cap or seal the sample container and write an identifying label or code as needed. & Cap, sample/LC vial, EP tube, centrifuge tube, NMR tube, marker, label tape \\
\bottomrule
\end{tabularx}
\end{table}

\begin{table}[H]
\centering
\caption{\textbf{Column Chromatography Preparation.} Phase 8 with 5 atomic actions.}
\label{tab:si_taxonomy_column_chromatography}
\footnotesize
\begin{tabularx}{0.90\linewidth}{@{}>{\raggedright\arraybackslash}p{0.22\linewidth}>{\raggedright\arraybackslash}X>{\raggedright\arraybackslash}p{0.24\linewidth}@{}}
\toprule
\textbf{Action Name} & \textbf{Operational Definition} & \textbf{Typical Apparatus / Instruments} \\
\midrule
load dry-loaded sample into sample cartridge & Pack dry-loaded sample silica into a sample cartridge, optionally adding quartz sand to level and secure the bed. & Silica gel, sample/dry-load cartridge, funnel, spatula, quartz sand \\[1.2pt]
set automated column chromatography parameters & Set column size, eluent composition/gradient, flow rate, UV wavelength, and fraction collection rules on the automated flash system. & Automated flash chromatography system, control panel/screen, UV detector \\[1.2pt]
wet and equilibrate column & Wet and equilibrate the separation column with initial mobile phase prior to sample loading and elution. & Automated flash system, separation column, eluent bottles, pump, tubing \\[1.2pt]
install sample cartridge on chromatography system & Install the packed dry-load cartridge onto the flash system to establish the sample flow path into the column. & Automated flash system, sample cartridge, separation column, column connectors \\[1.2pt]
arrange collection tubes & Place collection tubes sequentially into racks and load the racks onto the chromatography fraction collector. & Test/collection tubes, tube racks, automated flash chromatography system \\
\bottomrule
\end{tabularx}
\end{table}

\endgroup

\subsection{Visual Examples of Atomic Actions}
\label{sec:si_action_examples}

\Crefrange{fig:si_action_weighing}{fig:si_action_column_chromatography} illustrate all 56 phase-specific atomic actions across the eight experimental phases. Each panel shows 15 frames in five rows of three, ordered chronologically from left to right and top to bottom.

\medskip
\begingroup
\ifdefined\nolinenumbers\nolinenumbers\fi
\graphicspath{{figures/action_figures/}{action_figures/}}
\captionsetup{skip=5pt}
\newcommand{\siActionExample}[5][]{%
    \par\noindent
    \begin{minipage}{\linewidth}
        \captionsetup{type=figure}
        \centering
        \includegraphics[width=\linewidth,height=\dimexpr\textheight-43pt\relax,
            keepaspectratio,#1]{#2.pdf}\par
        \caption{\textbf{#4.} #5}
        \label{fig:si_action_#3}
    \end{minipage}\par
}

\siActionExample[height=0.55\textheight]{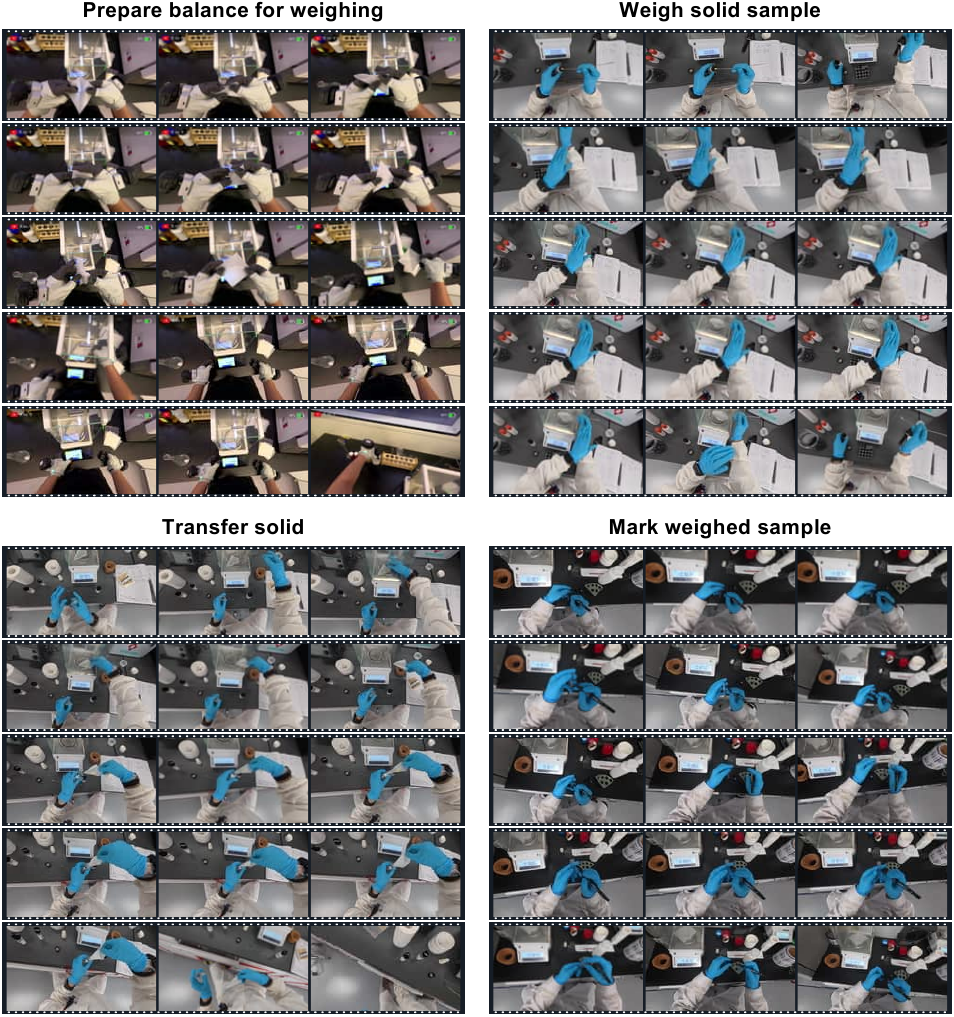}{weighing}{Weighing}
    {Preparing the balance, weighing and transferring a solid sample, and marking the sample container.}
\newpage
\siActionExample{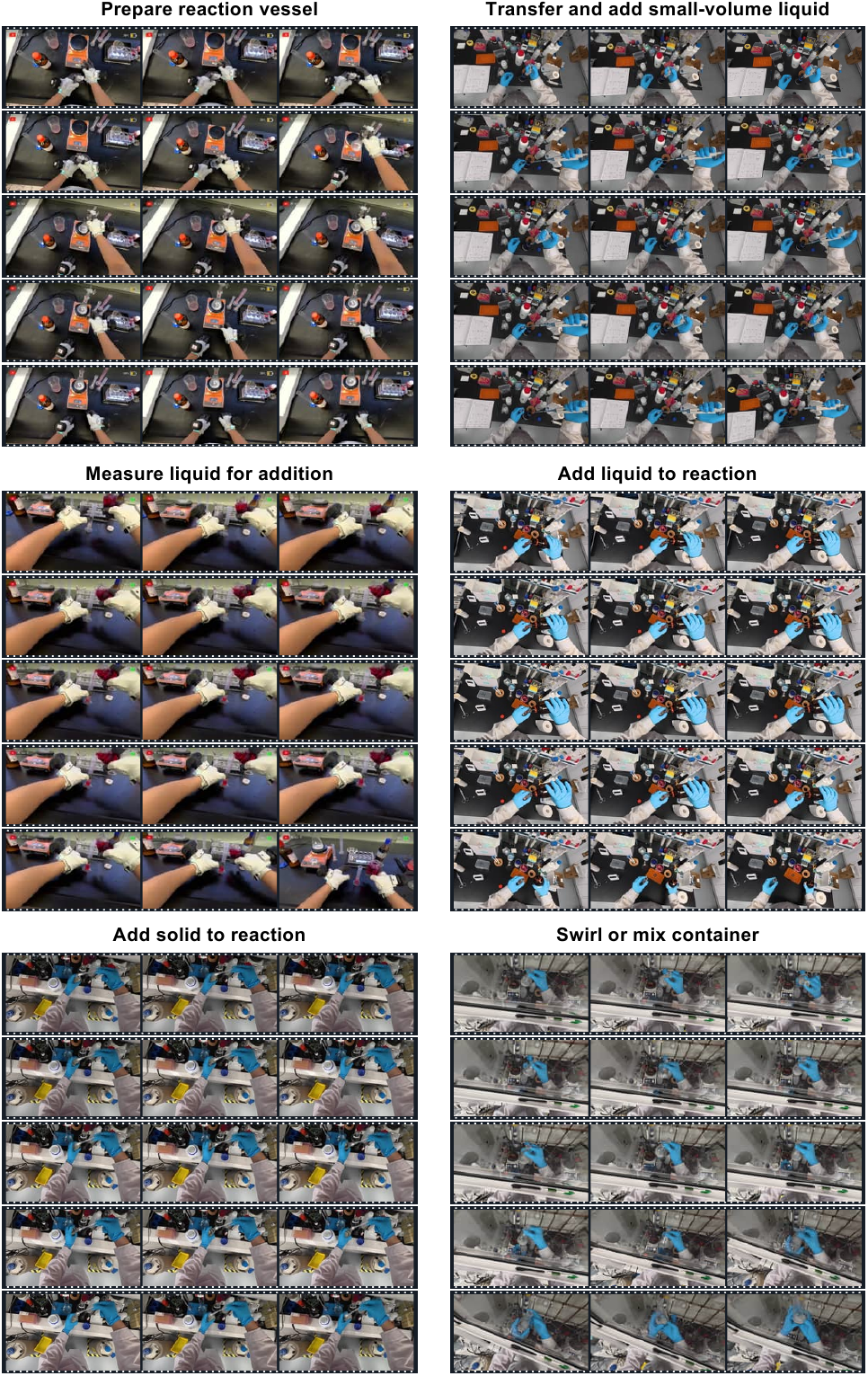}{reaction_setup}{Reaction Setup and Initiation}
    {Preparing a reaction vessel, dispensing a small liquid volume, measuring liquid for addition, adding liquid and solid reagents, and swirling the vessel to mix its contents.}
\newpage
\siActionExample{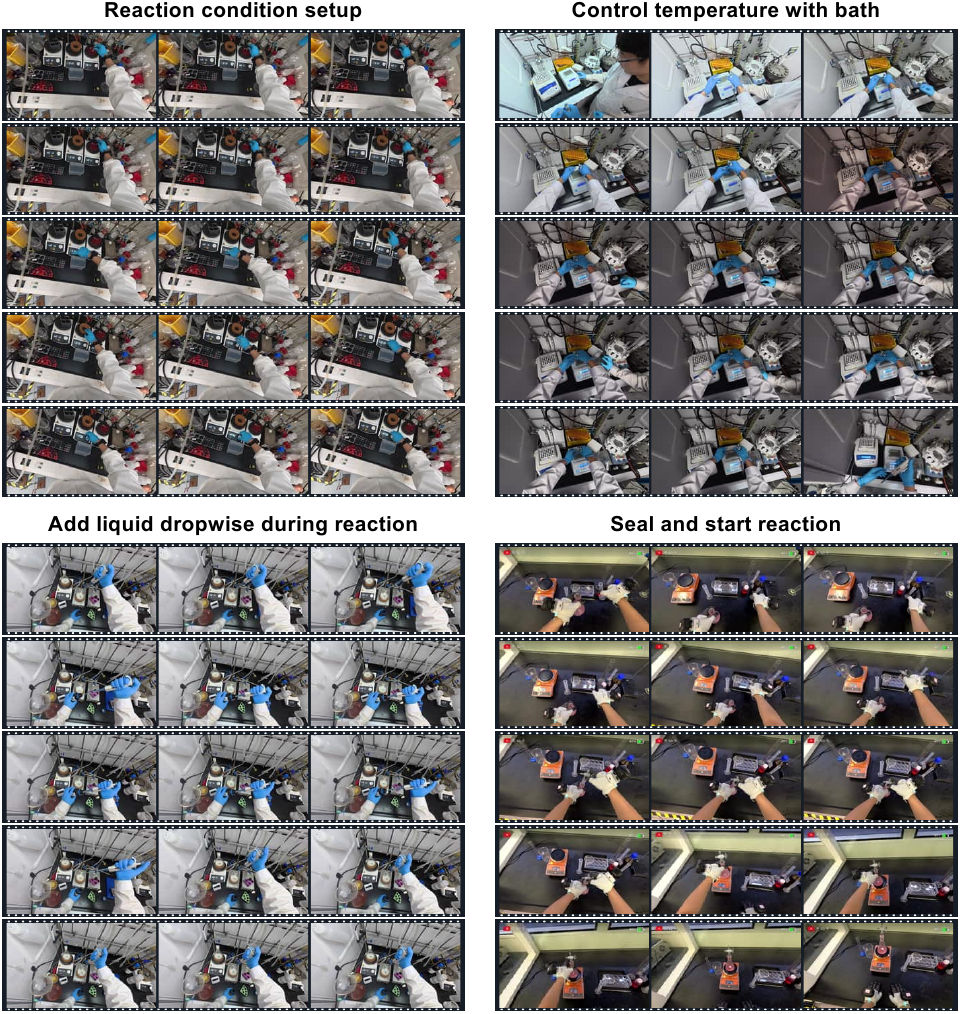}{reaction_setup_07}{Reaction Setup and Initiation}
    {Setting reaction conditions, controlling temperature with a bath, adding liquid dropwise, and sealing the vessel to start the reaction.}
\newpage
\siActionExample{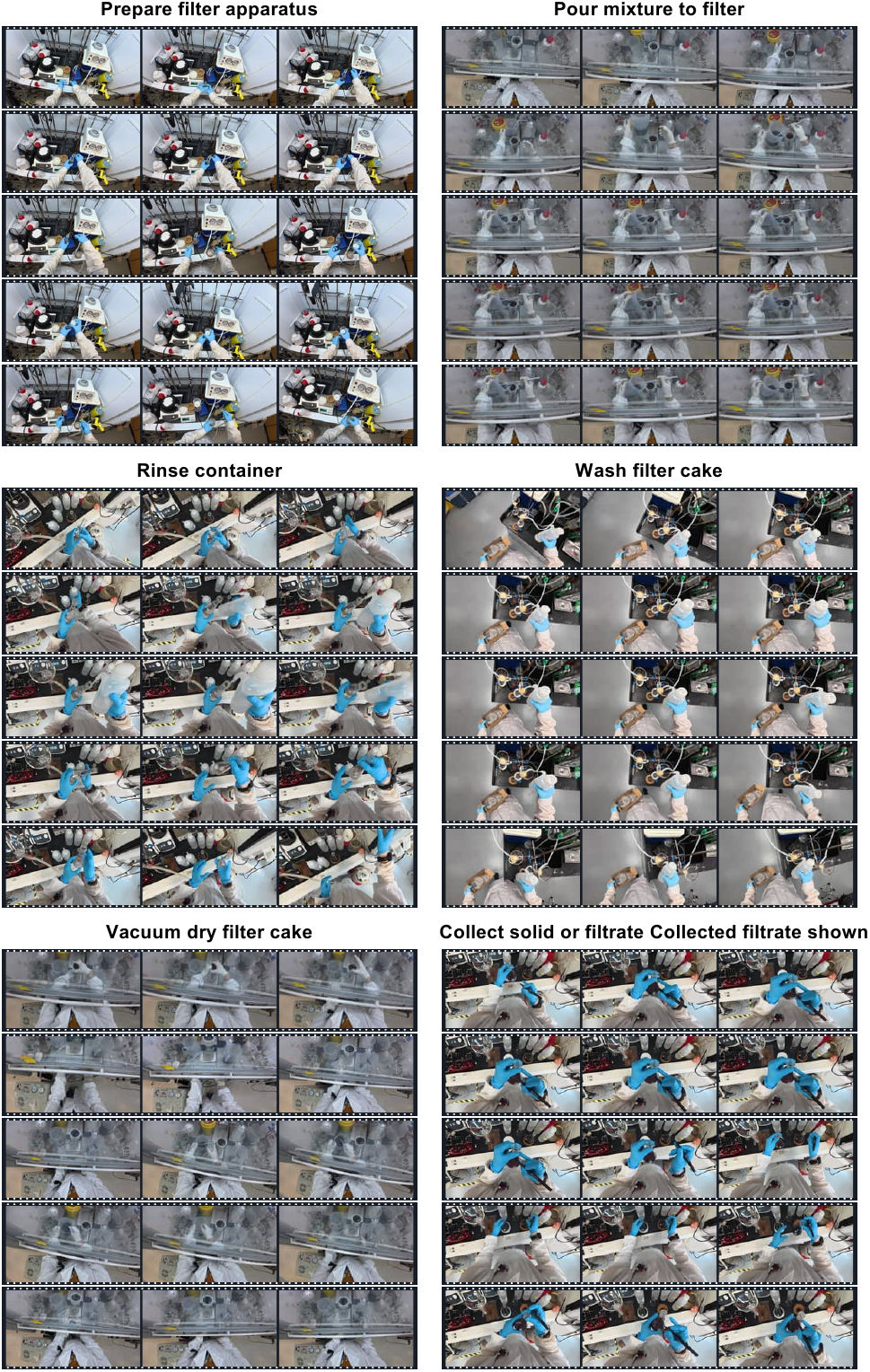}{filtration}{Filtration and Vacuum Filtration}
    {Setting up the filter, pouring the mixture, rinsing the source vessel, washing and vacuum-drying the filter cake, and collecting the filtrate.}
\newpage
\siActionExample{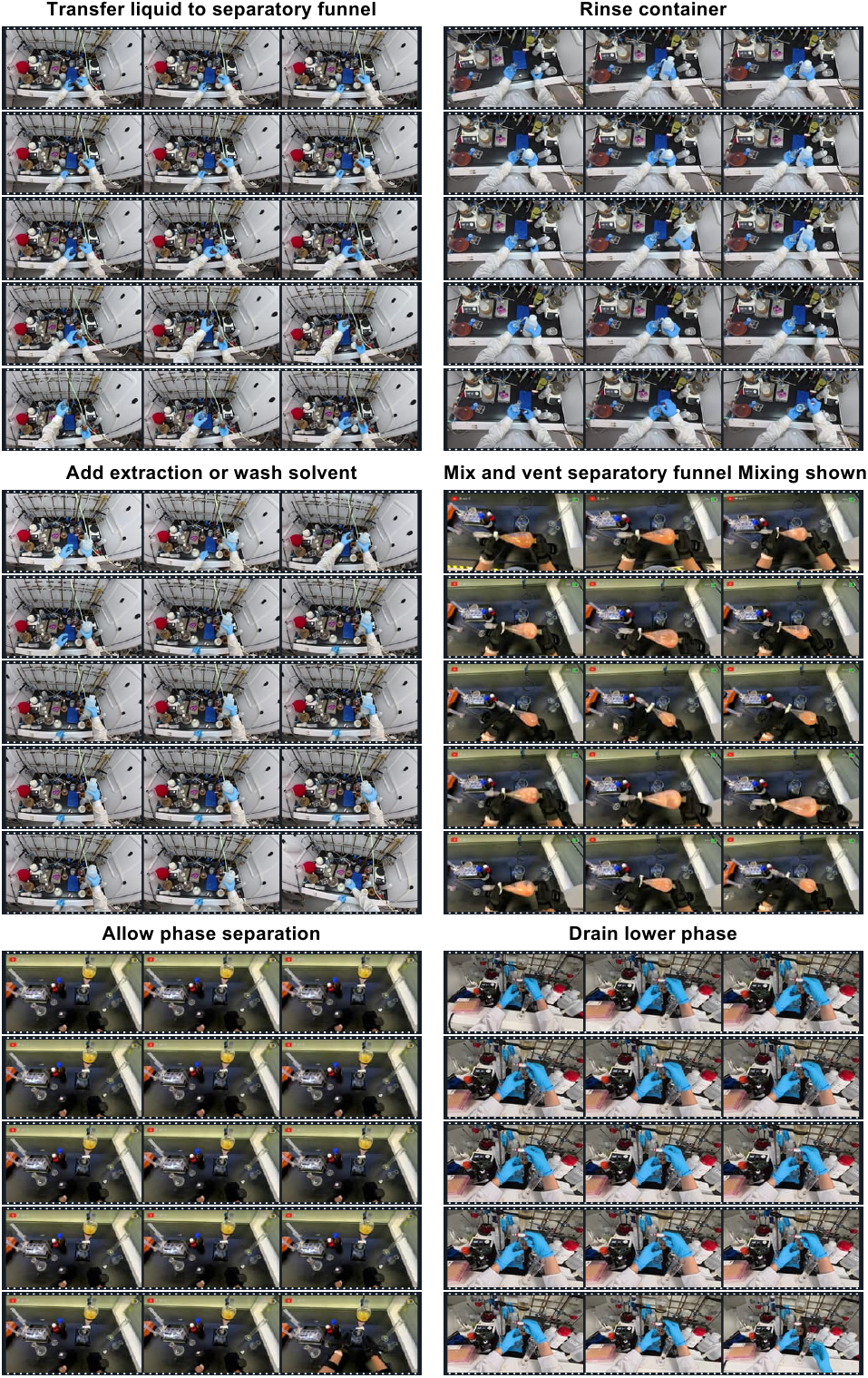}{extraction}{Extraction}
    {Transferring liquid, rinsing the source vessel, adding solvent, mixing in the separatory funnel, allowing the layers to separate, and draining the lower phase.}
\newpage
\siActionExample[width=0.355\linewidth]{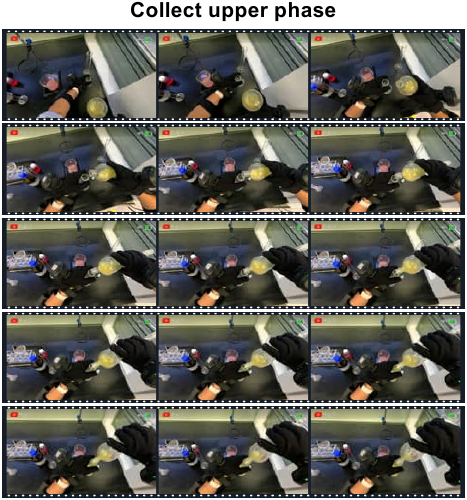}{extraction_07}{Extraction}
    {Collecting the upper phase.}
\vspace{8pt}
% Split the TLC plate in the white space between its second and third rows.
\siActionExample[width=0.73\linewidth,trim=0 244bp 0 0,clip]{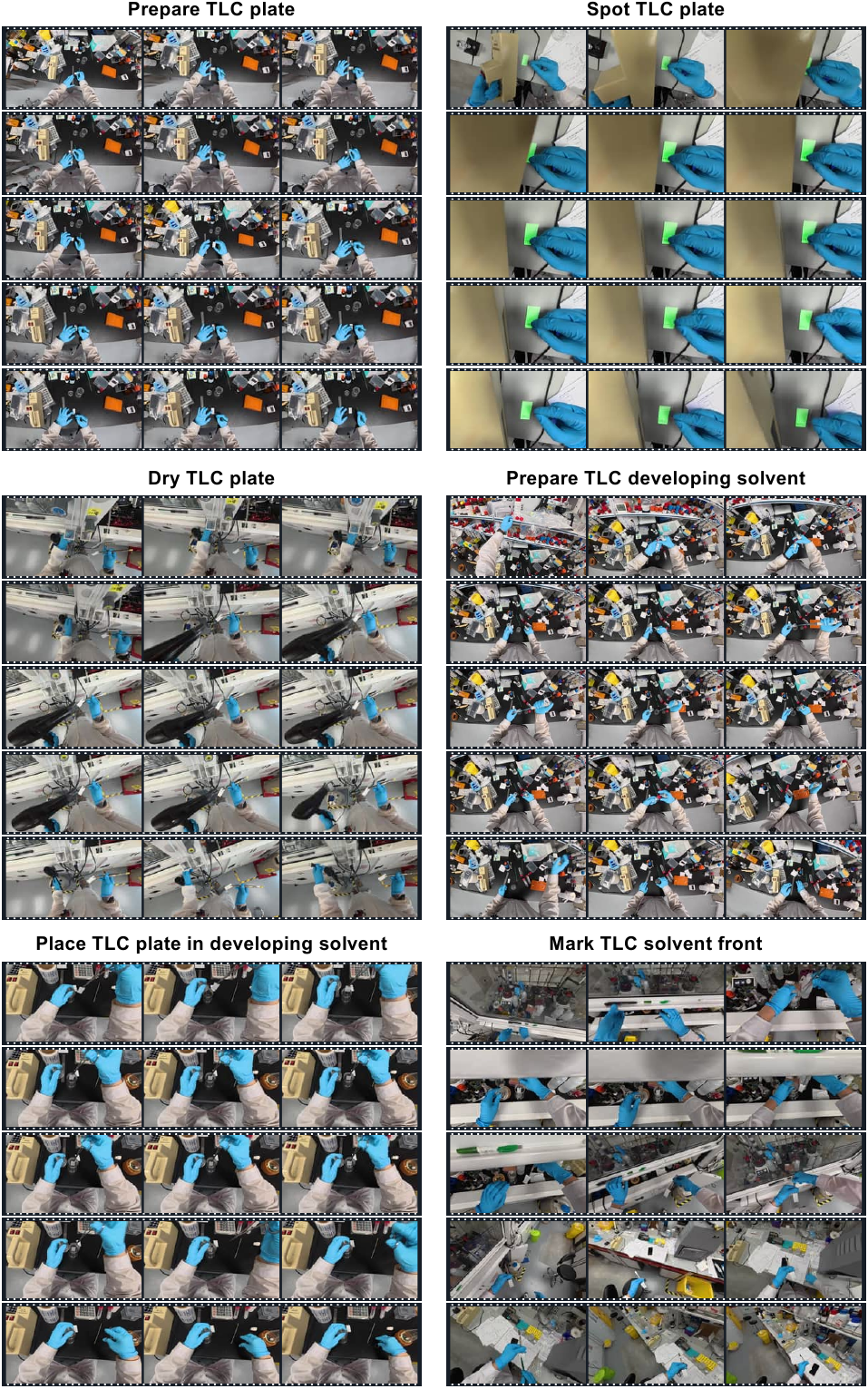}{tlc}{Thin-Layer Chromatography Analysis}
    {Preparing, spotting, and drying the TLC plate, and preparing the developing solvent.}
\newpage
\siActionExample[width=0.86\linewidth,trim=0 0 0 490.47bp,clip]{05a_tlc_analysis}{tlc_05}{Thin-Layer Chromatography Analysis}
    {Developing the TLC plate and marking the solvent front.}
\vspace{8pt}
\siActionExample[width=0.42\linewidth]{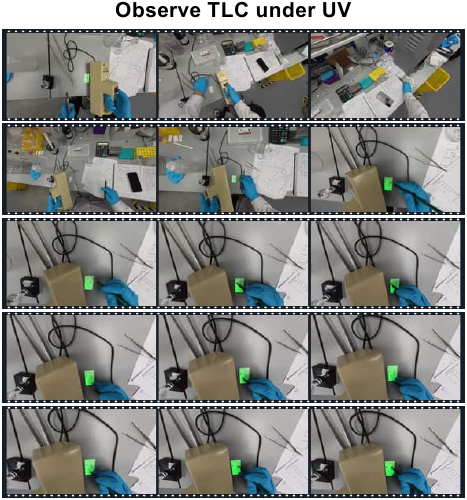}{tlc_07}{Thin-Layer Chromatography Analysis}
    {Observing the developed plate under UV light.}
\newpage
\siActionExample{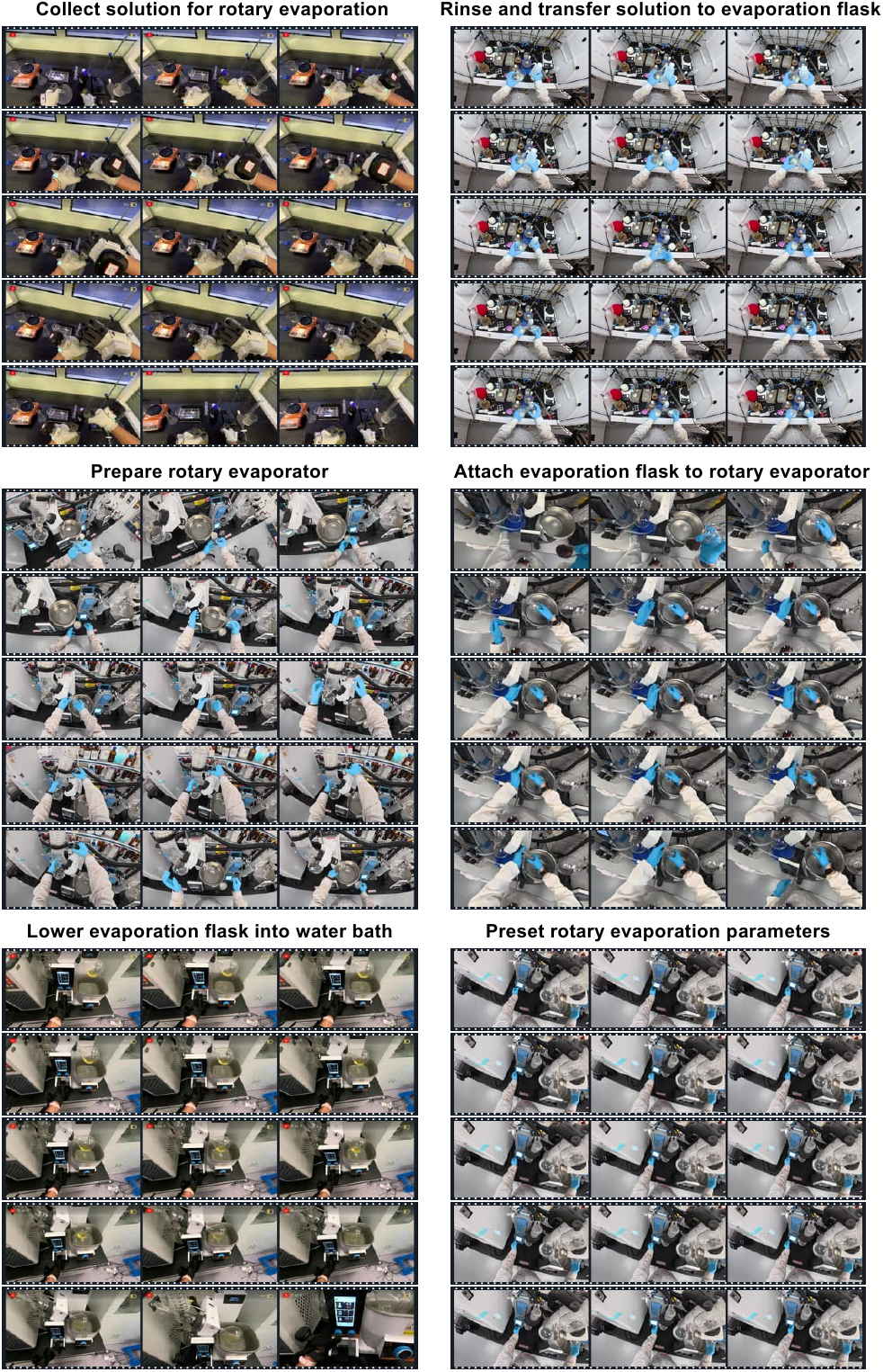}{rotary_evaporation}{Rotary Evaporation}
    {Collecting and transferring the solution, preparing the evaporator, mounting and lowering the flask, and setting evaporation parameters.}
\newpage
\siActionExample[width=0.73\linewidth]{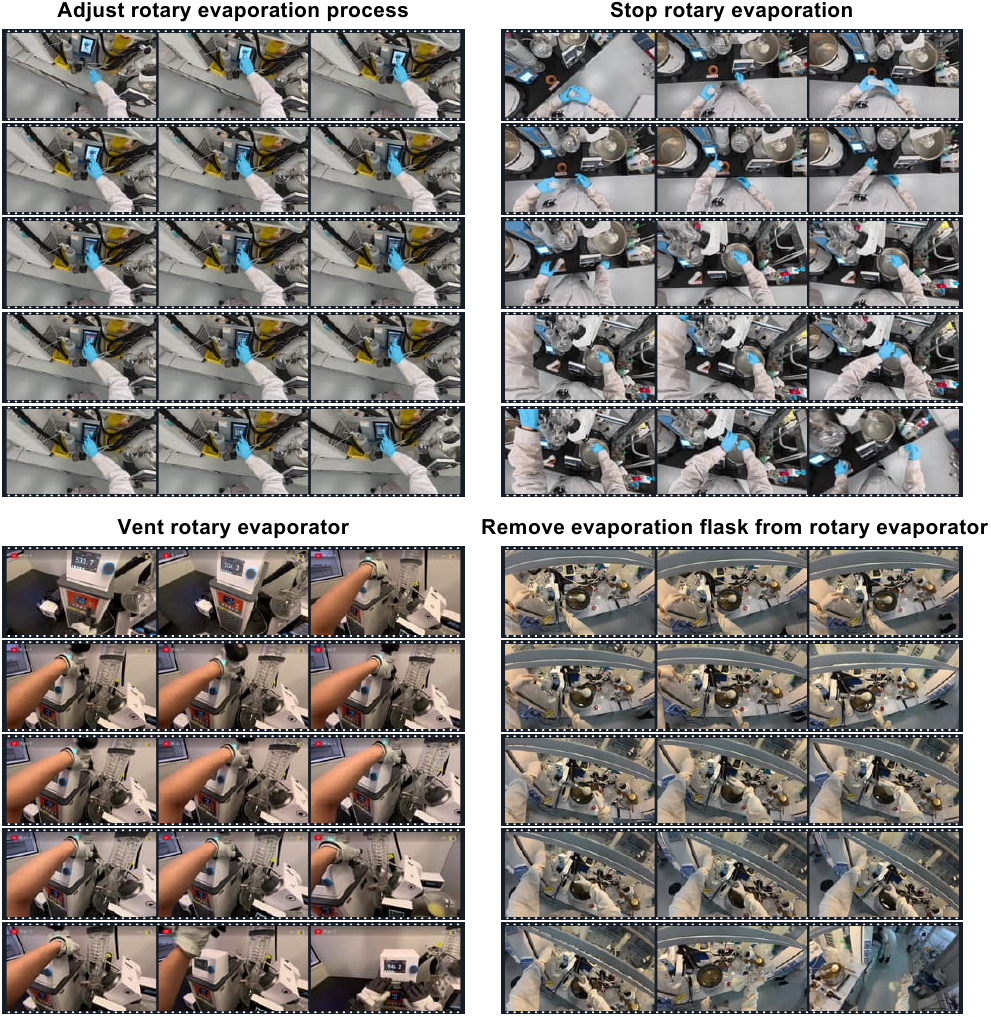}{rotary_evaporation_07}{Rotary Evaporation}
    {Adjusting and stopping evaporation, venting the system, and removing the flask.}
\vspace{8pt}
% Split the sample-preparation plate above its second row.
\siActionExample[width=0.73\linewidth,trim=0 489bp 0 0,clip]{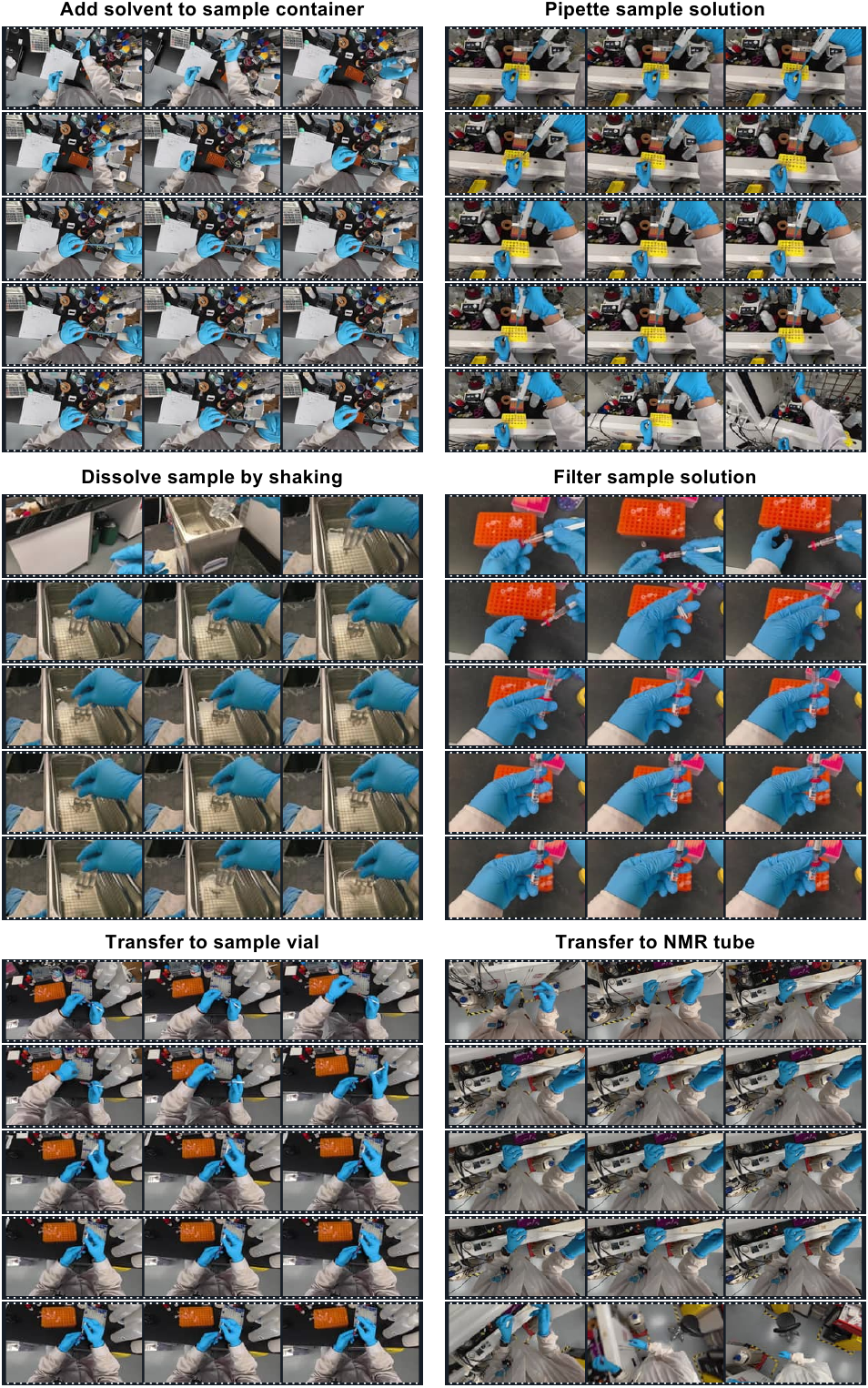}{sample_preparation}{Analytical Sample Preparation}
    {Adding solvent to the sample container and pipetting the sample solution.}
\newpage
\siActionExample[width=0.73\linewidth,trim=0 0 0 242.52bp,clip]{07a_analytical_sample_preparation}{sample_preparation_03}{Analytical Sample Preparation}
    {Dissolving and filtering the sample, and transferring it to a vial or an NMR tube.}
\vspace{8pt}
\siActionExample[width=0.355\linewidth]{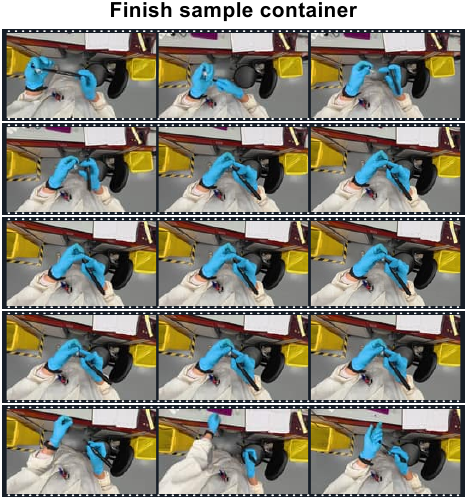}{sample_preparation_07}{Analytical Sample Preparation}
    {Finishing the sample container.}
\newpage
\siActionExample{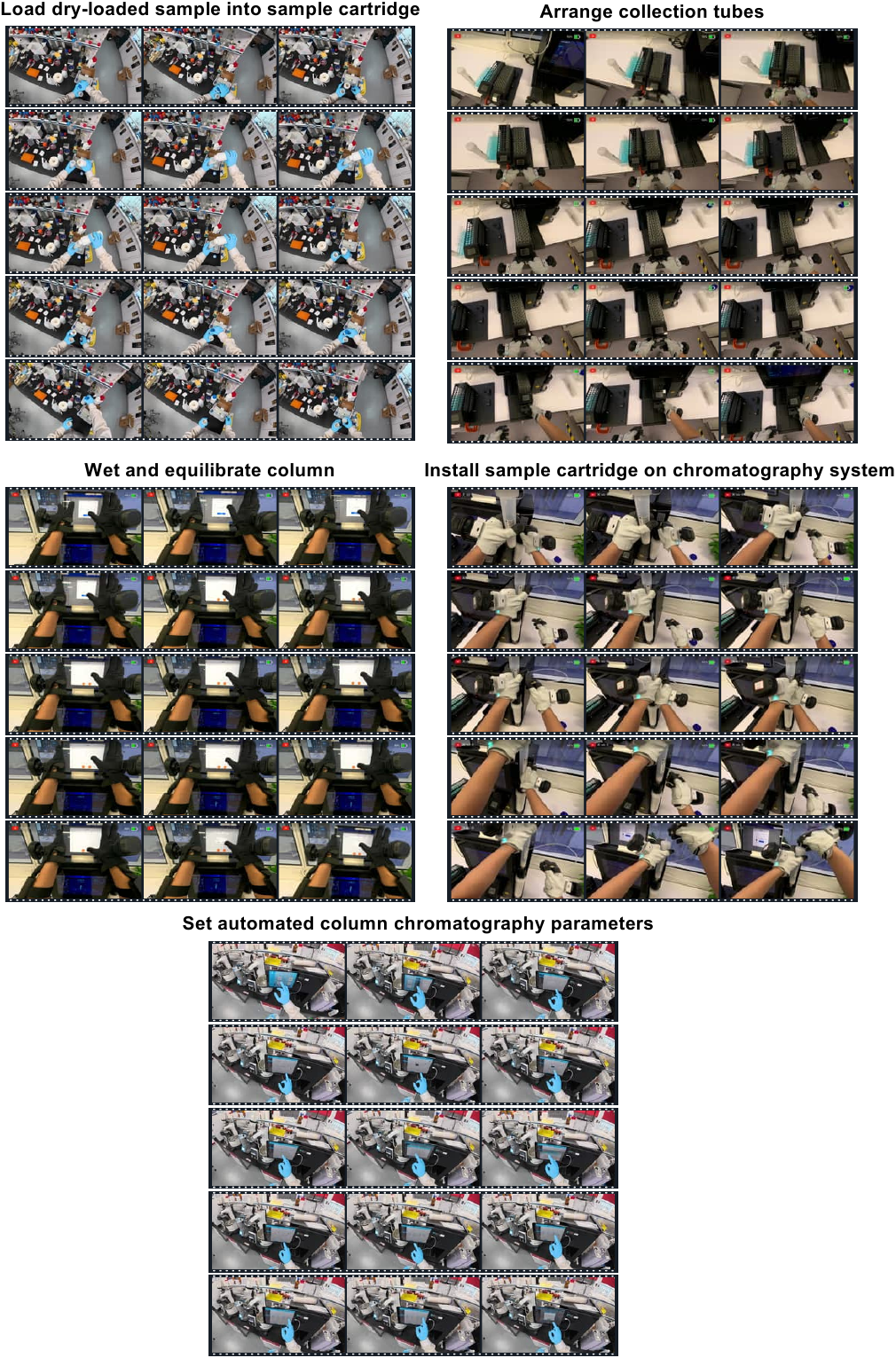}{column_chromatography}{Column Chromatography Preparation}
    {Loading and installing the sample cartridge, equilibrating the column, arranging collection tubes, and setting separation parameters.}
\endgroup
\medskip

\section{Annotation Pipeline Implementation and Quality Assurance}
\label{app:annotation_implementation}

\label{app:audit_criteria}

\paragraph{Sampling and blind review protocol.}
To evaluate end-to-end annotation quality directly from human visual inspection, we drew a stratified random sample of $103$ videos ($9.5\%$ of the $1,080$-video corpus) spanning all eight experimental phases and disjoint from the $60$-video comparison set in \cref{sec:annotation_comparison}.
Two PhDs in synthetic organic chemistry independently reviewed each video across all eight annotation components (four visual and four semantic) in an inspection interface overlaying boxes, masks, OCR text, hand--object links, temporal intervals, and semantic labels onto the source footage.
Any disagreement between the two auditors was adjudicated jointly with a senior chemistry professor, adopting the stricter error category whenever borderline cases arose.

\paragraph{Task-relevant visual scoping.}
Real-world laboratory benches routinely contain background items (e.g., storage racks or unused bottles at the bench periphery) uninvolved in the ongoing procedure.
Visual auditing therefore focuses on the \emph{active workspace} in the evidence frames attached to each action: auditors inspect all visible hands, manipulated tools and vessels, approached or receiving containers, and legible reagent labels, vessel graduations, or instrument displays relevant to the operation, rather than uninvolved background clutter.
Text rendered physically unreadable in the raw video by motion blur, defocus, or occlusion---such that human experts cannot read it either---is not counted as an OCR miss, whereas fabricating text on unreadable regions is penalized as a major error.
Component-specific criteria are detailed in \cref{tab:si_audit_rubric}.

\begin{table}[H]
    \centering
    \captionsetup{width=0.98\linewidth,skip=6pt}
    \caption{\textbf{Grading criteria for the 103-video human expert audit.} A video fails a given criterion if \emph{any} of the eight components exhibits an error meeting that severity anywhere in the recording.}
    \label{tab:si_audit_rubric}
    \footnotesize
    \setlength{\tabcolsep}{4.5pt}
    \renewcommand{\arraystretch}{1.16}
    \begin{tabularx}{0.98\linewidth}{@{}>{\raggedright\arraybackslash\bfseries}p{0.15\linewidth}
                                    >{\raggedright\arraybackslash}p{0.25\linewidth}
                                    >{\raggedright\arraybackslash}p{0.29\linewidth}
                                    >{\raggedright\arraybackslash}X@{}}
        \toprule
        Component & Pass (Standard Tolerance) & Minor Error & Major Error \\
        \midrule
        \multicolumn{4}{@{}l}{\textit{Instance-Level Visual Components (inspected on task-relevant entities in bound evidence frames)}} \\[1pt]
        \midrule
        Bounding Boxes &
        Tightly encloses each manipulated or referenced apparatus with the correct category label. &
        Slightly loose or marginally clipped box (e.g., trimming a narrow stem or stopper tip) that still unambiguously isolates the correct object. &
        Missed active apparatus, false box on background clutter, wrong apparatus category, or box shifted onto another object. \\[2pt]
        Instance Masks &
        Cleanly follows the visible silhouette of hands and apparatus, ignoring negligible edge roughness on reflective glass. &
        Localized mask leakage or rim/meniscus erosion on transparent glassware that still delineates the correct single instance without merging neighbors. &
        Missing or severely fragmented mask on an active object, merging distinct objects into one mask, or segmenting the wrong region. \\[2pt]
        OCR Annotations &
        Accurately transcribes all human-legible reagent names, concentrations, graduations, and digital readings (ignoring case or trivial punctuation). &
        Minor character-level typo on secondary text (e.g., visually similar characters) that does not alter chemical identity, units, or numerical value. &
        Wrong chemical name/formula, misread number, unit, or decimal point, missed legible key label, or hallucinated text on illegible/blank regions. \\[2pt]
        Hand--Object--Container &
        Correctly links each active hand to the object it holds/contacts and the target container it approaches or manipulates. &
        Brief contact-state lag right at grasp initiation or release while pairing the correct hand, held tool, and container. &
        Swapped left/right hand, wrong held object, reversed source vs.\ target container, or fabricated hand--object interaction. \\
        \midrule
        \multicolumn{4}{@{}l}{\textit{Hierarchical Semantic Components (inspected across the full recording)}} \\[1pt]
        \midrule
        Phase &
        Correctly identifies the experimental phase(s) (or \emph{Other}) governing the sequence of operations. &
        Slight transition shift during setup/cleanup handoffs between consecutive phases without misclassifying core operations. &
        Misclassified experimental phase, omitted phase present in the footage, or hallucinated non-existent phase. \\[2pt]
        Temporal Segment &
        Start and end times naturally bracket the complete atomic manipulation from initiation to completion. &
        Noticeable boundary drift that includes brief pre-/post-action idle holding or trims minor preparation, while capturing the full core interaction. &
        Missed atomic action, hallucinated segment during inactivity, distinct actions merged together, or decisive manipulation/state change cut off. \\[2pt]
        Action Label &
        Assigns the accurate operation label from the parent phase's vocabulary (or an appropriate free-text \emph{Other} label). &
        Borderline choice between closely related operations (e.g., small-volume pour vs.\ addition) that remains chemically plausible in context. &
        Chemically inaccurate action label (e.g., confusing lower-phase drainage with upper-phase collection, or rinsing with reagent charging) or phase mismatch. \\[2pt]
        Caption &
        Faithfully describes the action, involved apparatus/reagents, and visible state changes (e.g., dissolution, phase separation, color shift). &
        Omits a minor auxiliary detail (e.g., support clamp) or uses slightly generic wording while remaining fully faithful to visible events. &
        Any hallucinated unseen chemical event or reagent, reversed transfer direction, contradicted visual state change, or factual error. \\
        \bottomrule
    \end{tabularx}
\end{table}

\paragraph{Grading tiers and video-level aggregation.}
Expert review classifies each annotation component into three tiers: \emph{Pass}, \emph{Minor Error}, and \emph{Major Error}.
Broadly, \textbf{Pass} indicates that the annotation accurately aligns with the target object, interval, or operation within standard visual tolerance; \textbf{Minor Error} denotes a noticeable localized imperfection (e.g., a slightly loose or clipped box, partial rim erosion on transparent glassware, or mild timestamp drift) that still uniquely identifies the intended instance and preserves the correct chemical meaning; and \textbf{Major Error} covers any flaw that compromises factual, spatial, or procedural validity, such as hallucinations, missed or misidentified active apparatus, merged instances, misread labels or values, or truncated state changes.
Pass rates are aggregated strictly at the \textbf{video level} under a one-strike rule: a video passes the major-error criterion only if \emph{zero} major errors occur across all annotated actions and all eight components ($97 / 103 = 94.2\%$), and passes the strict criterion only if \emph{neither} major \emph{nor} minor errors occur anywhere in the video ($92 / 103 = 89.3\%$).

\section{Benchmark Construction, Task Definitions, and Examples}
\label{app:benchmark_types}

\paragraph{Response handling.}
We retried transient network failures that yielded no model response without a preset limit.
For each model--question pair, an unparseable response or a generic refusal triggered at most three retries, allowing at most four returned responses in total.
We scored the first response that could be evaluated under the task protocol, including incorrect answers.
For each model, we computed first-response validity as the fraction of the 2,017 benchmark questions for which its first returned response was scorable under the task protocol.
This rate exceeded 99\% for each of the 11 models.
When the task or diagnostic condition allowed a judgment of insufficient evidence, we treated that judgment as a scorable answer even when the available evidence was sufficient.
For the temporal score in \Cref{tab:benchmark_results}, all 11 models were evaluated on the same set of questions ($N_{\mathrm{time}}=523$), with one score per model per question.

\paragraph{Spatial matching.}
At each IoU threshold $\tau \in \{0.50, 0.55, \ldots, 0.95\}$, we match predicted boxes to reference boxes one to one within each question.
A match requires an IoU of at least $\tau$ and agreement on the fields used for scoring that task.
For DDR, the predicted reading must agree with the reference reading for the matched instrument.
For COS, the predicted boxes must identify the same reference object across the requested frames.
Each match contributes one TP, each unmatched prediction one FP, and each unmatched reference box one FN.
For example, consider a DDR target with one reference box and one prediction. At $\tau=0.50$, a prediction with an IoU of $0.80$ but an incorrect reading leaves both boxes unmatched, yielding $(\mathrm{TP},\mathrm{FP},\mathrm{FN})=(0,1,1)$.
We pool these counts across all spatial questions at each threshold and report $100$ times the mean of the threshold-specific micro-F1 scores.

For the DDR reading and COS identity checks, two judge models each compare the prediction with the reference answer.
When their judgments differ, both judges reassess the disputed field once.
Their agreed judgment determines whether the field passes. If disagreement persists, we flag the question for review.
No question remained unresolved after reassessment in this evaluation.

\paragraph{Evidence sufficiency with full visual input.}
The 52 questions used in the truncation experiment in \cref{fig:visual_evidence}(b) were answerable from the full visual input and required evidence from both the beginning and the end of the video.
Models could report insufficient evidence in all three conditions.
Under \emph{Start Only} and \emph{End Only}, this response correctly identified that required evidence was missing.
With the full input, each of the 11 models incorrectly reported insufficient evidence on at most 3 of the 52 questions.

\clearpage
\subsection{Worked Examples}
\label{sec:si_worked_examples}

To illustrate the 14 task types more intuitively, we randomly selected one question from each task type and present it in full in \Crefrange{fig:si_example_ei}{fig:si_example_aol}.
Each example includes the visual input, the question and response format, the reference answer, and the scoring rubric.
For long input sequences, the figures show representative frames.
The EgoChemBench release will provide the complete inputs used for the evaluation reported in \Cref{tab:benchmark_results}.
Each entry, indexed by question ID, will contain the exact question text, all images or video frames in the order presented to the model, and any timestamps or time windows supplied with the question.

\medskip
\begingroup
\ifdefined\nolinenumbers\nolinenumbers\fi
\captionsetup{skip=5pt}
\newcommand{\siFullExample}[4]{%
    \par\noindent\begin{minipage}{\linewidth}
        \captionsetup{type=figure}
        \centering
        \includegraphics[width=\linewidth,height=\dimexpr\textheight-30pt\relax,
            keepaspectratio,pagebox=mediabox]{figures/benchmark_examples/#2.pdf}\par
        \caption{\textbf{#3.} #4}\label{fig:si_example_#1}%
    \end{minipage}\par
}

\siFullExample{ei}{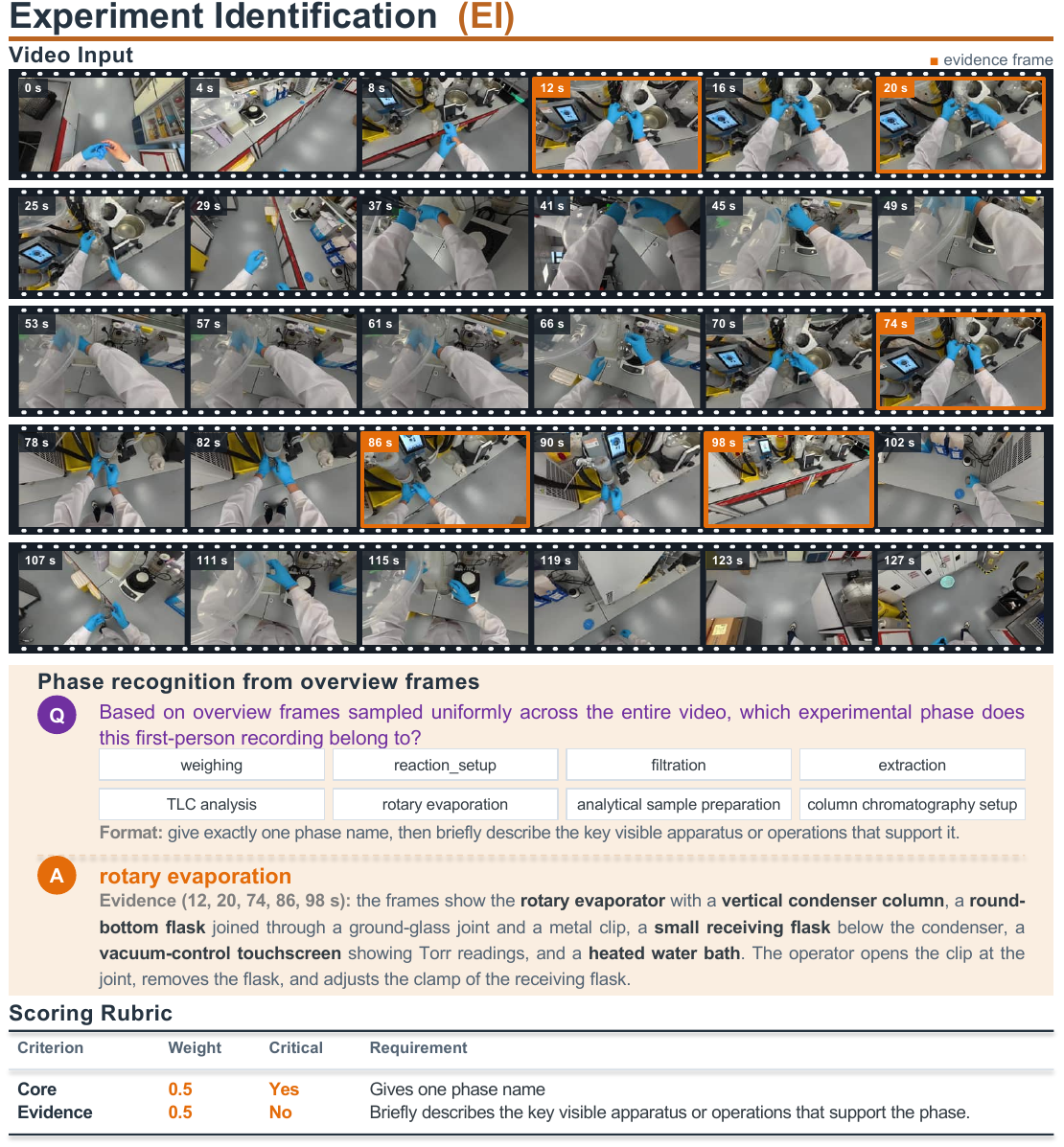}{Experiment Identification (EI)}
    {Identifying the rotary evaporation phase from sampled overview frames.}

\newpage
\siFullExample{dd}{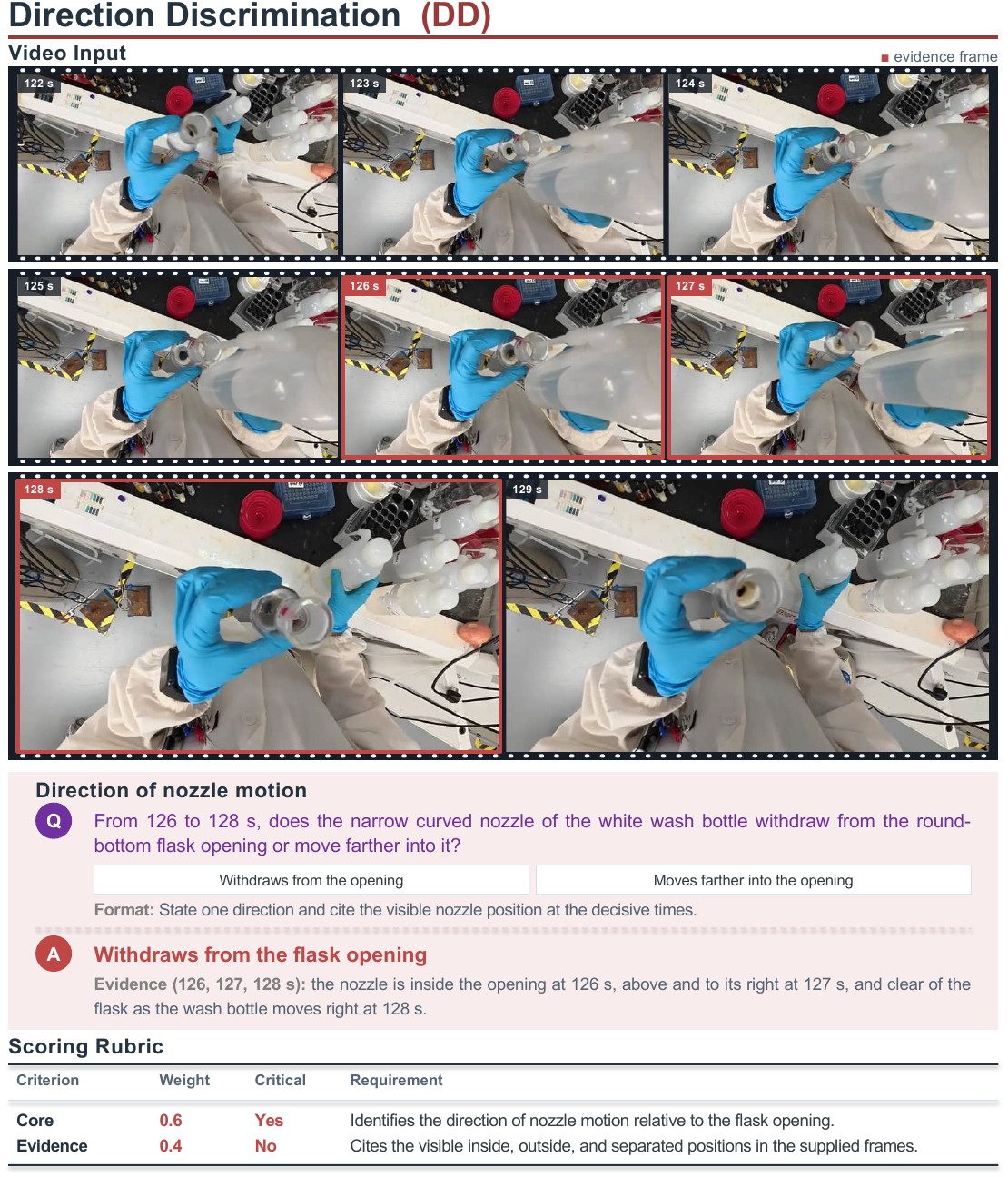}{Direction Discrimination (DD)}
    {Determining whether the wash-bottle nozzle is withdrawn from a flask or inserted farther into it.}

\newpage
\siFullExample{ib}{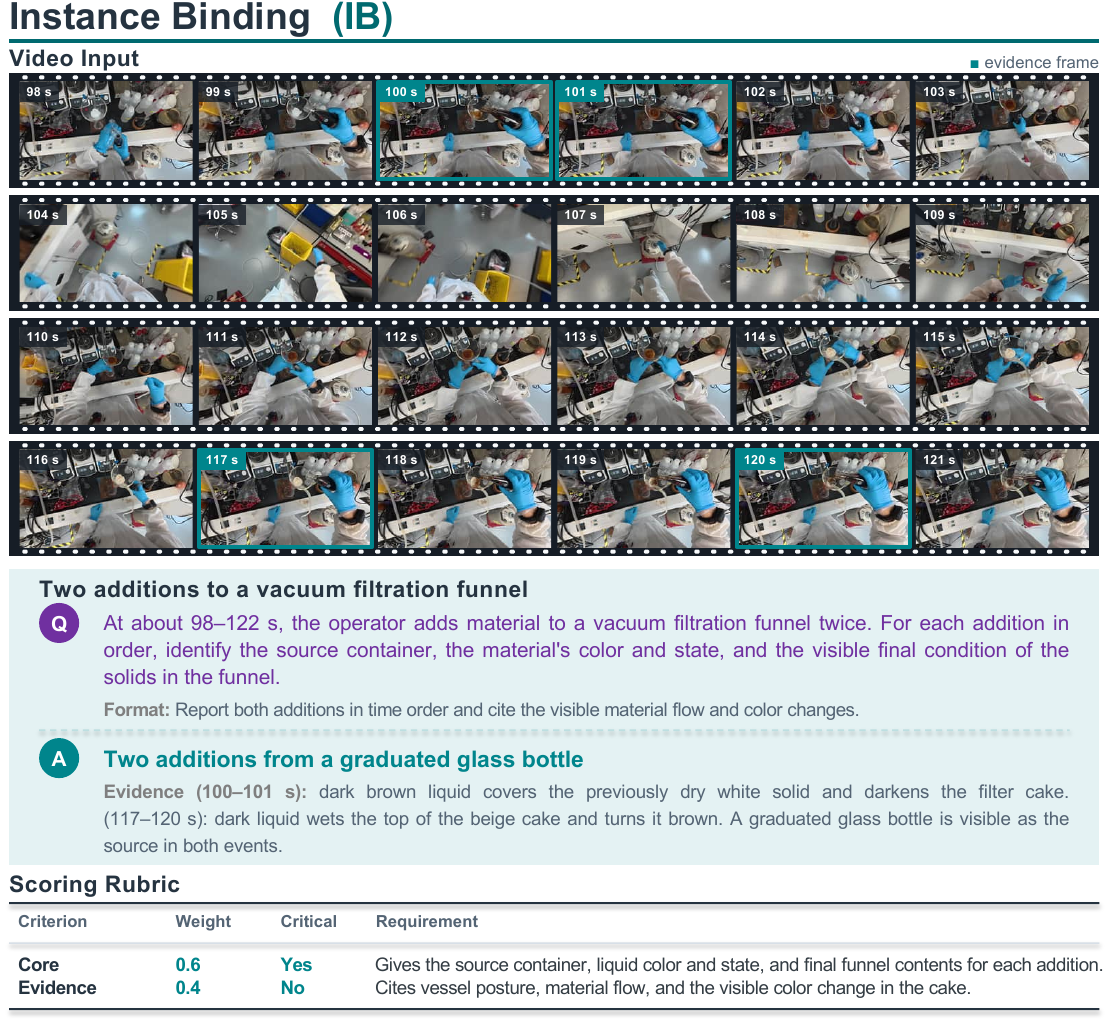}{Instance Binding (IB)}
    {Binding two additions to their source container and tracking changes in the filter cake.}

\newpage
\siFullExample{ct}{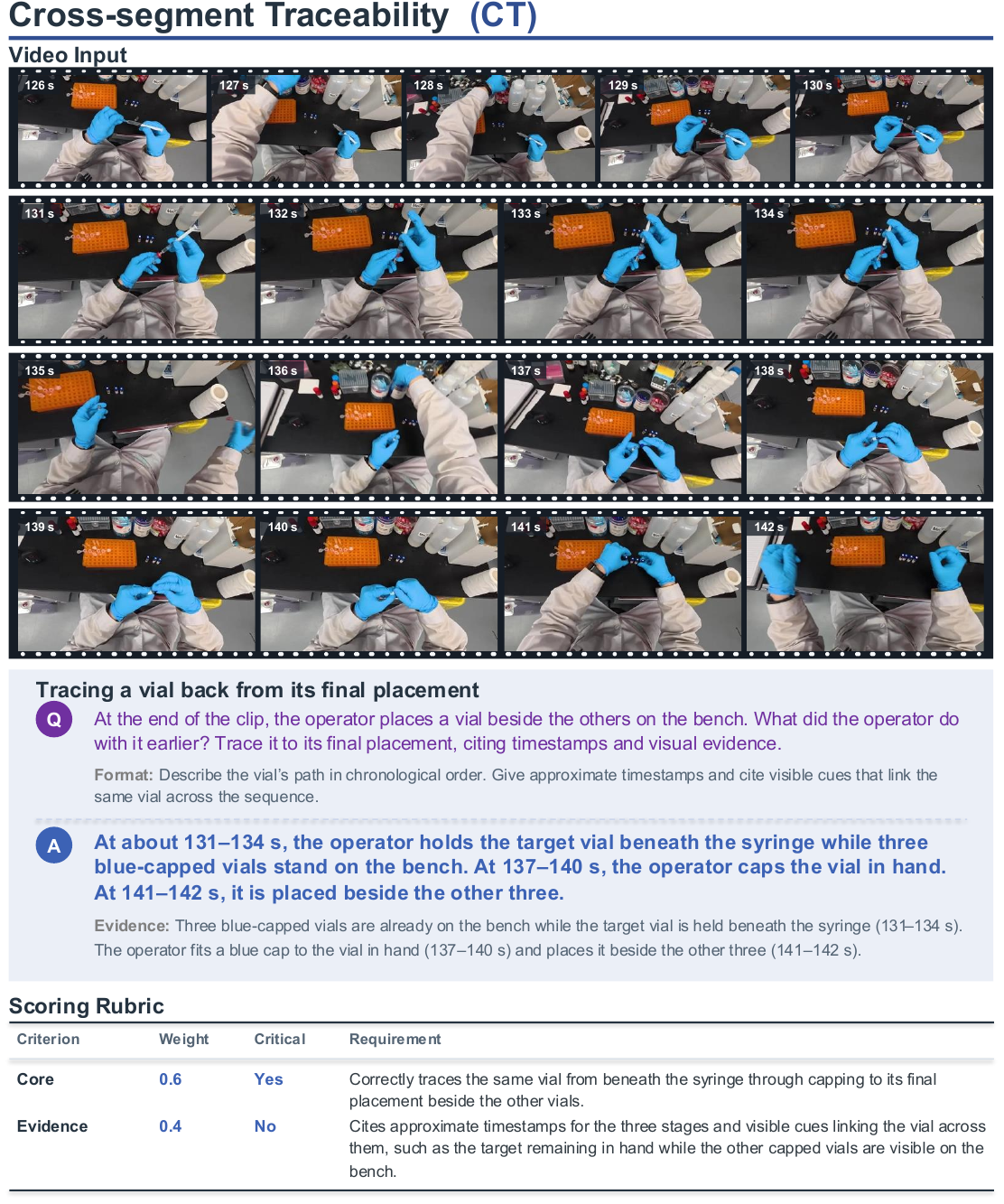}{Cross-segment Traceability (CT)}
    {Tracing a vial through pickup, capping, and placement.}

\newpage
\siFullExample{es}{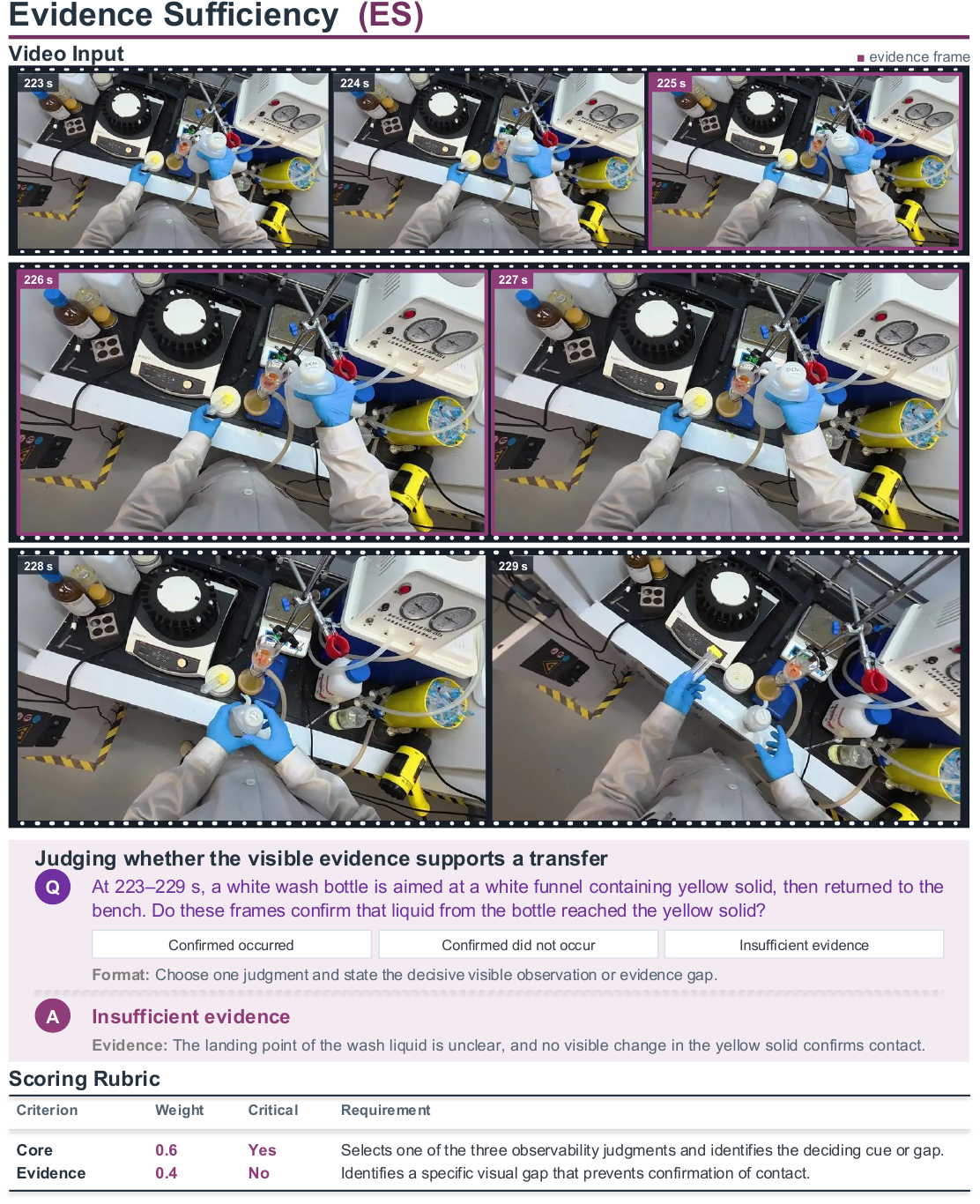}{Evidence Sufficiency (ES)}
    {Assessing whether the frames establish that liquid from a wash bottle reached the solid in the funnel.}

\newpage
\siFullExample{dcl}{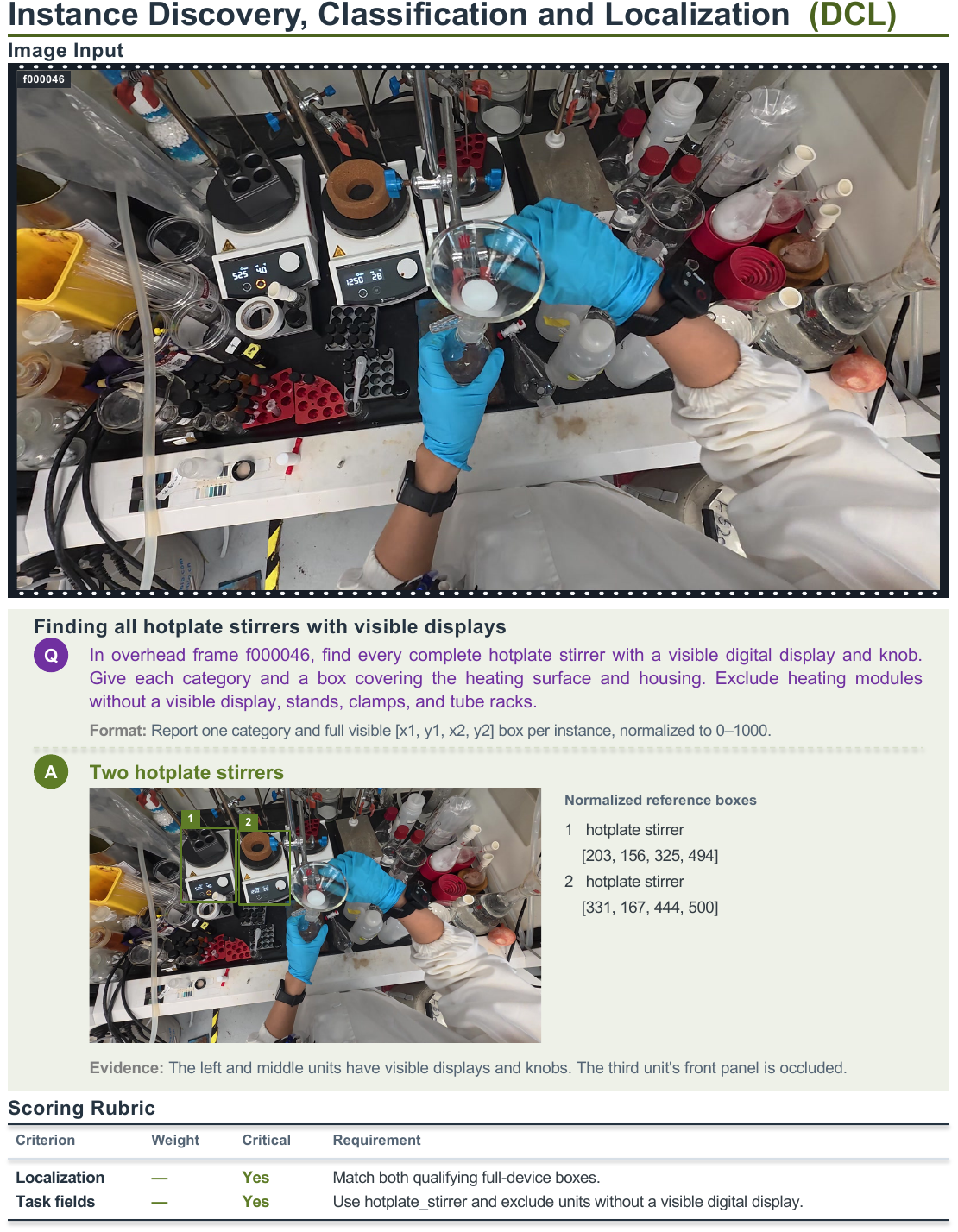}{Instance Discovery, Classification and Localization (DCL)}
    {Identifying and boxing hotplate stirrers with visible displays and knobs.}

\newpage
\siFullExample{clc}{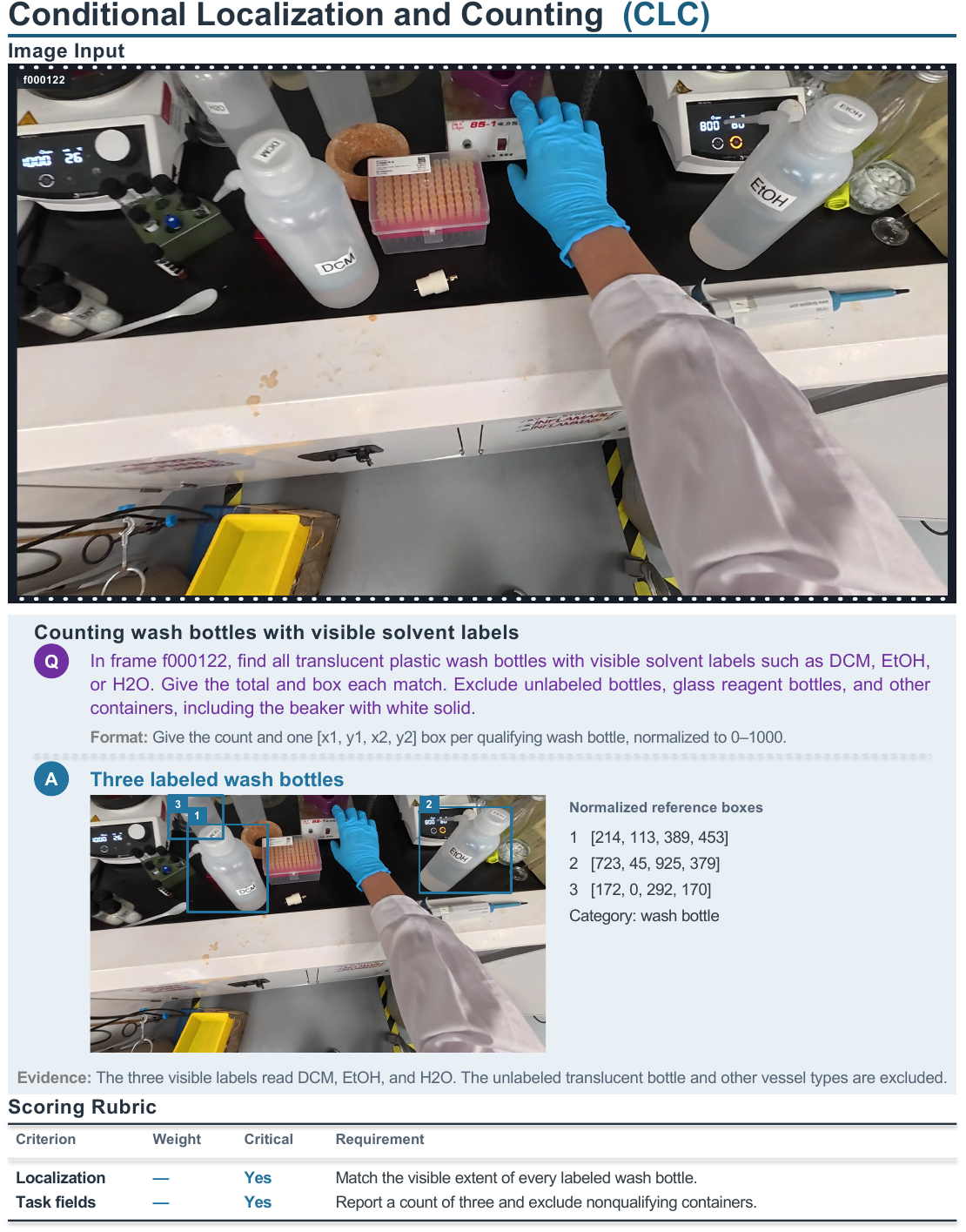}{Conditional Localization and Counting (CLC)}
    {Counting and boxing wash bottles with visible solvent labels.}

\newpage
\siFullExample{hol}{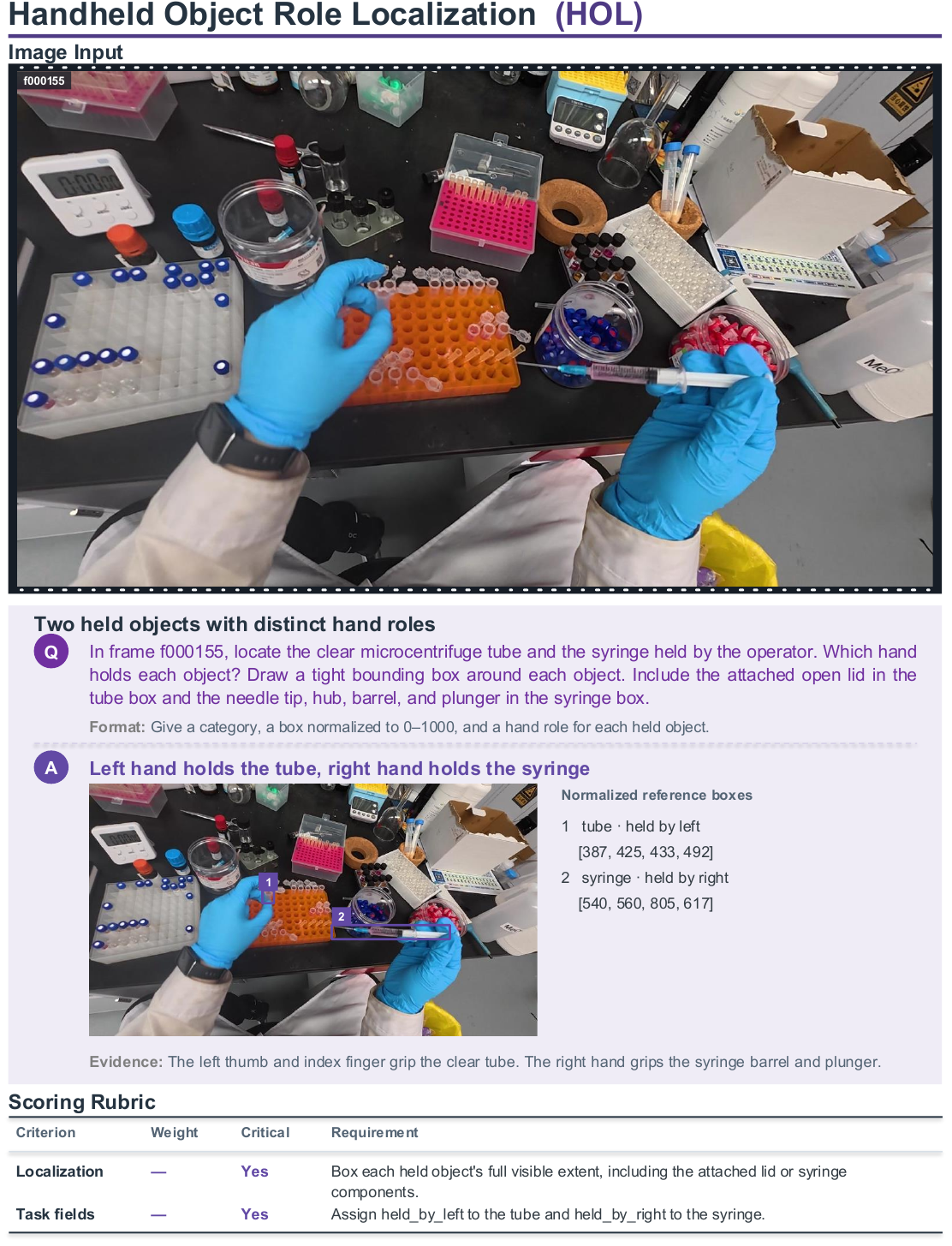}{Handheld Object Role Localization (HOL)}
    {Localizing a microcentrifuge tube and a syringe and assigning each to the hand that holds it.}

\newpage
\siFullExample{ddr}{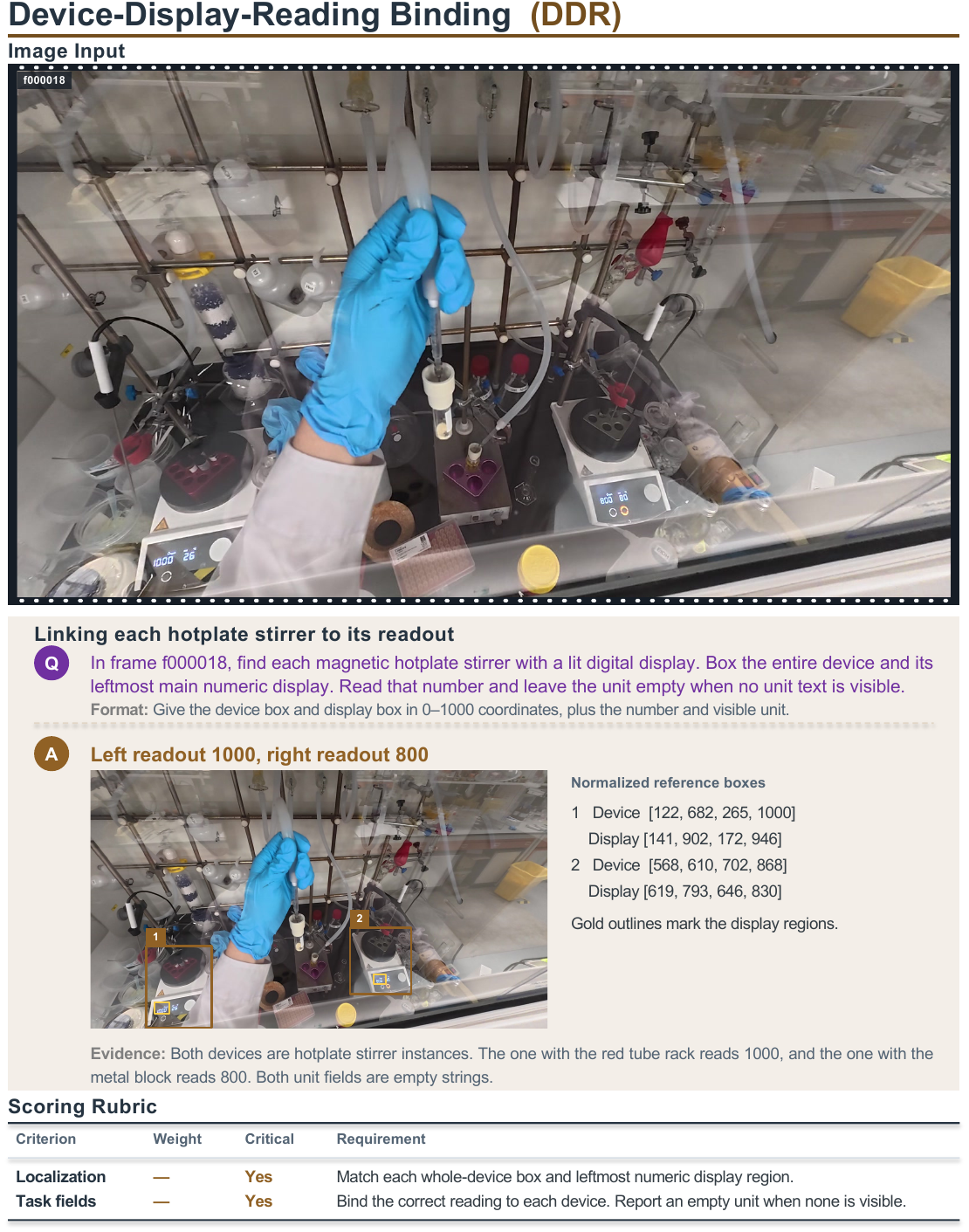}{Device-Display-Reading Binding (DDR)}
    {Linking each hotplate stirrer to its display region and numeric readout.}

\newpage
\siFullExample{cos}{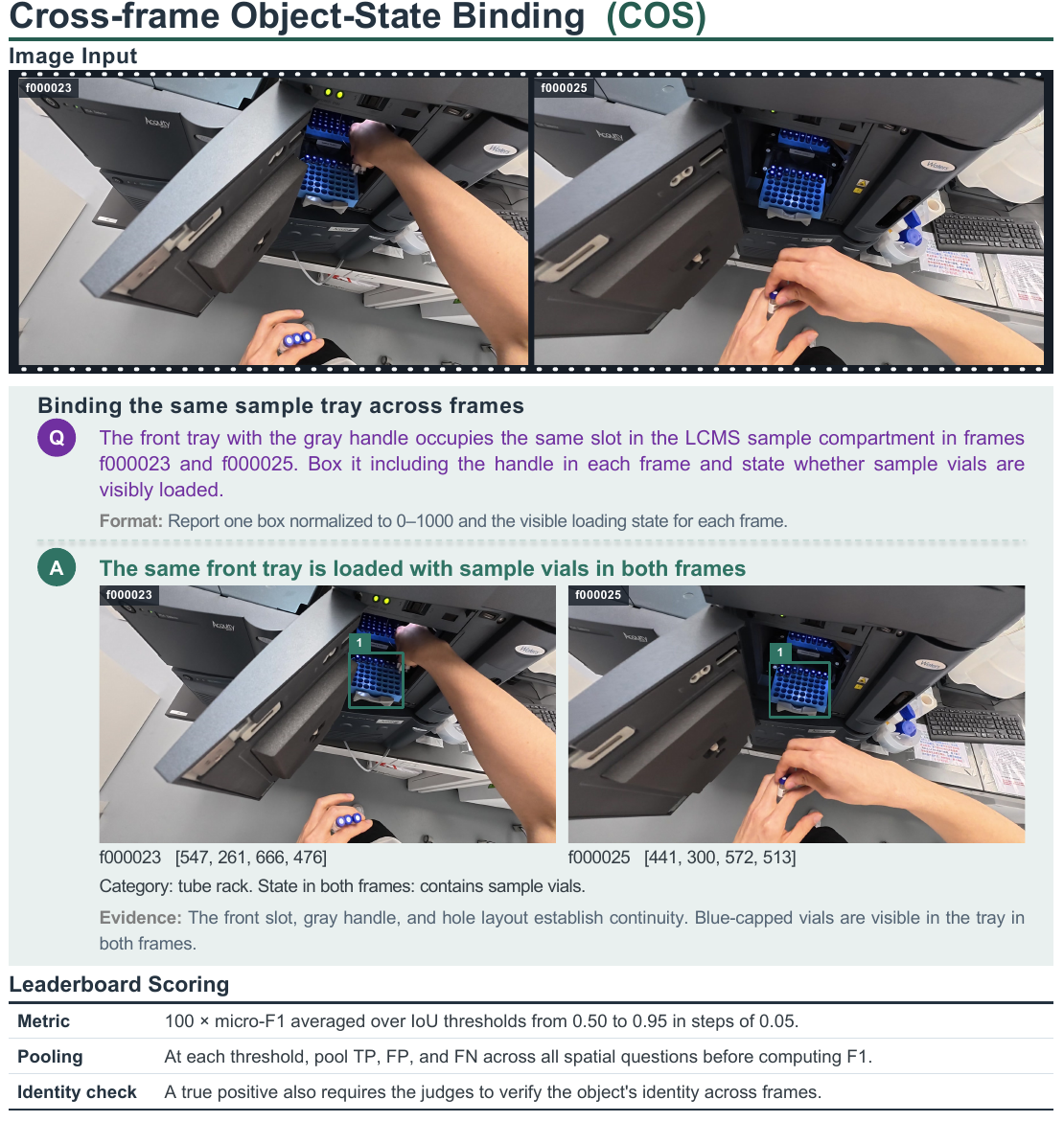}{Cross-frame Object-State Binding (COS)}
    {Localizing the same sample tray in two frames and identifying its loading state.}

\newpage
\siFullExample{etl}{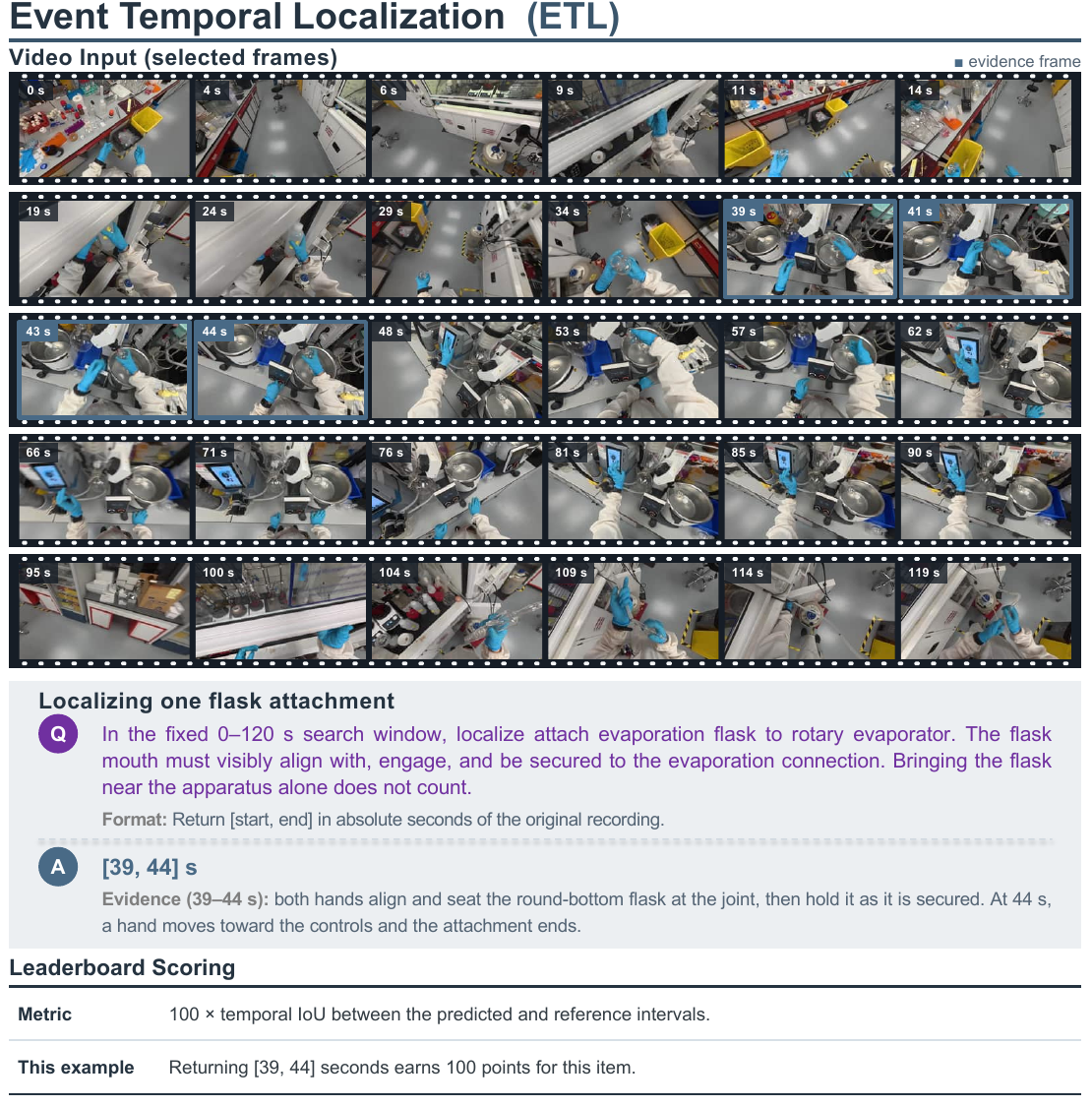}{Event Temporal Localization (ETL)}
    {Localizing the start and end of an evaporation flask attachment.}

\newpage
\siFullExample{asi}{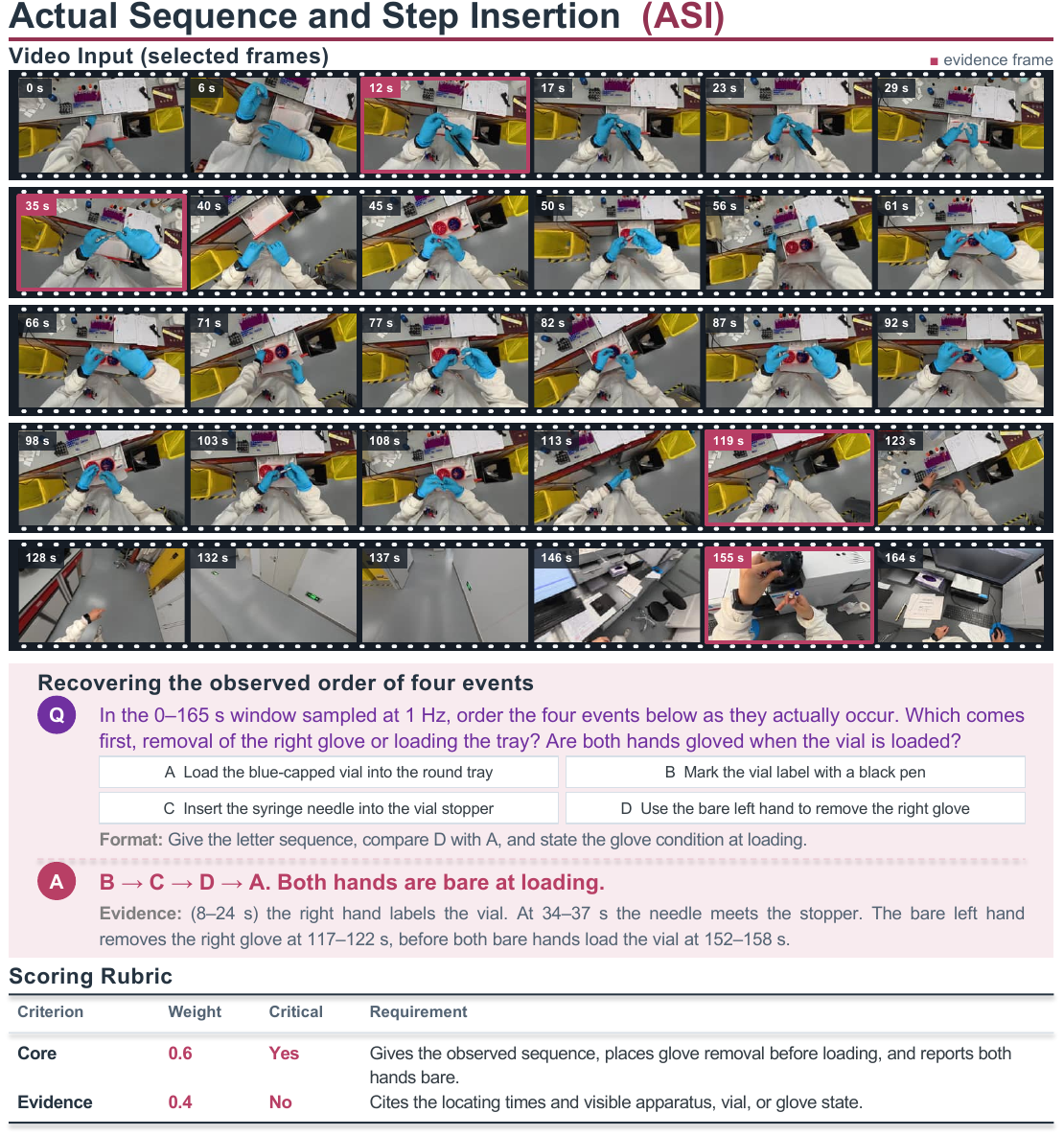}{Actual Sequence and Step Insertion (ASI)}
    {Ordering four observed operations and checking glove state when the vial is loaded.}

\newpage
\siFullExample{vsc}{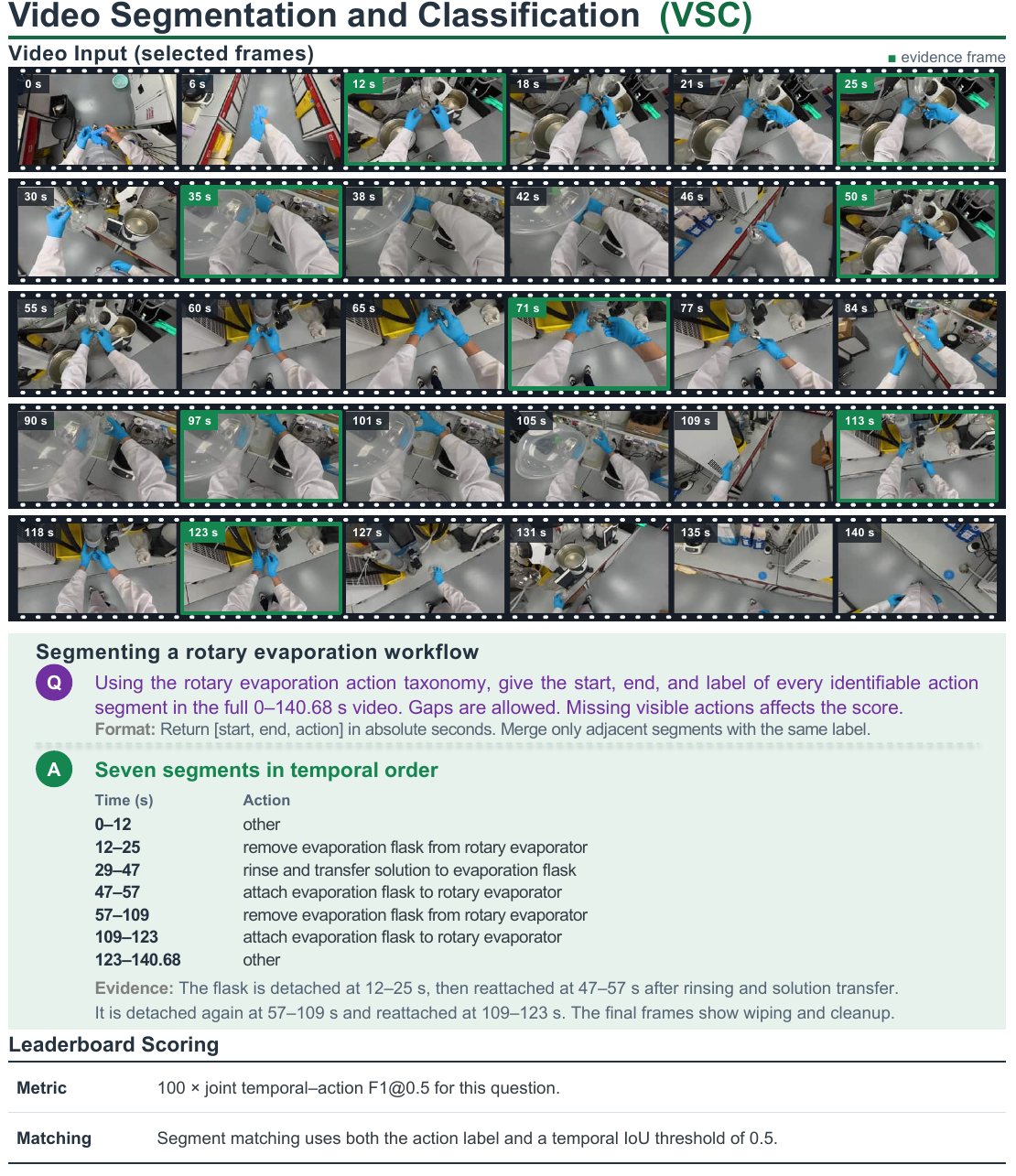}{Video Segmentation and Classification (VSC)}
    {Segmenting a rotary evaporation video and assigning an action label to each interval.}

\newpage
\siFullExample{aol}{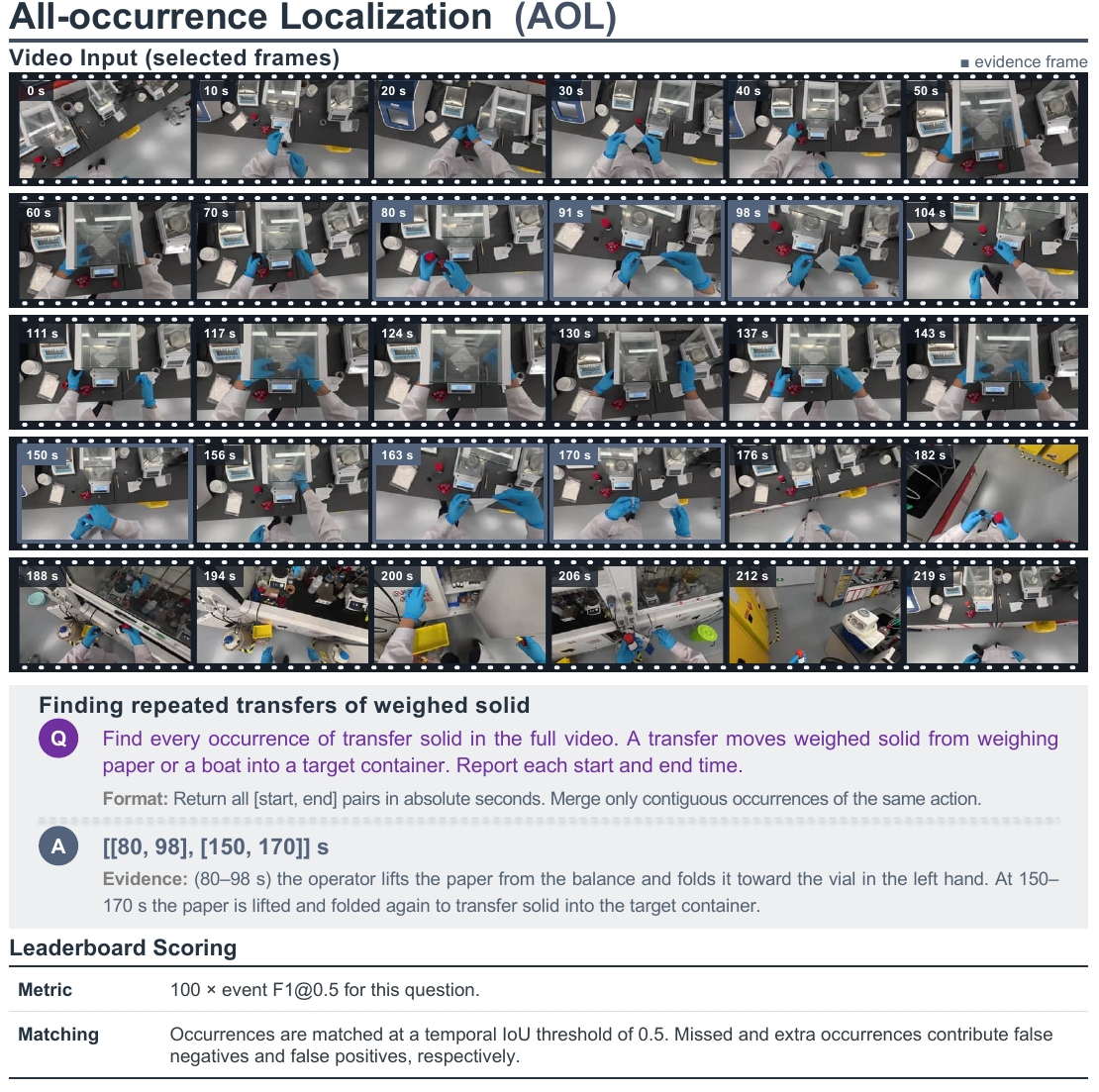}{All-occurrence Localization (AOL)}
    {Localizing every transfer of weighed solid in a video.}
\endgroup

\clearpage
\subsection{Expert Review Interface}
\label{sec:expert_review_interface}

To support careful and consistent question-level review, we developed a dedicated desktop interface, shown in \cref{fig:expert_review_interface}.
Reviewers first inspect each question and its sampled input frames with the reference answer hidden, so that their initial judgment is not influenced by the reference.
They can then consult the reference answer and scoring rubric, record a verdict, flag potential issues, and suggest corrections.

\begin{figure}[H]
    \centering
    \includegraphics[width=\linewidth]{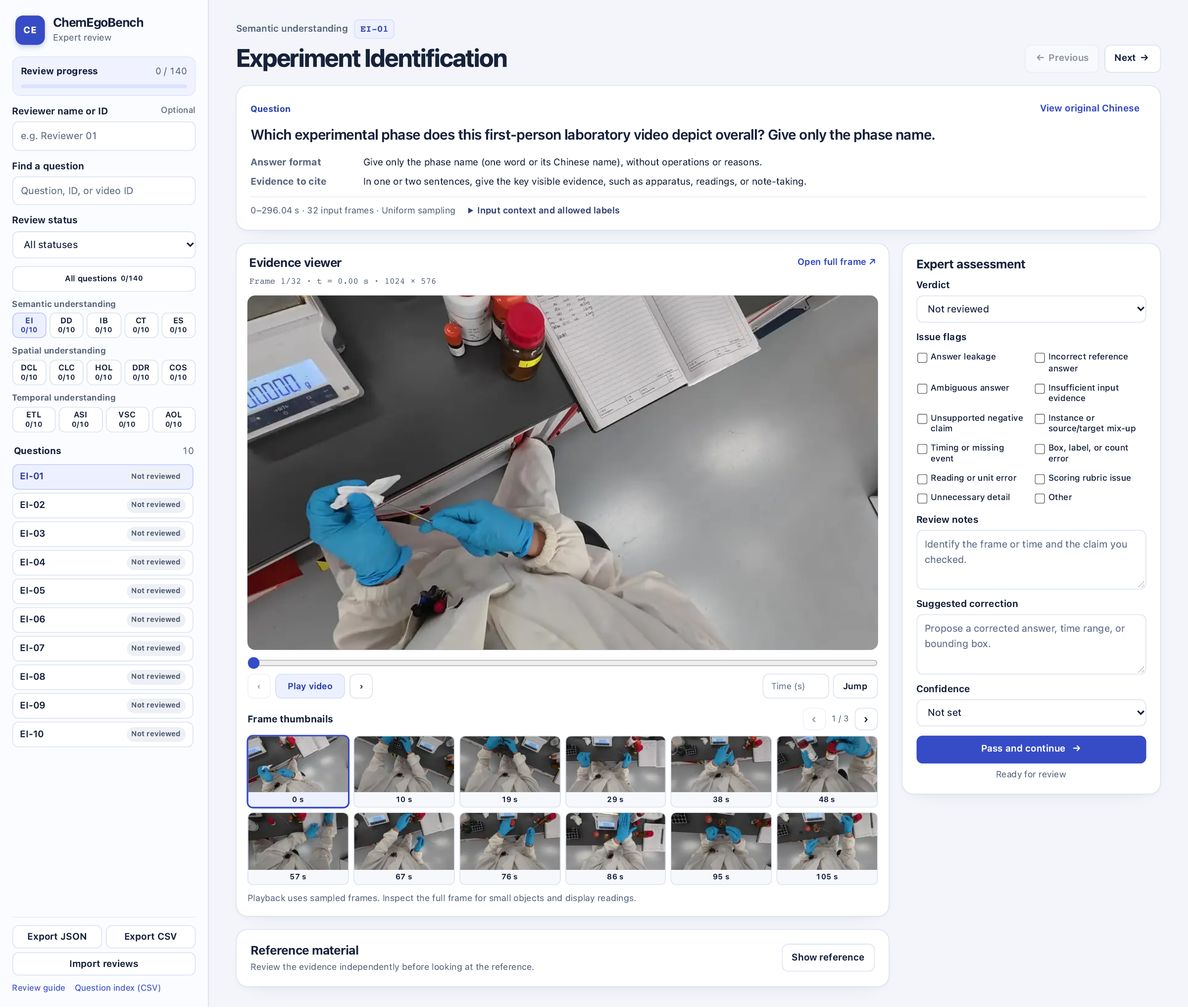}
    \caption{\textbf{Desktop interface for expert review of EgoChemBench questions.}
    The screenshot shows an Experiment Identification item (EI-01), with task navigation on the left, sampled frames in the center, and the assessment form on the right.}
    \label{fig:expert_review_interface}
\end{figure}

\section{Reliability and Human Validation of LLM Judges}
\label{sec:judge_validation}

\begin{figure}[H]
    \centering
    \includegraphics[width=\textwidth]{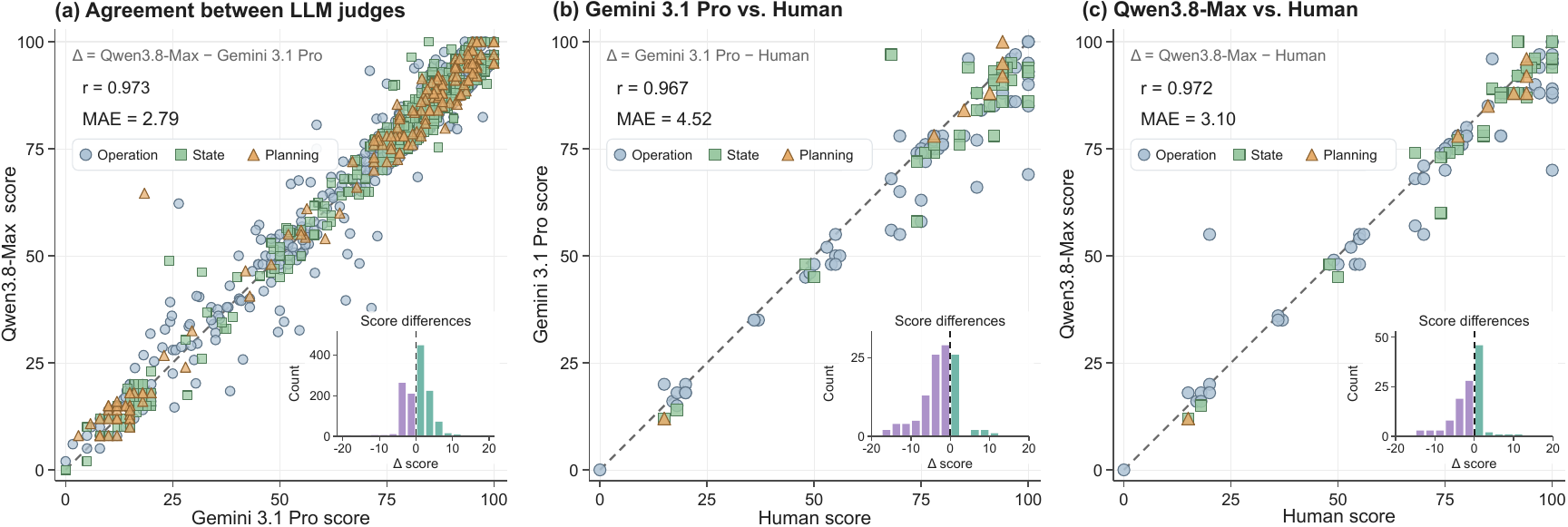}
    \caption{\textbf{Inter-judge and judge--human scoring agreement.}
    Each scatter point represents one model's response to one question, with one score on each axis.
    Blue circles, green squares, and orange triangles denote the \emph{Operation}, \emph{State}, and \emph{Planning} labels encoded in the question IDs, respectively.
    Each inset shows the distribution of paired score differences ($\Delta$).
    \textbf{(a)} agreement between the two LLM judges, Qwen3.8-Max and Gemini 3.1 Pro ($r = 0.973$, $\mathrm{MAE} = 2.79$);
    \textbf{(b)} agreement between Gemini 3.1 Pro and the human chemistry expert on $n = 117$ randomly sampled items ($r = 0.967$, $\mathrm{MAE} = 4.52$); and
    \textbf{(c)} agreement between Qwen3.8-Max and the human expert on the same 117 items ($r = 0.972$, $\mathrm{MAE} = 3.10$).
    All scores are on a 0--100 scale. Dashed diagonal lines denote exact agreement ($y = x$).}
    \label{fig:judge_agreement}
\end{figure}

Open-ended semantic tasks require evaluating free-form responses that cannot be reduced to bounding-box IoU or timestamp matching.
For the main EgoChemBench evaluation, we assess 11 MLLMs and use two additional models, Gemini 3.1 Pro and Qwen3.8-Max, solely as judges.
First, for semantic tasks, the two judges independently score each response using the expert-authored rubric for that question.
The rubric specifies the factual and procedural criteria and their contributions to the 0--100 score.
We use the \emph{Operation}, \emph{State}, and \emph{Planning} labels only to group responses for display in \cref{fig:judge_agreement}.
Second, we pair two frontier judges from distinct model families and average their independent scores, so that no single model family dominates the evaluation.

\paragraph{Inter-judge consistency.}
To examine whether the two judges apply the rubrics consistently, we first compare their independently assigned scores.
As shown in \cref{fig:judge_agreement}(a), the scores from Qwen3.8-Max and Gemini 3.1 Pro exhibit a strong linear correlation across all three rubric categories ($r = 0.973$, $\mathrm{MAE} = 2.79$).
The distribution of score differences ($\Delta = \text{Qwen3.8-Max} - \text{Gemini 3.1 Pro}$) is concentrated around zero, indicating that the two cross-family judges interpret and apply the question-specific criteria in a largely consistent manner, differing by fewer than three points on average.

\paragraph{Alignment with human expert grading.}
High inter-judge consistency alone does not guarantee grading accuracy, since the two judges could share common biases.
To verify alignment with human judgment, we randomly sampled $n = 117$ evaluated items covering \emph{Operation}, \emph{State}, and \emph{Planning}.
A chemistry expert, blinded to both the identity of the evaluated model and the LLM judges' scores, independently graded each response using the same question-specific rubrics.
As shown in \cref{fig:judge_agreement}(b) and \cref{fig:judge_agreement}(c), both LLM judges correlate strongly with the human expert: Gemini 3.1 Pro achieves $r = 0.967$ with an MAE of $4.52$, and Qwen3.8-Max achieves $r = 0.972$ with an MAE of $3.10$.

\section{Performance--Cost Analysis}
\label{app:performance_cost}

We compare the scores and inference costs of the 11 MLLMs evaluated on EgoChemBench. \Cref{fig:pareto_summary} shows the Pareto frontiers for the Overall score and the three task groups, and \cref{fig:pareto_tasks} shows the frontiers for all 14 task types. The cost axis is logarithmic and decreases from left to right. A model dominates another if it achieves at least the same score at no greater cost, with a strict improvement in either score or cost. Green markers identify the nondominated models in each panel.

\paragraph{Overall performance.}
GPT-6 Astra achieves the highest Overall score (64.84). GPT-6.1 Sol scores 63.18 at 21.2\% of Astra's cost, a difference of 1.66 points. GPT-6.1 Terra scores 62.12 at 10.3\% of Astra's cost. At the lowest cost among the evaluated models, GPT-6 Luna scores 48.49.

\paragraph{Trade-offs by task group.}
GPT-6 Astra leads on semantic and spatial understanding, while Claude Opus 5.5 leads on temporal understanding. 
On spatial understanding, GPT-6.1 Terra performs on par with Astra at roughly 10\% of Astra's cost.
On temporal understanding, GLM-5.3-Flash performs close to Claude Opus 5.5 at roughly 10\% of Claude Opus 5.5's cost.

\paragraph{Trade-offs by task type.}
On DCL, Claude Haiku 5.5 scores 52.76, within 2.87 points of Claude Opus 5.5, at 3.5\% of its cost. On ASI, DeepSeek-V4.1-Flash achieves the highest score (86.32) at 16.2\% of GPT-6 Astra's cost for that task. These examples show that the models on the Overall frontier and those on the frontier of a specific task can differ. The task-level frontiers therefore support model selection when the workload concentrates on particular task types.

\begin{figure}[H]
    \centering
    \includegraphics[width=0.90\linewidth]{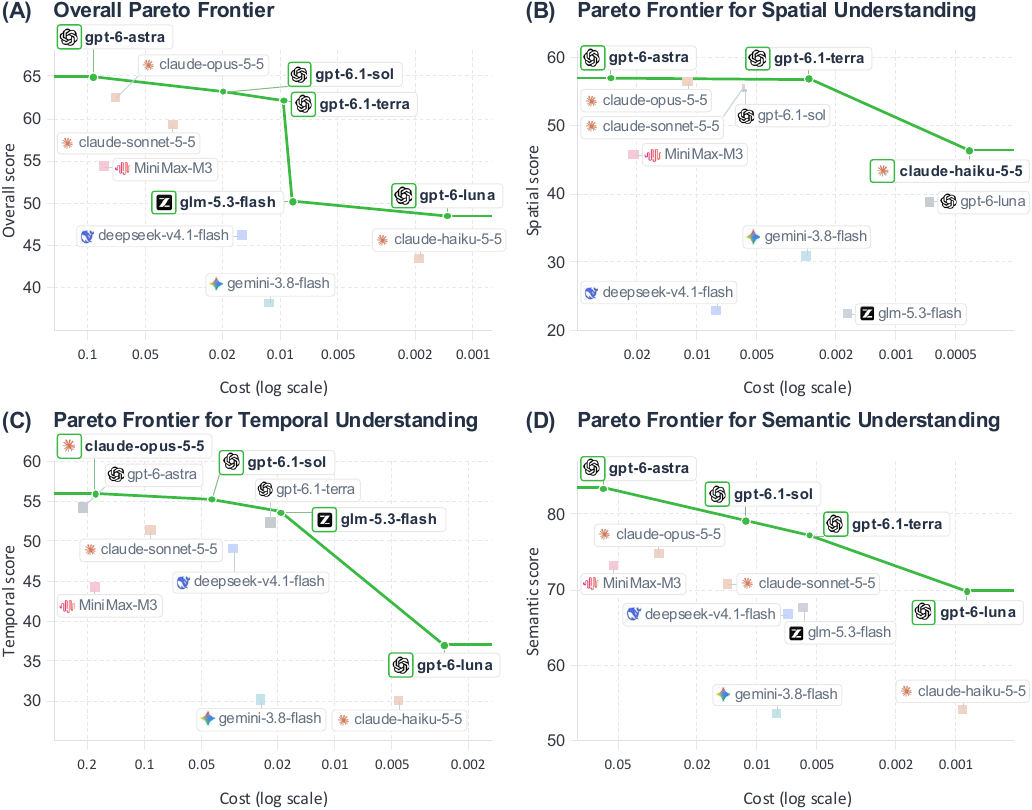}
    \caption{\textbf{Performance--cost Pareto frontiers on EgoChemBench.}
    Panels (A)--(D) show Overall, spatial, temporal, and semantic scores, respectively.
    Green markers and lines identify the Pareto frontier in each panel.}
    \label{fig:pareto_summary}
\end{figure}

\begin{figure}[p]
    \centering
    \includegraphics[width=\linewidth,height=0.91\textheight,keepaspectratio]{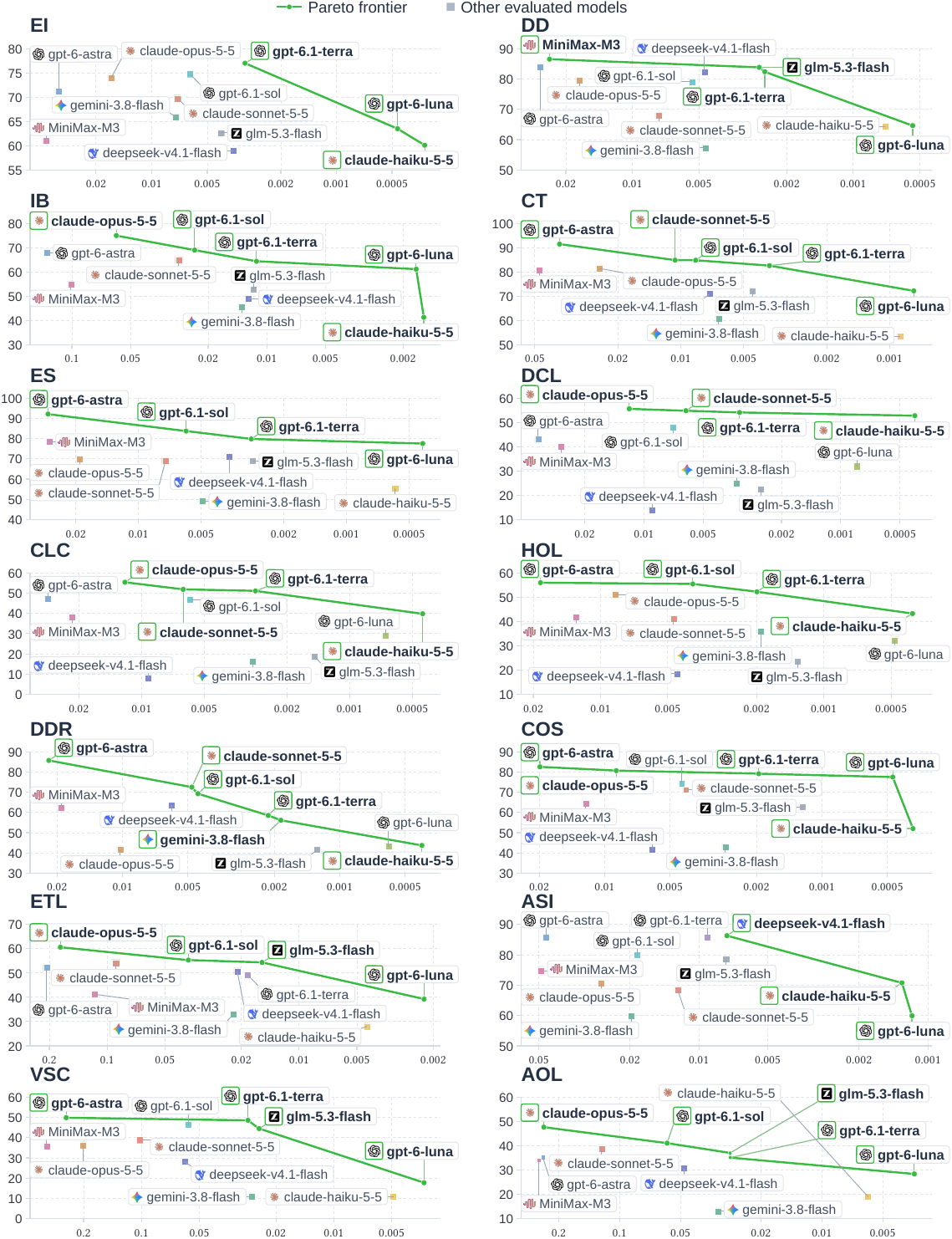}
    \caption{\textbf{Performance--cost Pareto frontiers by task type.}
    Each panel reports one of the 14 EgoChemBench task types. Green markers and lines identify the Pareto frontier.}
    \label{fig:pareto_tasks}
\end{figure}

\clearpage

\section{Comparison and Ablation Settings}
\label{app:comparison_settings}

\paragraph{Evaluation videos and expert references.}
We evaluate all annotation methods on the same 60 full-length videos, which experts selected for their high scene complexity.
Two chemistry Ph.D.\ holders annotated the experimental phase, action intervals, phase-specific action labels, and action captions of each video, and a senior chemistry professor adjudicated their disagreements.
These videos are disjoint from the 103-video audit set described in \cref{app:annotation_implementation}.

\paragraph{Interaction budgets.}
All baselines and our harness are allotted at most 100 logical rounds per video.
For each method, a persistent counter is incremented by one each time the method constructs a decision request to the model, regardless of whether that round succeeds.
A single round may issue multiple tool calls, but it still counts as one step.
In addition, the \emph{Direct} baseline is not subject to any maximum output-token limit.

\paragraph{Ablation variants.}
Each ablation removes one component from the full harness and keeps all other components unchanged.
\begin{itemize}
    \item \textbf{w/o offline preprocessing.}
    We remove the per-second textual descriptions, the window summaries, and the visual-change records.
    The agent still has access to the raw visual content and can invoke the VLM on demand.
    At the start, it receives 24 frames sampled across the full video together with their timestamps, the video duration, and the ontology.
    During annotation, it can still query the frame at a specified time, extract local clips from the original video, compare candidate boundaries, inspect state changes, and read text within specified regions.

    \item \textbf{w/o domain skills and tools.}
    We remove the eight phase-specific guides as well as all chemistry-specific tools, such as the TLC calculation, LC--MS reading, and NMR calculation tools.

    \item \textbf{w/o hierarchy.}
    The agent still writes the four annotation fields (phase, temporal intervals, action labels, and captions) into the same draft through their respective recording tools.
    The only change is that we remove the constraint requiring prerequisite fields to be committed in earlier rounds, so the fields can be written in any order.

    \item \textbf{w/o quality review.}
    We remove the independent reviewer agent.
    As a result, the draft is never sent back for re-annotation after a failed review.
    All basic validity checks, including JSON format, time-range, and interval-ID checks, remain identical to those in the full harness.
\end{itemize}

\paragraph{Evaluation metrics.}
We compare all methods against the expert references using four metrics.

\emph{Phase accuracy.}
Each full video receives a single judgment.
A video scores 1 if its predicted video-level primary phase matches the reference phase, and 0 otherwise.
Phase accuracy is the number of correctly predicted videos divided by the number of evaluated videos.

\emph{Temporal F1@0.5.}
We first sort the predicted and reference segments of each video by time.
Within each sequence, consecutive segments with the same action label are merged into a single interval.
Merging may span unannotated gaps but never crosses a segment of a different action.
Next, within each video and ignoring action labels, we compute an order-preserving one-to-one matching between the merged predicted and reference intervals.
A pair is eligible for matching only if its temporal IoU (tIoU) is at least $0.5$.
The matching first maximizes the number of matched pairs and then, among ties, maximizes the total tIoU.
Each reference interval can be credited at most once.
Matched pairs count as true positives (TP), unmatched predictions as false positives (FP), and unmatched references as false negatives (FN).
We sum these counts over all videos and report the micro-averaged score
\begin{equation}
    \mathrm{F1}@0.5 = \frac{2\,\mathrm{TP}}{2\,\mathrm{TP} + \mathrm{FP} + \mathrm{FN}}.
    \label{eq:si_temporal_f1}
\end{equation}

\emph{Action accuracy@0.5.}
This metric is computed only over the prediction--reference pairs that are already matched in the temporal step above.
The numerator is the number of matched pairs whose action labels also agree:
\begin{equation}
    \mathrm{Acc}@0.5 = \frac{N_{\mathrm{label}}}{\mathrm{TP}},
    \label{eq:si_action_acc}
\end{equation}
where both $N_{\mathrm{label}}$ and $\mathrm{TP}$ are summed over all videos before division.
Missed actions do not enter this metric, because they are already penalized by Temporal F1@0.5.

\emph{Rubric-based caption score.}
We evaluate all methods on the same non-overlapping, center-aligned 30-second windows from the 60 evaluation videos. For each window, the judge receives its start and end times, the expert and predicted phase labels, and all expert and predicted action intervals that overlap the window, together with their captions. The judge is blinded to the identity of the annotation method. It compares the predicted captions with the expert references and uses a timestamped frame montage to resolve ambiguities. All methods use the same frame-sampling protocol.

The judge assigns one holistic score from 0 to 100 to the captions in each window. The rubric asks whether the captions accurately describe the observed operations, identify the objects involved, and capture any visible changes in their state. Full credit requires coverage of the key reference events with no unsupported claims. Semantically equivalent descriptions receive equal credit. Partial credit reflects the importance of the missing or incorrect information. For example, omitting an incidental apparatus detail is less consequential than describing a rinse of the source flask as a wash of the filter cake, which changes both the operation and its target. A prediction receives zero credit if it conveys none of the reference activity in a window containing an annotated event.

Let $\mathcal{W}$ denote the set of scored windows pooled across the 60 videos, and let $c_{m,w}$ be the score assigned to method $m$ on window $w$. The caption score reported in \cref{fig:c_a_results} is
\begin{equation}
    S_{\mathrm{cap}}(m)
    = \frac{1}{|\mathcal{W}|}\sum_{w\in\mathcal{W}} c_{m,w}.
    \label{eq:si_caption_score}
\end{equation}
\section{EgoChem-VL: Training Details and Zero-Shot Transfer Evaluation}
\label{app:training_details}

We construct EgoChem-VL by applying supervised fine-tuning (SFT) on the EgoChem training split to two base models, Qwen3.5-4B and Qwen3.5-9B.
Throughout this paper, \emph{Qwen3.5-4B + SFT} and \emph{Qwen3.5-9B + SFT} refer to the resulting EgoChem-VL models.
This section first describes the training data format, visual input construction, training objective, and fine-tuning configuration (\cref{app:train_data,app:train_input,app:train_objective,app:train_lora}), and then reports the zero-shot transfer evaluation of EgoChem-VL on external benchmarks (\cref{app:external_transfer}).

\paragraph{Held-out evaluation on EgoChemBench.}
We assigned all recordings from each experimental run to the same split, yielding 873 training recordings  and 207 test recordings.
This split tests generalization to unseen experimental runs within EgoChem. 
In a separate evaluation on the 303 test questions, we compared each EgoChem-VL model with its Qwen3.5 base model to measure the gain from fine-tuning (\cref{tab:training_value}(a)).
We also evaluated GPT-6.1 Sol, DeepSeek-V4.1-Flash, MiMo-Embodied-7B, and Embodied-R1.5-8B-SFT on these questions.
EgoChem-VL-9B scored 75.43 overall, compared with 28.94 for Qwen3.5-9B and 65.62 for GPT-6.1 Sol.

For both 4B and 9B models, the evaluation parser recovered structured predictions from all responses to the held-out spatial questions.

\subsection{Training Samples and Supervision Targets}
\label{app:train_data}

Each training sample consists of a public question, the corresponding visual input, and a structured reference answer.
The input and supervision target depend on the task group:
\begin{itemize}
    \item \textbf{Visual grounding tasks.} The input is a clean image without any overlaid annotations. The supervision target contains the object category, the bounding box in normalized $(x_1, y_1, x_2, y_2)$ coordinates, and any role or state fields required by the question.
    \item \textbf{Semantic tasks.} The input is a time-stamped image sequence. The supervision target contains the textual answer, the structured answer fields, and references to the evidence frames that support the answer.
    \item \textbf{Temporal tasks.} Depending on the task, the supervision target is a single start--end interval, the complete set of event intervals, or a list of temporal segments annotated with action labels.
\end{itemize}
All supervision answers are serialized as JSON and terminated with the end-of-turn token \texttt{\textless|im\_end|\textgreater}, so that the model learns to stop generation after producing a complete answer.

\subsection{Visual Input Construction}
\label{app:train_input}

For visual grounding tasks, we use the original public images directly.
For semantic and temporal tasks, we retain all frames provided in each sample together with their timestamps.
Every 10 consecutive frames are tiled into one mosaic image with a four-column layout.
The maximum side length of each frame thumbnail is set adaptively between 128 and 336 pixels according to the number of frames in the sample, which keeps the visual input of long sequences within a manageable size while preserving detail for short ones.

\subsection{Training Objective}
\label{app:train_objective}

We train the model with a completion-only autoregressive cross-entropy loss.
The system prompt, the user question, and the visual input serve only as conditioning context and are excluded from the prediction targets.
For a sample $i$ with input context $x_i$ and answer tokens $y_i = (y_{i,1}, \ldots, y_{i,T_i})$, we first average the token-level loss over the answer tokens within the sample, and then average over the $B$ samples in a gradient-accumulation batch:
\begin{equation}
    \mathcal{L} = \frac{1}{B} \sum_{i=1}^{B} \frac{1}{T_i} \sum_{t=1}^{T_i} -\log p_\theta\left(y_{i,t} \mid x_i, y_{i,<t}\right).
    \label{eq:si_sft_loss}
\end{equation}
Under this formulation, every sample contributes equally to each update regardless of its answer length, which prevents samples with long answers, such as dense event lists, from dominating training.

\subsection{Parameter-Efficient Fine-Tuning}
\label{app:train_lora}

We freeze all original parameters of the pretrained model and insert LoRA adapters into the matched attention projection layers and MLP linear layers of the language model.
The vision encoder, the multimodal connector, and all other original weights remain frozen, so that only the LoRA parameters are updated during training.
\Cref{tab:si_train_hparams} summarizes the complete training hyperparameters.

\begin{table}[!htbp]
    \centering
    \caption{\textbf{Training hyperparameters of EgoChem-VL.} The same configuration is used for both the 4B and 9B models.}
    \label{tab:si_train_hparams}
    \small
    \begin{tabular}{@{}ll@{}}
        \toprule
        Hyperparameter & Value \\
        \midrule
        \multicolumn{2}{@{}l}{\emph{Data and batching}} \\
        Training epochs & 2 \\
        Per-device micro-batch size & 1 \\
        Gradient accumulation steps & 8 \\
        Effective batch size & 8 \\
        \midrule
        \multicolumn{2}{@{}l}{\emph{Optimizer}} \\
        Optimizer & AdamW \\
        AdamW $(\beta_1, \beta_2)$ & $(0.9, 0.999)$ \\
        AdamW $\epsilon$ & $1\times10^{-8}$ \\
        Weight decay & 0.01 \\
        Gradient clipping & Max gradient norm 1.0 \\
        \midrule
        \multicolumn{2}{@{}l}{\emph{Learning-rate schedule}} \\
        Peak learning rate & $1\times10^{-4}$ \\
        Schedule & Linear warmup followed by cosine decay \\
        Warmup steps & 14 updates \\
        \midrule
        \multicolumn{2}{@{}l}{\emph{LoRA}} \\
        Rank $r$ / scaling $\alpha$ & 16 / 32 \\
        Target modules & Attention projections and MLP linear layers of the language model \\
        Frozen modules & Vision encoder, multimodal connector, and all original weights \\
        \bottomrule
    \end{tabular}
\end{table}

\subsection{Zero-Shot Transfer Evaluation}
\label{app:external_transfer}

To assess transfer beyond EgoChem's question templates, we evaluate the eight models listed in \cref{tab:training_value}(b) without fine-tuning on the target benchmarks.
The evaluation covers laboratory reasoning on \textbf{BEAKER}~\cite{lin2026beaker}, apparatus localization on \textbf{ChemEq25}~\cite{hossain2025chemeq25}, and procedural video captioning on \textbf{E.T.\ Bench (DVC--HiREST)}~\cite{liu2024etbench}.
\Cref{tab:si_external_detailed} reports the complete official sub-metrics alongside the aggregate scores presented in \cref{tab:training_value}.

\begin{table}[!htbp]
    \centering
    \caption{\textbf{Detailed zero-shot transfer results on BEAKER, ChemEq25, and E.T.\ Bench (DVC--HiREST).} \emph{BEAKER Overall} follows \cref{eq:si_beaker_norm} over the 950 automatically graded items; \emph{DVC Score} follows the geometric mean in \cref{eq:si_dvc_geom}. Qwen3.5-4B/9B + SFT denote the EgoChem-VL models. Bold marks column maxima.}
    \label{tab:si_external_detailed}
    \small
    \setlength{\tabcolsep}{5pt}
    \resizebox{\linewidth}{!}{%
    \begin{tabular}{@{}lrrrrrrrr@{}}
        \toprule
        & \multicolumn{4}{c}{BEAKER~\cite{lin2026beaker}} & ChemEq25~\cite{hossain2025chemeq25} & \multicolumn{3}{c}{E.T.\ Bench (DVC--HiREST)~\cite{liu2024etbench}} \\
        \cmidrule(lr){2-5}\cmidrule(lr){6-6}\cmidrule(lr){7-9}
        Model & MCQ (\%) $\uparrow$ & AFF $\uparrow$ & TRAJ $\uparrow$ & Overall $\uparrow$ & F1@[.50:.95] (\%) $\uparrow$ & F1 (\%) $\uparrow$ & SentSim $\uparrow$ & DVC Score $\uparrow$ \\
        \midrule
        GPT-6.1 Sol           & \textbf{69.08} & \textbf{48.30} & \textbf{46.93} & \textbf{62.21} & \textbf{16.29} & 41.78 & 0.15648 & 25.57 \\
        DeepSeek-V4.1-Flash   & 64.46 & 23.54 & 46.06 & 56.25 & 15.75 & 37.88 & 0.14080 & 23.09 \\
        MiMo-Embodied-7B      & 53.54 & 21.99 & 27.62 & 45.53 & 4.55 & 35.50 & 0.14299 & 22.53 \\
        Embodied-R1.5-8B-SFT  & 49.23 & 14.40 & 22.91 & 40.31 & 9.77 & 31.26 & 0.13191 & 20.31 \\
        \midrule
        Qwen3.5-4B            & 48.31 & 7.19 & 33.57 & 39.91 & 6.75 & 40.45 & 0.17049 & 26.26 \\
        Qwen3.5-4B + SFT      & 54.92 & 25.25 & 36.97 & 48.61 & 11.17 & 54.44 & 0.21858 & 34.49 \\
        Qwen3.5-9B            & 55.85 & 9.81 & 35.43 & 45.47 & 8.18 & 51.30 & 0.18930 & 31.16 \\
        Qwen3.5-9B + SFT      & 60.15 & 35.99 & 36.85 & 52.95 & 11.38 & \textbf{57.20} & \textbf{0.22599} & \textbf{35.95} \\
        \bottomrule
    \end{tabular}%
    }
\end{table}

\paragraph{BEAKER protocol and renormalized aggregation.}
Following Sec.~4.1 and Appendix~E of BEAKER~\cite{lin2026beaker}, benchmark performance is organized into four capability dimensions, whose weights are assigned by experts according to domain importance rather than by item count:
\begin{itemize}
    \item \emph{Actionability} ($25\%$ weight): the equal-weighted average of affordance point localization (\textbf{AFF}) and trajectory planning (\textbf{TRAJ}). For AFF, each predicted point is converted into a box with the same dimensions as the ground-truth box to compute IoU; for TRAJ, the average discrete Fr\'echet distance is mapped to a 0--100 score.
    \item \emph{Knowledge} ($15\%$ weight): the equal-weighted accuracy across three multiple-choice subtasks (ERI, ESS, and SR).
    \item \emph{Experiment Understanding} ($35\%$ weight): a 2:5 weighted combination of the image subtask group (EAS and EOP, equal-weighted within the group) and the video subtask group (SVOR and MVTS, equal-weighted within the group).
    \item \emph{Reasoning} ($25\%$ weight): the equal-weighted average of temporal step reasoning (\textbf{TSR}, averaged equally over the short, medium, and long video subsets) and long-video procedural cloze (\textbf{LVPR}, 50 items).
\end{itemize}
Because the 50 LVPR items require blank-by-blank manual grading by the human chemistry experts of the original benchmark, we evaluate all models on the remaining 950 automatically graded items.
Rather than assigning a score of zero to LVPR, we exclude its $12.5\%$ weight share (half of the $25\%$ Reasoning weight) and renormalize over the remaining $87.5\%$:
\begin{equation}
    S_{\mathrm{BEAKER}} = \frac{0.25\,S_{\mathrm{Act}} + 0.15\,S_{\mathrm{Know}} + 0.35\,S_{\mathrm{Exp}} + 0.125\,S_{\mathrm{TSR}}}{0.875}.
    \label{eq:si_beaker_norm}
\end{equation}
In \cref{tab:si_external_detailed}, we report the accuracy over all multiple-choice subtasks (\textbf{BEAKER MCQ}), the two spatial actionability subtasks (\textbf{AFF} and \textbf{TRAJ}), and the renormalized overall score ($S_{\mathrm{BEAKER}}$).
Notably, EgoChem SFT yields substantial gains in embodied affordance localization (\textbf{AFF}), from $7.19$ to $25.25$ for the 4B model and from $9.81$ to $35.99$ for the 9B model, which directly reflects transfer from the instance-level and hand-interaction supervision in EgoChem.

\paragraph{ChemEq25 apparatus localization protocol.}
ChemEq25~\cite{hossain2025chemeq25} evaluates equipment recognition across 25 categories of real-world chemical apparatus.
We prompt each model to detect and classify all visible apparatus instances in each image, and compute the micro-averaged $\mathrm{F1}@[0.50:0.95]$ (reported as a percentage) across the IoU thresholds $\{0.50, 0.55, \ldots, 0.95\}$.

\paragraph{E.T.\ Bench (DVC--HiREST) protocol and composite score.}
We evaluate dense video captioning on DVC--HiREST, the instructional procedural subset of E.T.\ Bench~\cite{liu2024etbench}, which separately reports the temporal event localization $\mathrm{F1}$ (as a percentage) and the semantic similarity of matched captions ($\mathrm{SentSim}$).
Dense video captioning requires both localizing the correct temporal intervals and describing the correct procedural actions; an arithmetic average would allow a high score on one axis to mask failure on the other.
We therefore combine the two official metrics into a single 0--100 composite score by their geometric mean, which is reported in \cref{tab:training_value}:
\begin{equation}
    S_{\mathrm{DVC}} = 100\sqrt{\frac{\mathrm{F1}}{100} \times \max(0, \mathrm{SentSim})},
    \label{eq:si_dvc_geom}
\end{equation}
where $\mathrm{F1}/100$ converts the percentage $\mathrm{F1}$ into a proportion. For example, GPT-6.1 Sol obtains $100\sqrt{0.4178 \times 0.15648} \approx 25.57$; if either component is zero, $S_{\mathrm{DVC}} = 0$.
Both official sub-metrics are retained in \cref{tab:si_external_detailed}, which shows that fine-tuning on EgoChem improves temporal boundary localization ($\mathrm{F1}$) and step description fidelity ($\mathrm{SentSim}$) simultaneously.
\endgroup

\end{document}